\documentclass[10pt,twocolumn,letterpaper]{article}
\newcommand{\ARXIV}[2]{#1} %
\ARXIV{\usepackage[pagenumbers]{templates/CVPR/cvpr}}{\usepackage[review]{templates/CVPR/cvpr}}

\PassOptionsToPackage{table}{xcolor}

\definecolor{main_color}{RGB}{34,92,50}
\definecolor{cvprblue}{rgb}{0.21,0.49,0.74}
\usepackage[pagebackref,breaklinks,colorlinks,allcolors=cvprblue]{hyperref}
\usepackage{amssymb}
\usepackage[table]{xcolor}
\def\confName{CVPR\xspace}
\def\confYear{2027\xspace}

\PassOptionsToPackage{hyphens}{url}
\hypersetup{pagebackref=true,breaklinks=true,colorlinks,bookmarks=false}

\usepackage{graphicx}
\usepackage{amsmath}
\usepackage{amssymb}
\usepackage{times}
\usepackage{mathtools}
\usepackage{amssymb}
\usepackage{booktabs}
\usepackage{multirow}
\usepackage{tabularx}
\usepackage{xcolor}
\usepackage{balance}
\usepackage{placeins}
\usepackage{subcaption}
\usepackage{enumitem}
\usepackage{tikz}
\usepackage{pgfplots}
\usepackage{styles}
\ARXIV{\hypersetup{
  pdftitle={MOSS: Generative Super-Resolved Semantic Segmentation from Satellite Image Time Series},
  pdfauthor={Gatien Chenu, Yohann Perron, Ibrahim Fayad, Philippe Ciais, Loic Landrieu}}}{}
\usepackage{macros}
\usepackage[olditem,oldenum]{paralist} %
\usepackage{microtype}
\usetikzlibrary{calc}
\usetikzlibrary{arrows.meta, shapes, positioning,fit}

\usepackage[hang,flushmargin]{footmisc}
\usepackage[accsupp]{axessibility}  %
\usepackage[skip=4pt]{caption}
\renewcommand{\arraystretch}{1.014}
\begin{document}

\title{\TITLE}

\author{
  Gatien Chenu\textsuperscript{1,2}\quad
  Yohann Perron\textsuperscript{1,3}\quad
  Ibrahim Fayad\textsuperscript{2,4}\quad
  Philippe Ciais\textsuperscript{2}\quad
  Loic Landrieu\textsuperscript{1}\\[0.5em]
  \hspace{-\tabcolsep}{\small%
    \textsuperscript{1}LIGM, CNRS, Univ Gustave Eiffel, ENPC, IP Paris\quad
    \textsuperscript{2}LSCE/IPSL, CEA-CNRS-UVSQ, Univ Paris-Saclay\quad
    \textsuperscript{3}EFEO\quad
    \textsuperscript{4}Energy Aspects}\hspace{-\tabcolsep}%
}

\maketitle

\begin{abstract}%

Satellite image time series (SITS) provide rich temporal information, but their spatial resolution is often insufficient to map fine-scale structures such as buildings, roads, and field boundaries.
We investigate super-resolved semantic segmentation (SRSS) from SITS, leveraging temporal observations to recover fine-scale spatial information and generative modeling to produce realistic structures where observations remain ambiguous.
We introduce \textbf{\textsc{moss}} (Multi-tempOral Super-resolved Segmentation), a family of two models: \textbf{\ModelName}, a lightweight baseline model providing accurate predictions at low computational cost, and \textbf{\FlowModelName}, a conditional discrete flow matching model generating sharp, spatially realistic semantic maps.
We establish a comprehensive benchmark for SRSS by extending existing datasets with new temporal observations and high-resolution annotations, covering six datasets across diverse segmentation tasks and target resolutions.
Our experiments demonstrate the critical role of temporal information for segmentation accuracy and show that generative modeling substantially improves distributional realism and boundary localization while maintaining competitive semantic accuracy.
\ARXIV{\href{https://hf.co/collections/gatienc/moss}{Datasets}, \href{https://github.com/gatienc/MOSS}{code}, and \href{https://huggingface.co/gatienc/MOSS}{models checkpoints} are available.}
{Our benchmark, code, and models will be released upon acceptance.}
\end{abstract}

\makeatletter\global\@topnum\z@\makeatother

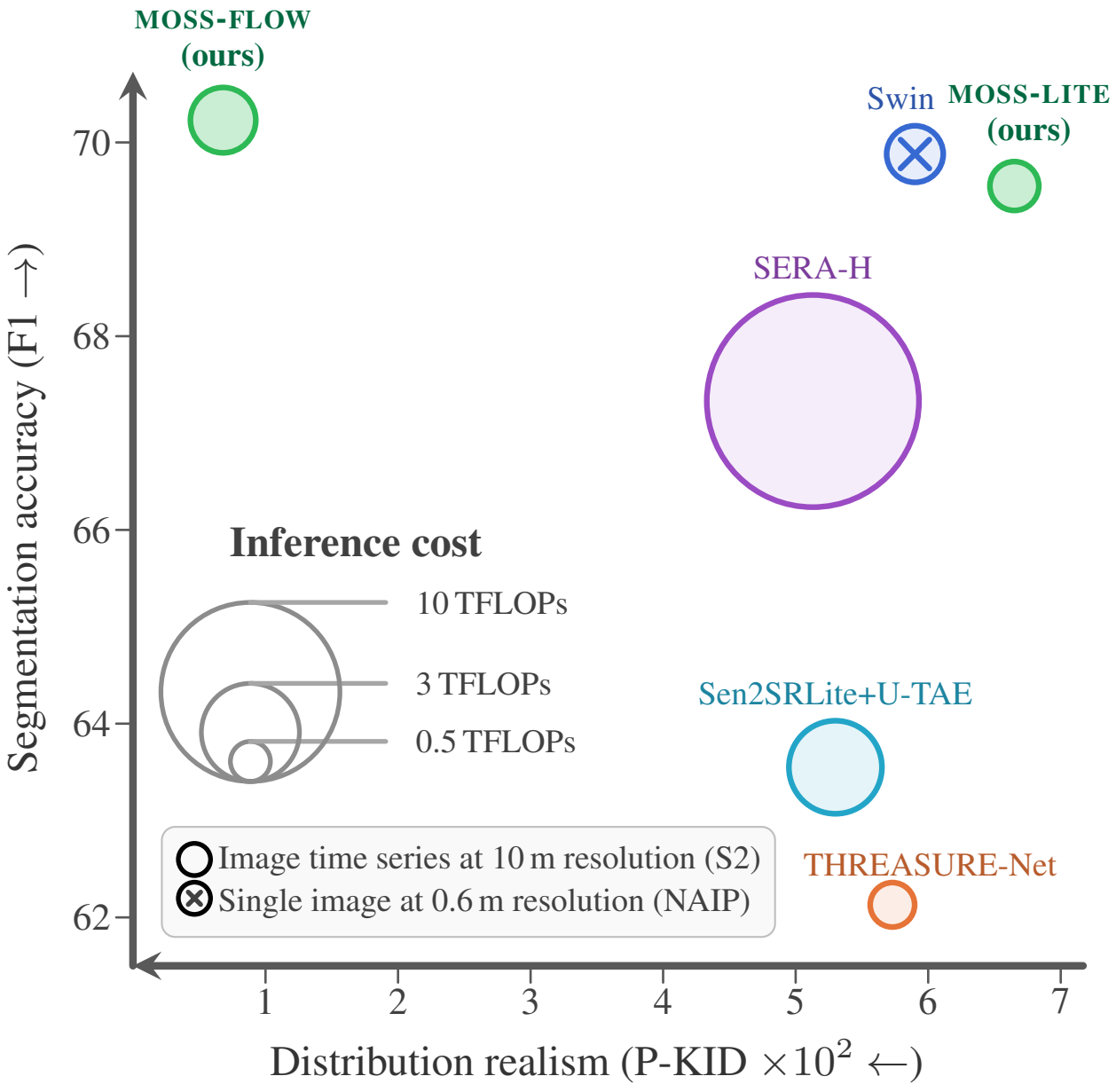
\begin{figure}[t]
  \centering
  \begin{tikzpicture}[
    x=\linewidth, y=\linewidth,
    line cap=round, line join=round,
    >=stealth,
    axis/.style={black!65, ultra thick},
    tick/.style={black!65, line width=.5pt},
    ticklabel/.style={font=\footnotesize, text=black!75, inner sep=1pt},
    axislabel/.style={font=\small, text=black!80},
]

\definecolor{mossflow}{HTML}{78A8F5}
\definecolor{modelgray}{RGB}{125,125,125}
\definecolor{mosslite}{HTML}{78A8F5}%
\definecolor{mossflow}{RGB}{138,82,214}%
\definecolor{oursblue}{RGB}{15,80,156}

\def\KIDmin{0}  \def\KIDmax{7.}
\def\Fmin{61.5}     \def\Fmax{70.5}
\def\kidx#1{0.13+0.83*((#1)-\KIDmin)/(\KIDmax-\KIDmin)}
\def\fy#1{0.14+0.78*((#1)-\Fmin)/(\Fmax-\Fmin)}
\providecommand{\bubblescale}{1}
\pgfmathsetmacro\figscale{\linewidth/234.87pt}
\pgfmathsetmacro\bubscale{\figscale*\bubblescale}
\def\flopsr#1{0.2090*sqrt(#1)*\bubscale}

\draw[axis, <-] (0.13,0.14) -- (0.98,0.14);
\draw[axis, ->] (0.13,0.14) -- (0.13,0.94);

\foreach \v in {1,...,7} {
    \pgfmathsetmacro\tx{\kidx{\v}}
    \draw[tick] (\tx,0.14) -- (\tx,0.125);
    \node[ticklabel, anchor=north] at (\tx,0.125) {\v};
}
\foreach \v in {62,64,...,70} {
    \pgfmathsetmacro\ty{\fy{\v}}
    \draw[tick] (0.13,\ty) -- (0.115,\ty);
    \node[ticklabel, anchor=east] at (0.115,\ty) {\v};
}

\node[axislabel, rotate=90] at (0.035,0.55)
    {Segmentation accuracy (F1 $\rightarrow$)};
\node[axislabel] at (0.545,0.055)
    {Distribution realism (P-KID $\times 10^2$ $\leftarrow$)};

\definecolor{mosslite}{RGB}{45,185,85}        %
\definecolor{mossflow}{RGB}{45,185,85}        %
\definecolor{mosstext}{RGB}{0,105,65}
\definecolor{swincol}{RGB}{55,105,210}        %
\definecolor{seracol}{RGB}{155,75,195}        %
\definecolor{treasurecol}{RGB}{230,115,55}    %
\definecolor{ssrlcol}{RGB}{35,165,200}        %
\foreach \kid/\fone/\tflops/\col/\edge/\tint/\txt/\dx/\name in {
    5.90/69.88/0.9994/swincol/swincol/12/swincol!80!black/-3pt/Swin,
    5.13/67.33/14.05/seracol/seracol/10/seracol!80!black/0/SERA-H,
    5.73/62.13/0.217/treasurecol/treasurecol/12/treasurecol!80!black/8pt/{THREASURE-Net},
    5.30/63.55/2.7021/ssrlcol/ssrlcol/12/ssrlcol!80!black/0/Sen2SRLite+U-TAE,
    0.68/70.23/1.3342/mossflow/mossflow/25/mosstext/0pt/\textbf{\shortstack{\FlowModelName\\(ours)}},
    6.65/69.55/0.7465/mosslite/mosslite/25/mosstext/4pt/\textbf{\shortstack{\ModelName\\(ours)}}
} {
    \pgfmathsetmacro\px{\kidx{\kid}}
    \pgfmathsetmacro\py{\fy{\fone}}
    \pgfmathsetmacro\r{\flopsr{\tflops}}
    \node[draw=\edge, fill=\col!\tint, line width=1.2pt, circle, minimum width = 2*\r cm] (n) at (\px,\py) {};
    \pgfmathparse{\r > 1.0 ? 1 : 0}
    \ifnum\pgfmathresult=1
        \node[anchor=center, align=center, font=\scriptsize, text=\txt] 
            at (\px,\py) {\name};
    \else
        \node[anchor=south, xshift=\dx, yshift=3.2pt, inner ysep=0pt,
              align=center, font=\scriptsize, text=\txt]
            at ([yshift=\r cm]\px,\py) {\name};
    \fi
    \ifdefstring{\col}{swincol}{
            \pgfmathsetmacro\rc{0.72*\r}
            \draw [line width=1.2pt, draw=\col] (n.center) +(45:\rc cm) -- +(225:\rc cm)  (n.center) +(135:\rc cm) -- +(315:\rc cm);
    }{%
    }
}

\ifdefined\hideinputlegend
  \def\leglift{0}
\else
  \def\leglift{0.155}
  \node (inputlegend) [draw=gray!50, fill=gray!5, rounded corners=1mm,
        anchor=south west, inner sep=3pt, font=\scriptsize, text=black!75]
      at (0.155,0.165) {
      \begin{tabular}{@{}c@{\,}l@{}}
        \tikz[baseline=-0.6ex]{\filldraw[draw=black, fill=none,
          line width=1] (0,0) circle[radius=.12cm];}
        & {Image time series at 10\,m resolution (S2)}\\
        \tikz[baseline=-0.0ex]{\node[draw=none, circle, minimum width=.24cm, line width=1pt, draw=black, fill=none, inner sep=0pt] (n) {}; \draw [line width=1] (n.center) +(45:.066cm) -- +(225:.066cm)  (n.center) +(135:.066cm) -- +(315:.066cm); }
        & Single image at 0.6\,m resolution (NAIP)\\
      \end{tabular}
  };
\fi

\providecommand{\bubblelegend}{0.5,3,10}
\pgfmathsetmacro\legrmax{0}
\foreach \tflops in \bubblelegend {
    \pgfmathparse{max(\legrmax,\flopsr{\tflops})}
    \global\let\legrmax\pgfmathresult
}
\begin{scope}[shift={(0.155,0.15+\leglift)}, xshift=\legrmax cm,
               x=\figscale cm, y=\figscale cm]
    \node[anchor=west, inner xsep=0pt, font=\small\bfseries, text=black!75]
        at (-\legrmax/\figscale+0
        .5, 2*\legrmax/\figscale + 0.45) {\small Inference cost};
    \foreach \tflops in \bubblelegend {
        \pgfmathsetmacro\r{\flopsr{\tflops}}
        \draw[black!45, line width=1pt] (0,\r/\figscale) circle[radius=\r cm];
        \draw[black!35, line width=1pt] (0,{2*\r/\figscale}) -- (1.0,{2*\r/\figscale});
        \node[anchor=west, font=\footnotesize, text=black!75]
            at (1.1,{2*\r/\figscale}) {\scriptsize \tflops\,TFLOPs};
    }
\end{scope}

\end{tikzpicture}
  \vspace{-5mm}
\caption{\textbf{Beyond native resolution: accuracy, realism, and efficiency.}
Mean F1 versus P-KID across GeoSR-Bench-TS datasets, with mark
area proportional to inference cost (TFLOPs).
All models use 10\,m Sentinel-2 time series, except Swin, which uses
0.6\,m NAIP imagery.
SERA-H and THREASURE-Net use $\times4$ upsampling.
\ModelName~achieves high accuracy at low computational cost, while
\FlowModelName~delivers the best distributional realism.}
  \label{fig:teaser_perfvsfidelity} %
\end{figure}

\section{Introduction}
In Earth observation, many structures of interest are smaller than the pixels used to observe them.
Applications such as agricultural monitoring, urban planning, and ecosystem mapping require fine-grained predictions to delineate field boundaries, narrow roads, and small vegetation patches.
Yet, widely available satellite imagery from missions such as Sentinel-2 and Landsat typically has a spatial resolution of 10--30\,m, too coarse to reliably resolve many of these structures.
Very high resolution (VHR, $\mathrel{\raisebox{0.4ex}{$\scriptscriptstyle\lesssim$}}2$\,m) imagery can capture these details, but its cost limits the spatial and temporal coverage of large-scale monitoring applications~\citep{corley2026fieldsplanetfieldboundary}.
\newpage
\noindent
This resolution mismatch motivates \emph{super-resolved semantic segmentation} (SRSS): predicting semantic maps at a finer spatial resolution than the input imagery. A common approach to SRSS is to first super-resolve the available imagery and then apply a segmentation model.
However, this two-stage approach incurs the computational cost of reconstructing high-resolution imagery, even though improvements in image fidelity do not necessarily translate into better segmentation accuracy~\citep{li2026geosrbench}.
Directly predicting high-resolution semantic maps offers a promising alternative.
Previous approaches have explored joint super-resolution and segmentation~\citep{abadal2021dual}, as well as direct prediction from satellite image time series (SITS)~\citep{daroya2026superrivolution}, sometimes complemented by additional VHR imagery~\citep{agarwal2026segmentation,Beibei2025}.
However, these methods primarily target specific applications, leaving open how to achieve accurate SRSS across diverse tasks and target resolutions using only SITS at inference time.
Moreover, even with repeated observations, fine-scale structures can remain inherently ambiguous: multiple semantic configurations may be consistent with the same low-resolution inputs.
Deterministic predictions do not explicitly account for this ambiguity and may produce unrealistic shapes and boundaries.

In this work, we address these challenges through two complementary approaches to general-purpose SRSS from SITS.
First, we introduce \textbf{\ModelName}, a deliberately simple and lightweight architecture that aggregates multi-temporal features at an intermediate spatial resolution before predicting semantic maps at arbitrary target resolutions.
Second, we introduce \textbf{\FlowModelName}, which builds on the same features and uses discrete flow matching~\citep{gat2024discrete} to model the conditional distribution of high-resolution semantic maps, enabling the generation of sharp, spatially realistic predictions.
Both models operate directly in semantic space, without reconstructing intermediate VHR imagery.

To systematically evaluate SRSS from SITS, we establish a benchmark spanning six datasets, diverse mapping tasks, and target resolutions.
We extend four GeoSR-Bench datasets~\citep{li2026geosrbench} with co-registered Sentinel-2 time series, introduce 1\,m semantic annotations for PASTIS~\citep{garnot2021panoptic,astruc2024omnisat}, and adapt FLAIR-HUB~\citep{garioud2026flairhub} to this task.
Our experiments demonstrate the importance of temporal information and the advantages of direct semantic prediction over image super-resolution.
Despite its simplicity, \ModelName{} achieves strong segmentation accuracy at a fraction of the computational cost of competing approaches, {even outperforming models with access to VHR imagery on some tasks}. 
Building on this efficient architecture, \FlowModelName{} substantially improves distributional realism and boundary localization while maintaining competitive semantic accuracy.

Our contributions are threefold:
\begin{compactitem}
\item We establish a comprehensive benchmark for SRSS from SITS, spanning six datasets and diverse target resolutions, by extending existing resources with temporal observations and high-resolution annotations.

\item We show that our simple baseline \ModelName{} achieves competitive segmentation accuracy with up to $34\times$ fewer FLOPs and $15\times$ fewer parameters than competing multi-temporal methods.

\item We propose \FlowModelName, a conditional discrete flow matching approach that generates high-resolution semantic maps with substantially improved distributional realism and boundary localization while preserving competitive semantic accuracy.
\end{compactitem}

\section{Related Work}
\begin{figure*}[t]
  \centering
  \resizebox{\textwidth}{!}{   
    \input{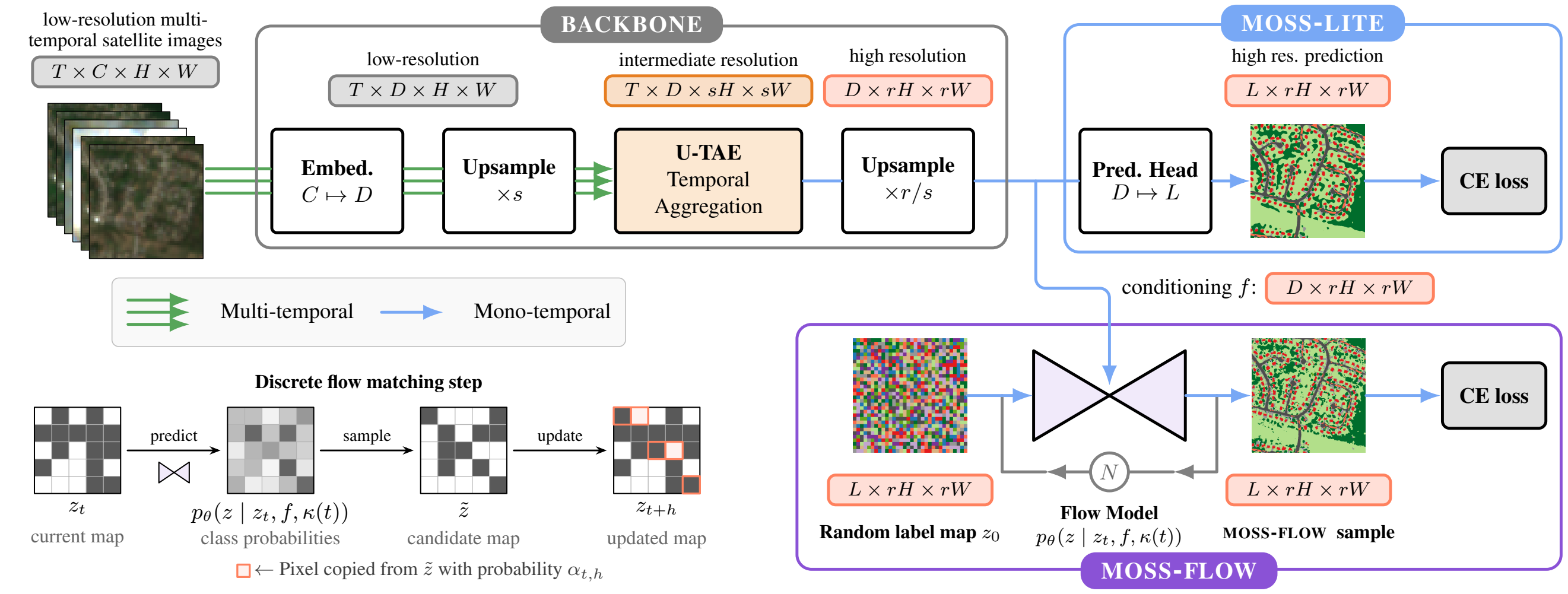}%
  }
  \caption{{\bf Model description.}
   Given a low-resolution satellite image time series, we extract a high-resolution feature map by first upsampling to an intermediate
resolution, aggregating temporal information, and then upsampling to the target resolution.
This feature map can either be used to directly predict a high-resolution semantic map (\ModelName), or to condition a discrete flow matching model (\FlowModelName) that transforms
a random label map into a high-resolution semantic prediction.}
  \label{fig:full-pipeline}
\end{figure*}

\paragraph{Super-resolution.}
Remote sensing super-resolution often relies on image priors learned from high-resolution references~\citep{qi2026advancing}.
Satellite imagery presents two particular challenges and opportunities.
First, its multispectral nature complicates supervision:
high-resolution references rarely provide matching spectral bands,
leading methods to focus on RGB imagery
~\citep{chen2026sentinel21mimageryrealworld}
or exploit observations from different sensors
~\citep{aybar2026radiometrically}.
Second, repeated observations of the same scene provide complementary
spatial information that can be exploited through multi-frame
fusion~\citep{deudon2020highresnetrecursivefusionmultiframe,okabayashi2024cross,tarasiewicz2023multitemporal},
or even per-scene optimization without learned priors, using
neural implicit fields~\citep{jyhne2026superf}
or Gaussian splats~\citep{robinson2026gaussiansplat}.
These two sources of information are complementary:
combining temporal fusion with learned VHR priors can outperform
either approach alone~\citep{retnanto2025beyond}.
However, when the objective is semantic segmentation,
reconstructed imagery remains an intermediate representation,
and image fidelity does not necessarily translate into
segmentation accuracy~\citep{li2026geosrbench}.

\paragraph{Super-resolved semantic segmentation.}
SRSS, also referred to as Semantic Segmentation
Super-Resolution~\citep{abadal2021dual}, aims to predict semantic maps
at a finer resolution than the input imagery.
Related formulations include Sub-Pixel Mapping~\citep{atkinson1997}
and Super-Resolution Mapping~\citep{li2021review},
which traditionally infer fine-scale class distributions from
coarse-pixel class proportions rather than imagery.
Some methods retain an image reconstruction objective while
incorporating semantic supervision, through adversarial
losses~\citep{frizza2022semanticallyaccuratesuperresolutiongenerative}
or joint multi-task training~\citep{lê2026multitaskpartiallysupervisedlearning}.
Others bypass image reconstruction altogether, directly predicting
high-resolution labels, such as building and road footprints
from Sentinel-2~\citep{sirkoHighResolutionBuildingRoad2023}.
Satellite image time series can further reduce spatial ambiguity,
and have been leveraged for super-resolved river
~\citep{daroya2026superrivolution} and crop
~\citep{valsesia2022superresolved} segmentation.
Related work extends direct prediction to continuous quantities,
notably canopy height~\citep{boudras2025serah,kalinicheva2026threasurenet}.

\paragraph{Generative approaches.}
Diffusion and flow matching~\citep{lipman2022flow} have been applied
to Earth observation for image super-resolution~\citep{sarmad2025difffusr},
segmentation-aware super-resolution~\citep{agarwal2026segmentation},
elevation mapping~\citep{nicolicioiu2026guidedsuperresolutiondigitalelevation},
and change detection~\citep{rolih2026changeflow}.
While these methods operate in continuous spaces, discrete flow matching~\citep{gat2024discrete} models probability paths directly over categorical states. We adopt this formulation to generate high-resolution semantic maps
from low-resolution SITS and without VHR inputs.
\section{Method}

We address super-resolved semantic segmentation (SRSS) from satellite image
time series.
Let $x\in\mathbb{R}^{T\times C\times H\times W}$ denote a SITS
with $T$ observations, $C$ spectral channels, and spatial dimensions
$H\times W$.
Our objective is to predict a semantic label map
$z\in\{1,\ldots,L\}^{rH\times rW}$, where $L$ is the number of
classes and $r>1$ is the target upsampling factor.

Our approach consists of two stages:
(i) extracting features at the target resolution from the input SITS,
and (ii) predicting semantic maps from these features.
We investigate two prediction strategies: a lightweight deterministic
baseline model (\ModelName, \cref{sec:method:conditioner}) and a generative
model based on discrete flow matching
(\FlowModelName, \cref{sec:method:generation}).

\subsection{Super-resolved Feature Extraction}
\label{sec:method:conditioner}

We extract a high-resolution feature map
$f\in\mathbb{R}^{D\times rH\times rW}$ from the input SITS
using a simple architecture combining lightweight convolutions,
bilinear upsampling, and temporal aggregation at an intermediate resolution.

\paragraph{Intermediate-resolution embedding.}
Each observation $x_t$ is independently embedded using a shared
lightweight convolutional block $\operatorname{Conv}_1: C \mapsto D$.
The resulting features are bilinearly upsampled by a factor $s$
and refined by a second convolutional block $\operatorname{Conv}_2$:
\begin{align}
  f_t
  &= \operatorname{Conv}_2\left(
    \operatorname{Up}_s\left(\operatorname{Conv}_1(x_t)\right)
  \right)
  \in\mathbb{R}^{D\times sH\times sW}~.
\end{align}
The intermediate upsampling factor $s<r$ is chosen according to the
input sensor's spatial resolution, independently of the target resolution.
For Sentinel-2, we simply use $s=2$, corresponding to a 5\,m grid. We observe a slight improvement at higher intermediate resolutions but $s=2$ gives the best accuracy--FLOPs trade-off
(\cref{tab:ablation}).

\paragraph{Temporal aggregation and resolution adaptation.}
We aggregate the per-observation features using a modified
U-TAE~\citep{garnot2021panoptic}, combining multiscale spatial
processing with temporal attention.
Its output is then bilinearly resized to the target resolution
and refined by a final convolutional block:
\begin{align}
  f &= \operatorname{Conv}_3\left(
    \operatorname{Resize}_{rH\times rW}\left(\operatorname{U-TAE}\left(f_1,\ldots,f_T\right)
    \right)
  \right)~.
\end{align}
This deliberately simple design supports arbitrary target resolutions while
keeping the computational cost of temporal aggregation independent
of the upsampling factor $r$.
The resulting features are used either by a lightweight segmentation
head for direct deterministic prediction (\ModelName), or as
conditioning for our generative model (\FlowModelName), in which case
$\operatorname{Conv}_3$ is omitted as the U-Net already refines the resized features.

\subsection{Generative Prediction with Discrete Flow Matching}
\label{sec:method:generation}

We model the ambiguity of fine-scale semantic structures with
\FlowModelName{}, which uses discrete flow matching~\citep{gat2024discrete}
to generate high-resolution semantic maps from random categorical noise,
conditioned on the SITS features $f$.

\paragraph{Discrete probability path.}
Let $z\in\{1,\ldots,L\}^{rH\times rW}$ denote the ground-truth
label map and $z_0$ a random map of the same dimensions, with
each pixel independently sampled uniformly from the $L$ classes.
Following discrete flow matching, we construct an intermediate
label map $z_t$ by independently selecting, at each pixel $i$,
either the ground-truth or random label:
\begin{align}
  z_t^i &=
  \begin{cases}
    z^i & \text{with probability } \kappa(t),\\
    z_0^i & \text{otherwise},
  \end{cases}
  \label{eq:discrete-flow-path}
\end{align}
where $t\in[0,1]$ and $\kappa$ increases monotonically from
$\kappa(0)=0$ to $\kappa(1)=1$.
Thus, $z_t$ progressively contains more ground-truth labels
as $t$ increases.

\paragraph{Conditional endpoint prediction.}
We define $\phi^{\mathrm{flow}}$ as a conditional endpoint
predictor implemented with a diffusion U-Net~\citep{ho2020denoising}.
It takes the intermediate label map $z_t$, the conditioning features
$f$, and the current mixture weight $\kappa(t)$, and predicts class logits at each pixel:
\begin{align}
  \ell_t = \phi^{\mathrm{flow}}(z_t,f,\kappa(t))
  \in \mathbb{R}^{L\times rH\times rW}~,
\end{align}
where $z_t$ is one-hot encoded and concatenated with $f$
along the channel dimension before being passed to the network.
We jointly train the feature extractor and endpoint predictor
using pixel-wise cross-entropy $\operatorname{CE}$:
\begin{align}
  \mathcal{L}_{\mathrm{DFM}}
  &= \mathbb{E}\left[
    \frac{1}{rHrW}
    \sum_i
    \operatorname{CE}\left(\ell_t^i,z^i\right)
  \right]~,
  \label{eq:dfm-loss}
\end{align}
where the expectation is over training samples $(x,z)$,
times $t$ sampled uniformly from $[0,1]$, random label maps
$z_0$ sampled from the uniform categorical prior, and
intermediate maps $z_t$ constructed according to
\cref{eq:discrete-flow-path}.

\paragraph{Inference.}
At inference, we extract the conditioning features $f$ once and
initialize $z_0$ with independent uniform random class labels.
We then iteratively update the label map from $t=0$ to $t=1$.
At each step, we compute the class logits
$\ell_t=\phi^{\mathrm{flow}}(z_t,f,\kappa(t))$ and sample a candidate label
$\tilde z^i$ from the corresponding categorical distribution.
The current label is replaced by this candidate with probability
\begin{align}
  \alpha_{t,h}
  &= \frac{\kappa(t+h)-\kappa(t)}{1-\kappa(t)}~,
  \label{eq:dfm-sampling}
\end{align}
where $h$ is the step size.
At the final step, $\alpha_{t,h}=1$, and we use the most probable
class rather than sampling.

\section{Experiments}

We first present our datasets (\cref{sec:exp:data}), baselines (\cref{sec:baselines}), evaluation metrics (\cref{sec:exp:metrics}), and implementation details (\cref{sec:exp:implementation}), followed by our results and analysis (\cref{sec:exp:results}) and ablation study (\cref{sec:exp:ablation}).

\subsection{Datasets}
\label{sec:exp:data}
Existing benchmarks for super-resolved semantic segmentation from SITS
are scarce, and are not always
publicly available (\cref{tab:ssr_datasets}).
We establish a six-dataset benchmark spanning diverse segmentation
tasks and target resolutions by extending GeoSR-Bench and PASTIS
and adapting FLAIR-HUB.

\begin{table}[t]
  \centering
  \caption{\textbf{Super-resolved semantic segmentation from satellite image time series.} S2: Sentinel-2 (10\,m), MODIS (250\,m). {In \textbf{bold}, datasets we extended in this paper. $^*$\,:~datasets evaluated in this paper. \textcolor{orange!100!black}{$\thicksim$}\,:~only labels available. ?\,:~undisclosed value.}}
  \label{tab:ssr_datasets}
\resizebox{\linewidth}{!}{
  \begin{tabular}{l c c c c c}\toprule
    Dataset & Input & Task & Label (m) & Area (km$^2$) & Open \\\midrule
    AI4EO-ES2A~\citep{ai4eo2021enhanced}
    & S2 & \colorseedling & 2.5 & 3\,125 & \yes \\ %
    T31TFM-1618~\citep{tarasiou2022context}
    & S2 & \colorseedling & 2.5 & 12\,100 & \yes \\ %
    Sirko et al.~\citep{sirkoHighResolutionBuildingRoad2023}
    & S2 & \colorBuilding\,\colorroad & 0.5 & 197 & \nope \\ %
    S2-Planet~\citep{razzak2023misr}
    & S2 & \colorBuilding & 4.77 & ? & \textcolor{orange!100!black}{$\thicksim$} \\ %
    SEN4X Hanoi~\citep{retnanto2025beyond}
    & S2 & \colorlayerGroup & 2.5 & 933 & \nope \\ %
    Riverscope~\citep{daroya2026riverscope,daroya2026superrivolution}
    & S2 & \colorWater & 3 & 2\,577 & \textcolor{orange!100!black}{$\thicksim$} \\ %
    ST-DRes~\citep{wang2022stdres}
    & MODIS & \colorseedling & 50 & ? & \textcolor{orange!100!black}{$\thicksim$} \\ %
    UnMixMamba~\citep{alkayid2026unmixmamba}
    & MODIS & \colorseedling & 31.25 & ? & \textcolor{orange!100!black}{$\thicksim$} \\ %
    $^*$FLAIR-HUB~\citep{garioud2026flairhub}
    & S2 & \colorlayerGroup & 0.2 & 2\,528 & \yes \\ %
    \bf $^*$PASTIS-1m
    & S2 & \colorseedling & 1 & 3\,983 & \yes \\ %
    \multicolumn{6}{l}{$^*$\textbf{GeoSR-Bench-TS}} \\
    \quad \bf $^*$ChesapeakeRSC~\citep{robinson2024seeingroadstreesbenchmark} & S2 & \colorlayerGroup & 1 & 524 & \yes \\ %
    \quad \bf $^*$Vermont LC~\citep{uvmsal2024vermontlc} & S2 & \colorlayerGroup & 0.5 & 720 & \yes \\ %
    \quad \bf $^*$Road Detection~\citep{microsoft_usroads} & S2 & \colorroad & 0.6 & 720 & \yes \\ %
    \quad \bf $^*$USBuildings~\citep{microsoft_usbuildings} & S2 & \colorBuilding & 0.6 & 720 & \yes \\ %
    \bottomrule
  \end{tabular}
}

  {\footnotesize
    \mbox{\colorlayerGroup\,:~Land cover\quad
    \colorseedling\,:~Crops\quad
    \colorWater\,:~Water\quad
    \colorBuilding\,:~Buildings\quad
    \colorroad\,:~Roads}\par
    }
      \vspace{-0.5ex}

\end{table}

\paragraph{GeoSR-Bench-TS: Temporal extension of GeoSR-Bench.}
We extend the Sentinel-2-to-NAIP benchmark
GeoSR-Bench~\citep{li2026geosrbench} with SITS across its four datasets
(\cref{tab:ssr_datasets}).
Each contains 2,000 samples pairing a single Sentinel-2 observation
with NAIP imagery (0.6\,m) and semantic labels.
We retain the original train/val/test split (1,440/160/400 samples).
We enrich each sample with up to 40 Sentinel-2 L2A acquisitions
collected within a 360-day window centered on the original observation,
excluding scenes with more than 40\% cloud cover.
For USBuildings, which lacks acquisition-date metadata, we instead
collect observations from 2018, the publication year of the dataset.
We preserve the original imagery and annotations,
enabling direct comparison between single-date and multi-temporal
approaches. Further collection and preprocessing details are provided
in \ARXIV{the appendix (\cref{sec:supp:geosrbench})}{the supplementary material}.

\paragraph{PASTIS-1m: High-resolution annotations for PASTIS.}
PASTIS~\citep{garnot2021panoptic} is a benchmark for crop segmentation
from Sentinel-2 time series at 10\,m GSD,
with semantic labels derived from a vector source: the French
\textit{Registre Parcellaire Graphique} (RPG).
We introduce \textbf{PASTIS-1m}, which provides 1\,m semantic labels
rasterized from the original RPG polygons and aligned with the
Sentinel-2 grid.
The original time series and data splits are preserved.

\paragraph{FLAIR-HUB: High-resolution land-cover segmentation.}
FLAIR-HUB~\citep{garioud2026flairhub} is a multimodal land-cover
segmentation dataset combining Sentinel-2 time series (S2-TS), SPOT-6 imagery (1.5\,m) and aerial orthophotos (0.2\,m) with manually annotated semantic labels
at the same resolution. Although not originally designed for SRSS, FLAIR-HUB requires minimal adjustment: using the S2-TS input and the 0.2\,m land cover label. The original data splits are preserved.

\subsection{Reimplementing baselines}
\label{sec:baselines}
Few publicly available models address super-resolved semantic segmentation from SITS.
We therefore implement and adapt several baselines, including
two recent architectures originally designed for super-resolved
canopy height estimation: SERA-H~\citep{boudras2025serah}
and THREASURE-Net~\citep{kalinicheva2026threasurenet}.

\paragraph{Native-resolution segmentation.}
We evaluate Swin~\citep{liu2021swin} on individual Sentinel-2
images as a single-date baseline, and U-TAE~\citep{garnot2021panoptic}
on Sentinel-2 time series.
Both predict at the native 10\,m resolution.
For reference, we also evaluate Swin on VHR imagery:
NAIP (0.6\,m), SPOT-6 (1.6\,m pansharpened), or aerial
orthophotos (0.2\,m), depending on the dataset.
These VHR baselines use substantially finer imagery than our methods
and are therefore not directly comparable.

\paragraph{Image super-resolution followed by segmentation.}
We evaluate the single-date super-resolution pipelines from
GeoSR-Bench~\citep{li2026geosrbench}.
We also use Sen2SRLite~\citep{aybar2026radiometrically} to super-resolve Sentinel-2 observations before applying either Swin to a single image
or U-TAE to the resulting time series.

\paragraph{SERA-H.}
SERA-H~\citep{boudras2025serah} first super-resolves individual
acquisitions using EDSR~\citep{lim2017enhanced}, then aggregates
them with U-TAE~\citep{garnot2021panoptic}.
The pipeline is trained end-to-end.
We adapt its regression head to semantic segmentation and
restrict its input to Sentinel-2, removing the Sentinel-1 channels.
The original paper only reports the $\times4$ setting; we additionally
train $\times2$ and $\times8$ variants for consistency with THREASURE-Net.

\paragraph{THREASURE-Net.}
THREASURE-Net~\citep{kalinicheva2026threasurenet} extracts features
from individual acquisitions using residual dense blocks~\citep{zhang2018residualdensenetworkimage},
aggregates them temporally with a modified L-TAE
~\citep{garnotLightweightTemporalSelfattention2020}, and upsamples the
resulting features using subpixel convolutions~\citep{shi2016real}.
We retain only its segmentation head and replace its
target-date-conditioned attention with standard L-TAE,
as reference acquisition dates are unavailable for some datasets.

\paragraph{Supervision at mismatched resolutions.}
SERA-H and THREASURE-Net support fixed upsampling factors
($\times2$, $\times4$, $\times8$), which generally produce
coarser predictions than our target annotations.
Rather than downsampling the ground truth to hard labels,
which would discard fine-scale structures, we construct soft
targets from the class proportions within each predicted
pixel's footprint~\citep{alcover2023soft}.
We then minimize the KL divergence from these ground-truth
class distributions to the model predictions.
This preserves information from the high-resolution annotations
and improves the performance of both baselines.

\subsection{Metrics}
\label{sec:exp:metrics}
We evaluate three complementary aspects of SRSS: semantic accuracy (macro-averaged F1-score or mIoU), boundary
localization (Boundary Chamfer-L1), and distributional realism (P-KID).
We detail the latter two metrics below.

\begin{table*}[t]
  \centering
  \caption{\textbf{Super-resolved semantic segmentation on GeoSR-Bench-TS.}
    Inputs are single-date Sentinel-2 (S2), Sentinel-2 time series
    (S2-TS), or VHR NAIP imagery (0.6\,m GSD).
    SR ratios indicate spatial upsampling factors; our methods
    adapt to the target resolution (ada.).
    Model-name colors distinguish
    \captionhl{baselinebg}{no-upsampling baselines},
    \captionhl{singlebg}{single-date SR methods}, and
    \captionhl{temporalbg}{multi-temporal methods}.
    \textsuperscript{1}SSRL: Sen2SRLite~\citep{aybar2026radiometrically}, kept frozen.
    Cell colors range from \captionhl{hmhigh!70!white}{green} (best S2 model) to white (at or below SSRL+U-TAE performance). For \FlowModelName, we report mean and standard deviation over 16 independent samples. P-KID is reported $\times 10^2$.}
  \label{tab:geo_sr_bench_ours_reorganized}
  \hmset{1}{52.5}{48.4}
\hmset{4}{63.9}{52.2}
\hmset{7}{82.6}{79.5}
\hmset{10}{82.6}{74.1} %
\hmset{2}{0.4}{5.7}
\hmset{5}{1.1}{5.5}
\hmset{8}{0.3}{6.4}
\hmset{11}{0.8}{3.6} %
\hmset{3}{2.6}{3.2}
\hmset{6}{4.0}{5.2}
\hmset{9}{3.3}{3.8}
\hmset{12}{1.9}{2.4} %
\providecommand{\std}[1]{\,{\scriptsize$\scriptscriptstyle\pm$#1}}

\resizebox{\textwidth}{!}{%
  \begin{tabular}{l@{\;\;}c@{\;\;}c@{\;\;}c@{\;\;}c*{4}{*{3}{w{c}{1.15cm}}}}
    \toprule
    &
    \multirow{2}{*}[-3mm]{\shortstack{\textbf{Param.}\\$\times10^6$}}
    &
    \multirow{2}{*}[-3mm]{\small{\textbf{TFLOPs}}}
    &
    \multirow{2}{*}[-3mm]{\shortstack{\textbf{SR}\\\textbf{ratio}}} &
    &
    \multicolumn{3}{c}{\textbf{ChesapeakeRSC (1m)}} &
    \multicolumn{3}{c}{\textbf{Vermont LC (0.5m)}} &
    \multicolumn{3}{c}{\textbf{Road Detection (0.6m)}} &
    \multicolumn{3}{c}{\textbf{USBuildings (0.6m)}} \\
    \cmidrule(lr){6-8}
    \cmidrule(lr){9-11}
    \cmidrule(lr){12-14}
    \cmidrule(lr){15-17}
    \textbf{Model} & & & & \bf Input  &
    F1 $\uparrow$ & {P-KID $\downarrow$} & Cham $\downarrow$ &
    F1 $\uparrow$ & {P-KID $\downarrow$} & Cham $\downarrow$ &
    F1 $\uparrow$ & {P-KID $\downarrow$} & Cham $\downarrow$ &
    F1 $\uparrow$ & {P-KID $\downarrow$} & Cham $\downarrow$ \\
    \midrule

    \hmname{baselinebg!100}SWIN & 89.8 & 0.07 & $\times 1$ & S2
    & \hm{1}{38.8} & \hm{2}{7.9} & \hm{3}{4.5}
    & \hm{4}{44.0} & \hm{5}{6.7} & \hm{6}{7.4}
    & \hm{7}{65.9} & \hm{8}{9.3} & \hm{9}{6.4}
    & \hm{10}{54.9} & \hm{11}{7.0} & \hm{12}{4.2} \\
    \hmname{baselinebg!100}\textcolor{gray}{SWIN} & \textcolor{gray}{89.8} & \textcolor{gray}{1.00} &
    \textcolor{gray}{$\times 1$} & \textcolor{gray}{NAIP}
    & \hm[\textcolor{gray}]{1}{52.5} & \hm[\textcolor{gray}]{2}{6.0} & \hm[\textcolor{gray}]{3}{2.8}
    & \hm[\textcolor{gray}]{4}{58.5} & \hm[\textcolor{gray}]{5}{3.5} & \hm[\textcolor{gray}]{6}{5.0}
    & \hm[\textcolor{gray}]{7}{86.6} & \hm[\textcolor{gray}]{8}{5.4} & \hm[\textcolor{gray}]{9}{2.7}
    & \hm[\textcolor{darkgray}]{10}{81.9} & \hm[\textcolor{gray}]{11}{8.7} & \hm[\textcolor{gray}]{12}{1.7} \\
    \midrule

    \hmname{singlebg!100} RGT+Swin & \negphantom{1}100.3 & 1.20 & $\times 16$ & S2
    & \hm{1}{40.0} & \hm{2}{11.4} & \hm{3}{4.5}
    & \hm{4}{47.4} & \hm{5}{5.8} & \hm{6}{7.3}
    & \hm{7}{68.7} & \hm{8}{7.8} & \hm{9}{5.9}
    & \hm{10}{50.3} & \hm{11}{12.7} & \hm{12}{4.8} \\
    \hmname{singlebg!100}
    ATD+Swin & 91.0 & 1.02 & $\times 16$ & S2
    & \hm{1}{39.8} & \hm{2}{12.1} & \hm{3}{4.8}
    & \hm{4}{42.6} & \hm{5}{6.3} & \hm{6}{7.9}
    & \hm{7}{62.2} & \hm{8}{10.3} & \hm{9}{7.1}
    & \hm{10}{44.8} & \hm{11}{12.7} & \hm{12}{5.4} \\
    \hmname{singlebg!100} SSRL\textsuperscript{1}+Swin& 62.3 & 0.16 & $\times 4$ & S2
    & \hm{1}{32.7} & \hm{2}{9.4} & \hm{3}{5.3}
    & \hm{4}{44.4} & \hm{5}{6.6} & \hm{6}{7.4}
    & \hm{7}{60.3} & \hm{8}{10.4} & \hm{9}{7.2}
    & \hm{10}{49.8} & \hm{11}{7.0} & \hm{12}{5.6} \\
    \midrule
    \hmname{temporalbg!100} U-TAE & \padb 0.8 & 0.01 & $\times 1$ & S2-TS
    & \hm{1}{41.8} & \hm{2}{34.5} & \hm{3}{4.6}
    & \hm{4}{49.6} & \hm{5}{16.2} & \hm{6}{6.3}
    & \hm{7}{71.7} & \hm{8}{14.2} & \hm{9}{5.3}
    & \hm{10}{58.6} & \hm{11}{6.4} & \hm{12}{4.4} \\ %
    \hmname{temporalbg!100} SSRL\textsuperscript{1}+U-TAE & 2.4 & 2.70
    & $\times 4$ & S2-TS
    & \hm{1}{48.4} & \hm{2}{5.7} & \hm{3}{3.2}
    & \hm{4}{52.2} & \hm{5}{5.5} & \hm{6}{5.2}
    & \hm{7}{79.5} & \hm{8}{6.4} & \hm{9}{3.8}
    & \hm{10}{74.1} & \hm{11}{3.6} & \hm{12}{2.4} \\
    \greyrule

    \hmname{temporalbg!100} & \padb1.0 & 0.21 & $\times 2$ & S2-TS
    & \hm{1}{44.7} & \hm{2}{17.7} & \hm{3}{3.2}
    & \hm{4}{58.1} & \hm{5}{13.6} & \hm{6}{4.9}
    & \hm{7}{74.0} & \hm{8}{10.8} & \hm{9}{4.6}
    & \hm{10}{63.9} & \hm{11}{5.1} & \hm{12}{3.7} \\
    \hmname{temporalbg!100} & \padb1.1 & 0.22 & $\times 4$ & S2-TS
    & \hm{1}{45.9} & \hm{2}{5.3} & \hm{3}{3.1}
    & \hm{4}{57.5} & \hm{5}{5.7} & \hm[\underline]{6}{4.5}
    & \hm{7}{76.8} & \hm{8}{6.9} & \hm{9}{4.3}
    & \hm{10}{68.3} & \hm{11}{5.0} & \hm{12}{3.1} \\
    \hmname{temporalbg!100} \multirow{-3}{*}{THREASURE-Net} &
    \padb1.3 & 0.25 & $\times 8$ & S2-TS
    & \hm{1}{45.9} & \hm{2}{4.8} & \hm{3}{3.0}
    & \hm{4}{58.6} & \hm{5}{2.0} & \hm{6}{4.7}
    & \hm{7}{76.5} & \hm{8}{6.1} & \hm{9}{4.3}
    & \hm{10}{67.6} & \hm{11}{10.0} & \hm{12}{3.3} \\
    \greyrule

    \hmname{temporalbg!100} & 41.8 & 11.12 & $\times 2$ & S2-TS
    & \hm{1}{44.5} & \hm{2}{17.7} & \hm{3}{3.5}
    & \hm{4}{52.4} & \hm{5}{14.1} & \hm{6}{5.0}
    & \hm{7}{78.8} & \hm{8}{10.2} & \hm{9}{4.1}
    & \hm{10}{73.9} & \hm{11}{5.1} & \hm{12}{2.5} \\*
    \hmname{temporalbg!100} & 44.2 & 14.05 & $\times 4$ & S2-TS
    & \hm{1}{46.8} & \hm{2}{5.4} & \hm{3}{3.1}
    & \hm{4}{60.8} & \hm{5}{5.5} & \hm[\underline]{6}{4.5}
    & \hm{7}{81.0} & \hm{8}{6.3} & \hm{9}{3.6}
    & \hm{10}{80.7} & \hm[\underline]{11}{3.3} & \hm{12}{2.1} \\
    \hmname{temporalbg!100} \multirow{-3}{*}{SERA-H} & 46.6 & 25.75
    & $\times 8$ & S2-TS
    & \hm{1}{44.3} & \hm[\underline]{2}{4.0} & \hm{3}{3.0}
    & \hm{4}{57.5} & \hm[\textbf]{5}{1.1} & \hm{6}{4.6}
    & \hm{7}{81.4} & \hm{8}{3.8} & \hm{9}{3.6}
    & \hm[\textbf]{10}{82.6} & \hm{11}{3.9} & \hm[\underline]{12}{2.0} \\
    \greyrule
    \hmname{temporalbg!100}
    \bf \ModelName& \padb  3.1 & 0.75 & ada. & S2-TS
    & \hm[\textbf]{1}{52.5} & \hm{2}{8.7} & \hm[\underline]{3}{2.9}
    & \hm[\underline]{4}{63.6} & \hm{5}{6.4} & \hm{6}{4.9}
    & \hm[\underline]{7}{81.8} & \hm[\underline]{8}{3.2} & \hm[\underline]{9}{3.5}
    & \hm{10}{80.3} & \hm{11}{8.3} & \hm[\underline]{12}{2.0} \\
    \hmname{temporalbg!100} \bf \FlowModelName~ & \padb 5.5 & 1.33 & ada. & S2-TS
    & \hm[\underline]{1}{51.9}\std{0.02} & \hm[\textbf]{2}{0.4}\std{0.01} & \hm[\textbf]{3}{2.6}\std{0.004}
    & \hm[\textbf]{4}{63.9}\std{0.02} & \hm[\underline]{5}{1.2}\std{0.01} & \hm[\textbf]{6}{4.0}\std{0.006}
    & \hm[\textbf]{7}{82.6}\std{0.01} & \hm[\textbf]{8}{0.3}\std{0.01} & \hm[\textbf]{9}{3.3}\std{0.004}
    & \hm[\underline]{10}{82.5}\std{0.01} & \hm[\textbf]{11}{0.8}\std{0.01} & \hm[\textbf]{12}{1.9}\std{0.006} \\ %

    \bottomrule
  \end{tabular}%
}

  \vspace{-0.8 em}
\end{table*}

\paragraph{Boundary Chamfer-L1 (Cham).}
We assess boundary localization using a symmetric, truncated
Chamfer distance.
For two point sets $P$ and $Q$, the directed Chamfer-L1 distance is
\begin{align}
  \ChamferLone(P \rightarrow Q)
  &= \frac{1}{|P|} \sum_{p \in P}
  \min\left(
    \min_{q \in Q} \|p-q\|_2, \delta
  \right),
\end{align}
where distances are measured in meters and truncated at
$\delta=20$\,m to prevent large boundary errors from dominating
the metric.
We extract boundaries from semantic maps by selecting pixels
whose label differs from that of their top or left neighbor.
This directional definition produces one-pixel-wide boundaries,
avoiding the double counting introduced by symmetric
four-neighbor comparisons.
Let $\mathcal{B}_{\text{pred}}$ and $\mathcal{B}_{\text{GT}}$
denote the predicted and ground-truth boundary sets.
We define the symmetric Boundary Chamfer-L1 as
\begin{align}
  \!\ChamferLone(\text{pred},\text{GT})
  &\!=\!\frac{1}{2}
    \ChamferLone(\mathcal{B}_{\text{pred}}\!\rightarrow\!\mathcal{B}_{\text{GT}})
    +
    \frac{1}{2}\ChamferLone(\mathcal{B}_{\text{GT}}\!\rightarrow\!\mathcal{B}_{\text{pred}})
  \,.
  \label{eq:chamfer-l1}
\end{align}
The two terms penalize spurious and missing boundaries, respectively.
We report the mean distance across test images.

\paragraph{Patch Kernel Inception Distance (P-KID).}
We assess the distributional realism of predicted semantic maps using
the Kernel Inception Distance (KID)~\citep{binkowski2018demystifying},
which compares the distributions of features extracted from predicted
and ground-truth maps by an ImageNet-pretrained
Inception-v3~\citep{szegedy2016rethinking}.
Unlike FID, KID admits an unbiased estimator, making it particularly
suitable for our relatively small test sets.
Standard KID implementations resize images to the input resolution of
Inception-v3, potentially discarding the fine-scale details central to
our setting.
We therefore adopt Patch KID (P-KID)~\citep{chai2022anyresolution},
partitioning each map into non-overlapping patches of $250$--$300$
pixels per side.
We compute P-KID on RGB renderings of semantic maps using each
dataset's official class palette.
Although Inception features are designed for natural images, P-KID provides a useful proxy for distributional realism, and our conclusions remain consistent across palettes (\ARXIV{\cref{sec:supp:kid}}{see supplementary material}).
\looseness=-1

\paragraph{Resolution alignment.}
All predictions are evaluated at the resolution of the target annotations.
When predictions and annotations differ in resolution, we resize the
predicted label maps using nearest-neighbor interpolation to preserve
discrete class assignments. Compared with resizing the logits bilinearly, nearest-neighbor interpolation improves P-KID without
significantly affecting semantic accuracy.

\subsection{Implementation Details}
\label{sec:exp:implementation}

\paragraph{Configuration.}
We use a largely shared architecture and training procedure across both models and all six datasets, despite differences in tasks, input sizes, and upsampling resolutions ($\times$10--50).
Both models are trained with Muon~\citep{jordan2024muon}
(learning rate $10^{-3}$), linear warmup, and a reduce-on-plateau schedule.
We randomly sample $16$ observations per time series during training
($32$ for FLAIR-HUB), while testing uses the full timeseries.
Detailed configurations are provided in
\ARXIV{the appendix (\cref{tab:moss_training_config})}{the supplementary material}.

\paragraph{Joint training.}
\ModelName{} and \FlowModelName{} can be trained jointly, sharing
the backbone while retaining separate prediction heads and losses.
{Joint training accelerates \FlowModelName{} convergence by up to $2\times$}\ARXIV{ (\cref{sec:supp:training})}{}.
We jointly train \FlowModelName{}, while \ModelName{} is trained standalone.

\paragraph{Sampling.}
Fewer sampling steps favor semantic accuracy, while more steps
improve distributional realism.
For PASTIS-1m and FLAIR-HUB, we additionally use corrector
sampling~\citep{gat2024discrete}, which re-noises and re-predicts
pixels to revise potentially inconsistent labels.
{We use 3-step Euler sampling on GeoSR-Bench-TS and corrector sampling (strength 10) with 16 and 10 steps on PASTIS-1m and FLAIR-HUB, respectively.}\looseness=-1

\subsection{Analysis}
\label{sec:exp:results}

\begin{figure*}[t]
  \centering
  \def\imgwidth{0.1365}
\newlength{\imggap}
\setlength{\imggap}{2.02pt}

\newcommand{\qimg}[1]{%
    \includegraphics[width=\imgwidth\linewidth]{assets/baseline_2110_grid/#1}%
}

\newcommand{\missingimg}[1]{%
\includegraphics[width=\imgwidth\linewidth, height=\imgwidth\linewidth]{example-image}%
}

{\renewcommand{\arraystretch}{0}%
\begin{tabular}{
    @{}l
    @{\hspace{\imggap}}
    *{6}{c@{\hspace{\imggap}}}
    c@{}
}
    & \makebox[\imgwidth\linewidth]{One S2 observation}
    & GT
    & \FlowModelName
    & \ModelName
    & SERA-H
    & VHR image
    & Swin VHR
    \\[\imggap]

    \rotatebox{90}{\small \quad USBuildings}
    & \qimg{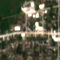}
    & \qimg{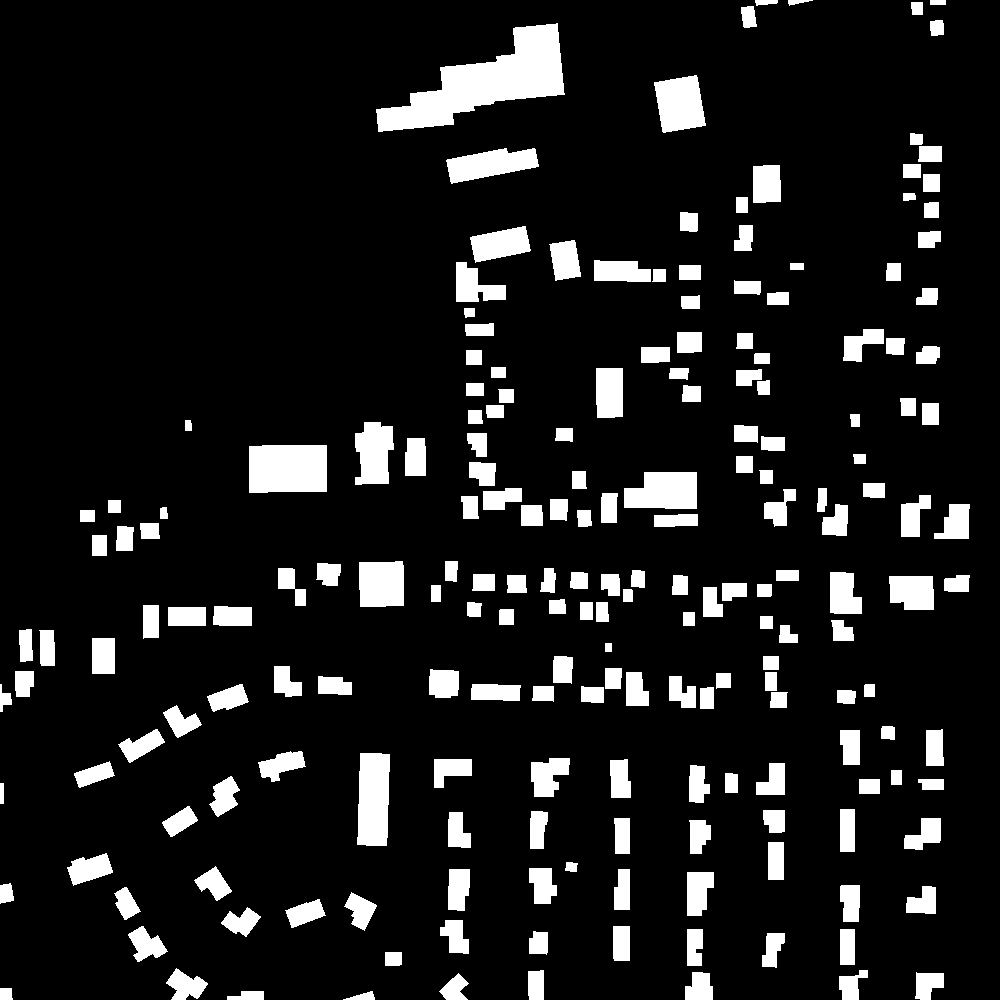}
    & \qimg{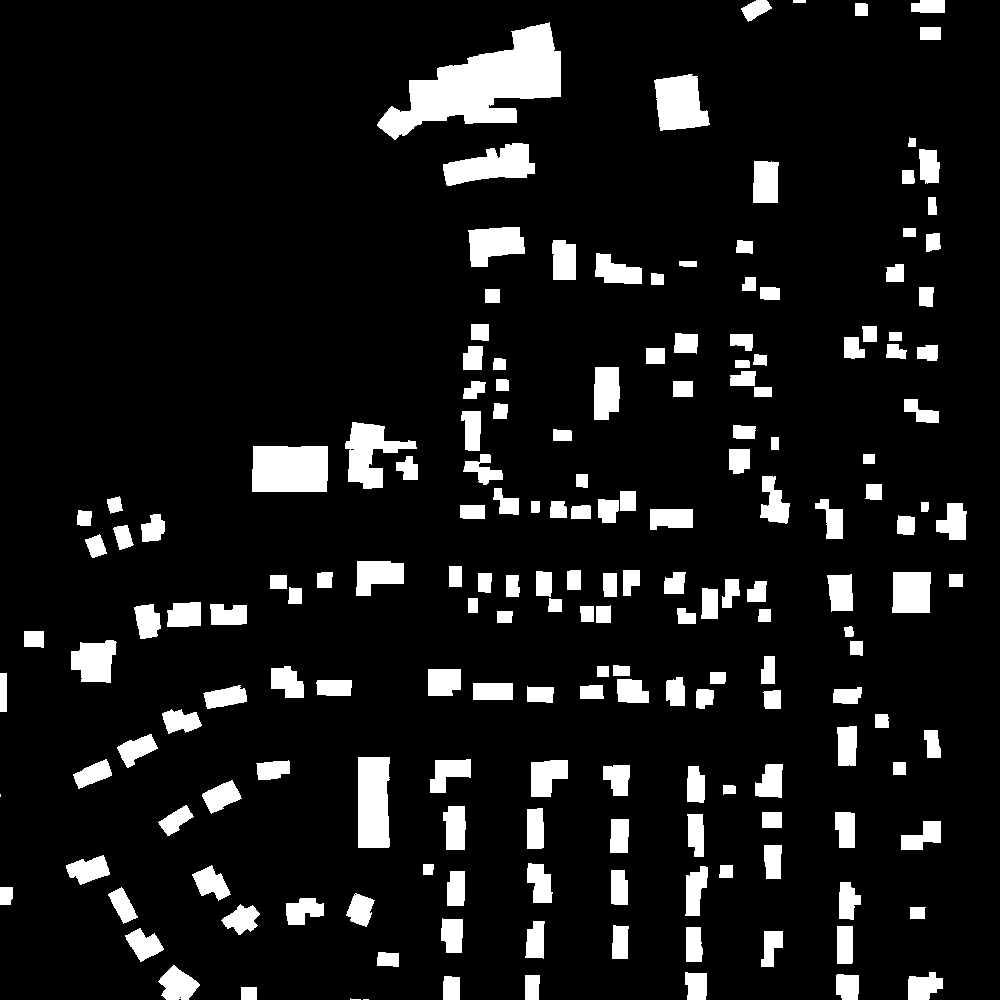}
    & \qimg{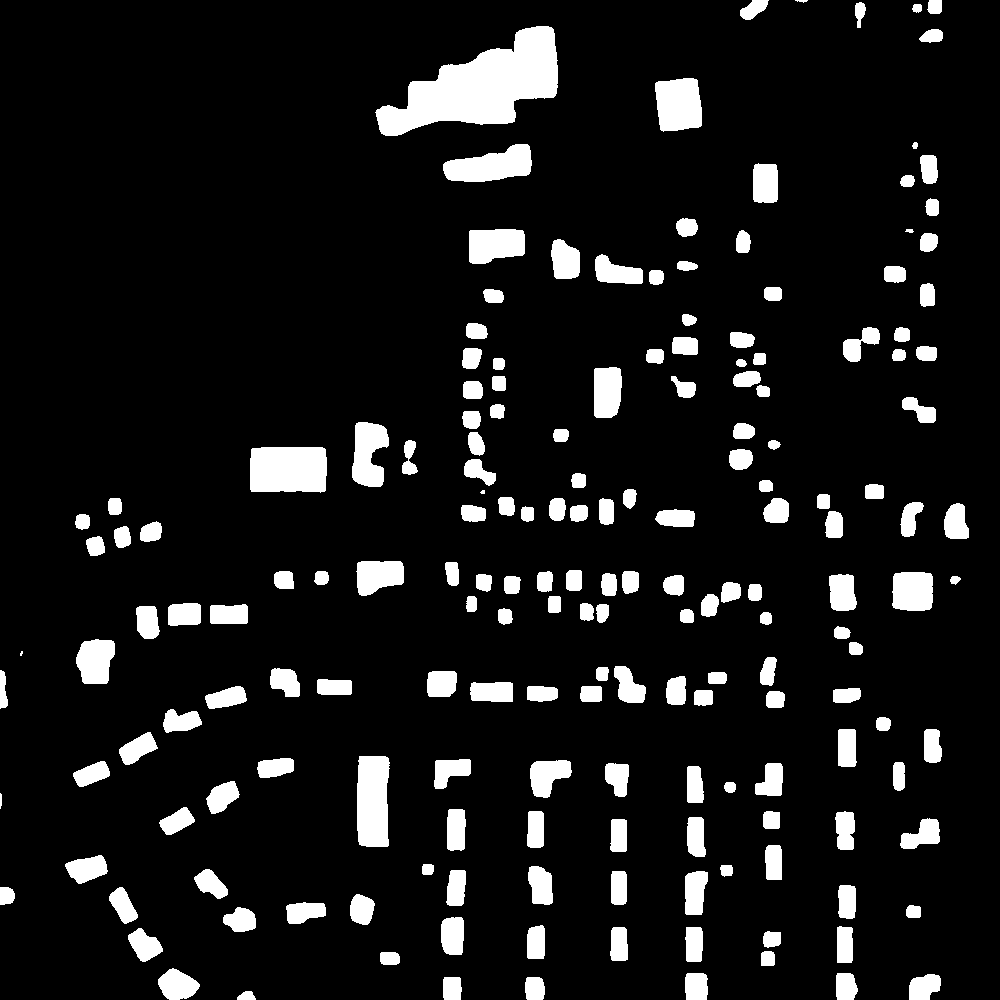}
    & \qimg{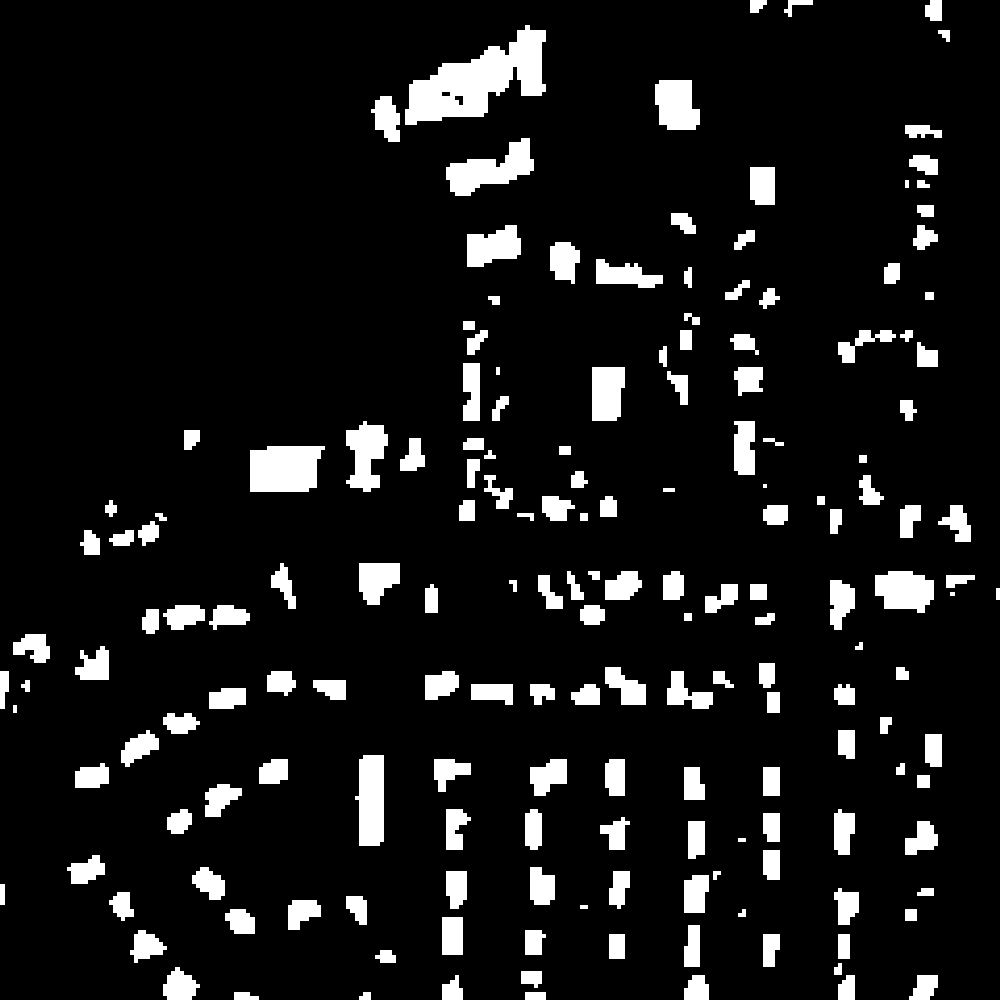}
    & \qimg{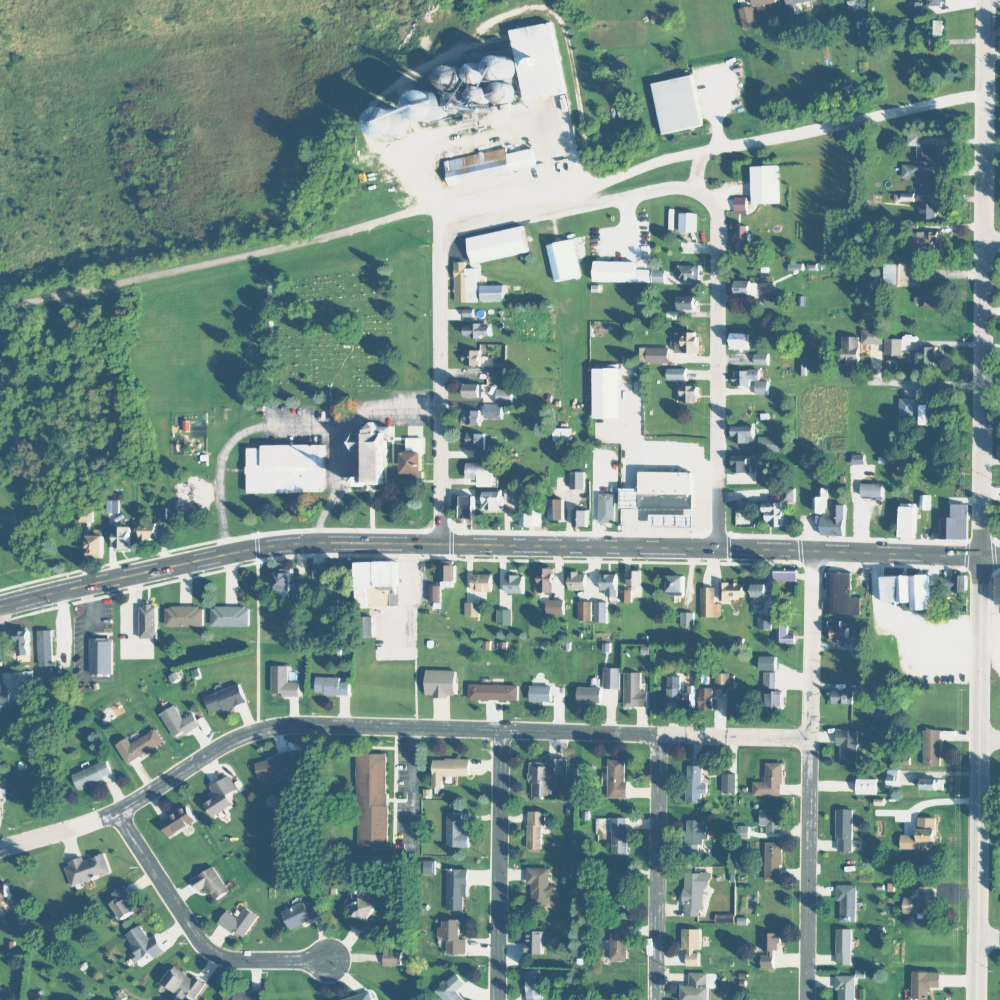}
    & \qimg{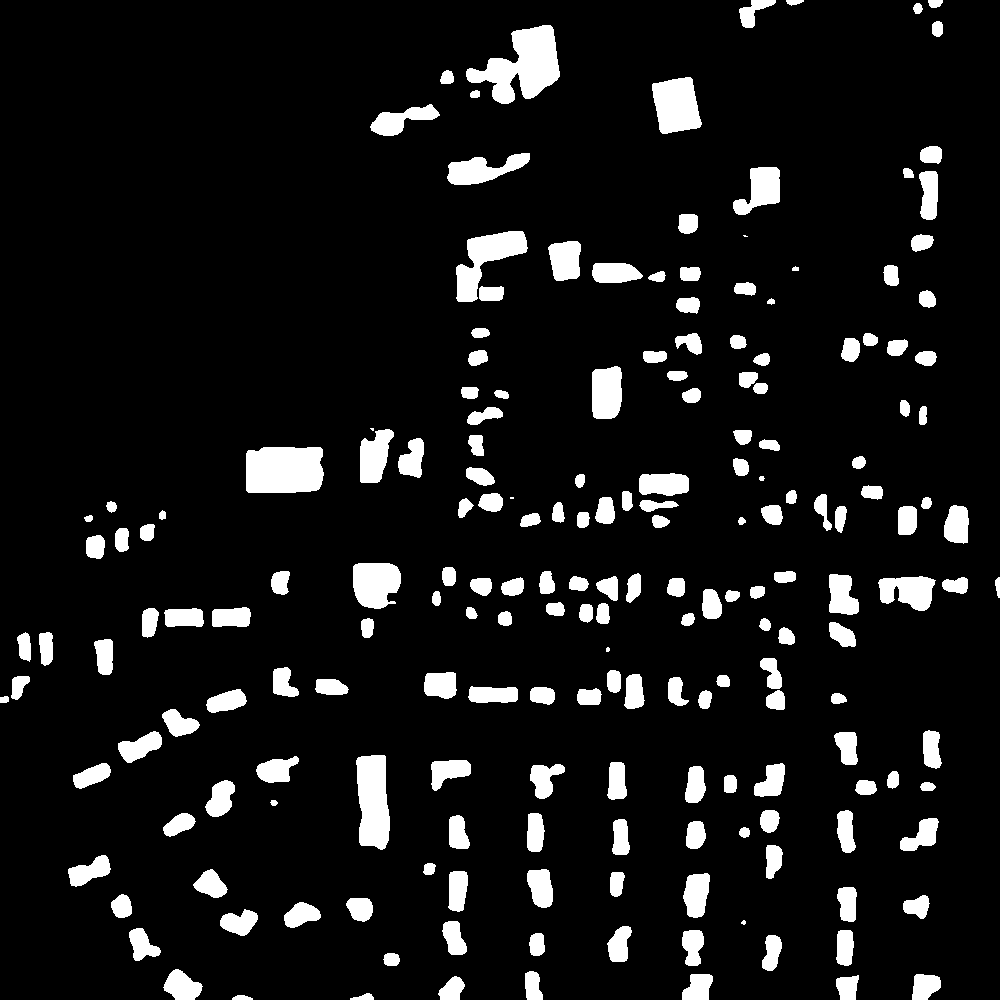}
    \\[\imggap]

    \rotatebox{90}{\small Road Detection}
    & \qimg{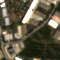}
    & \qimg{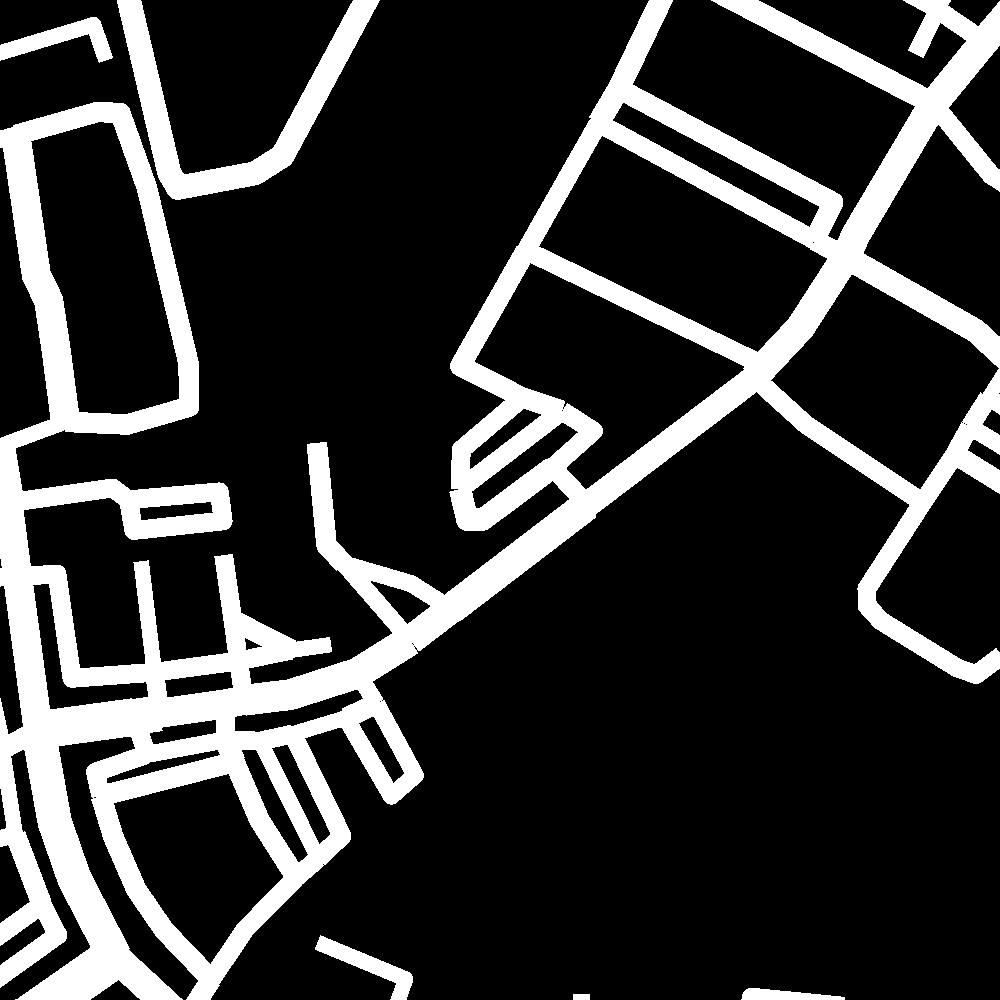}
    & \qimg{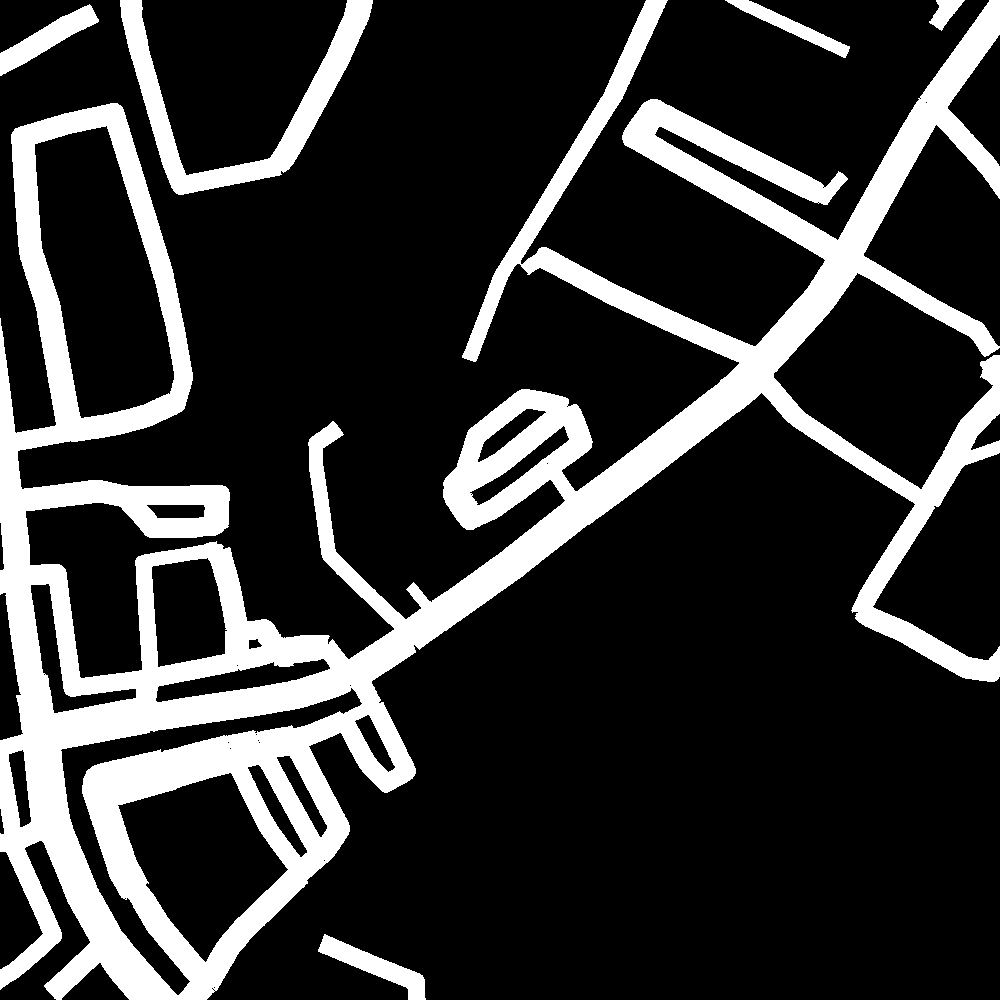}
    & \qimg{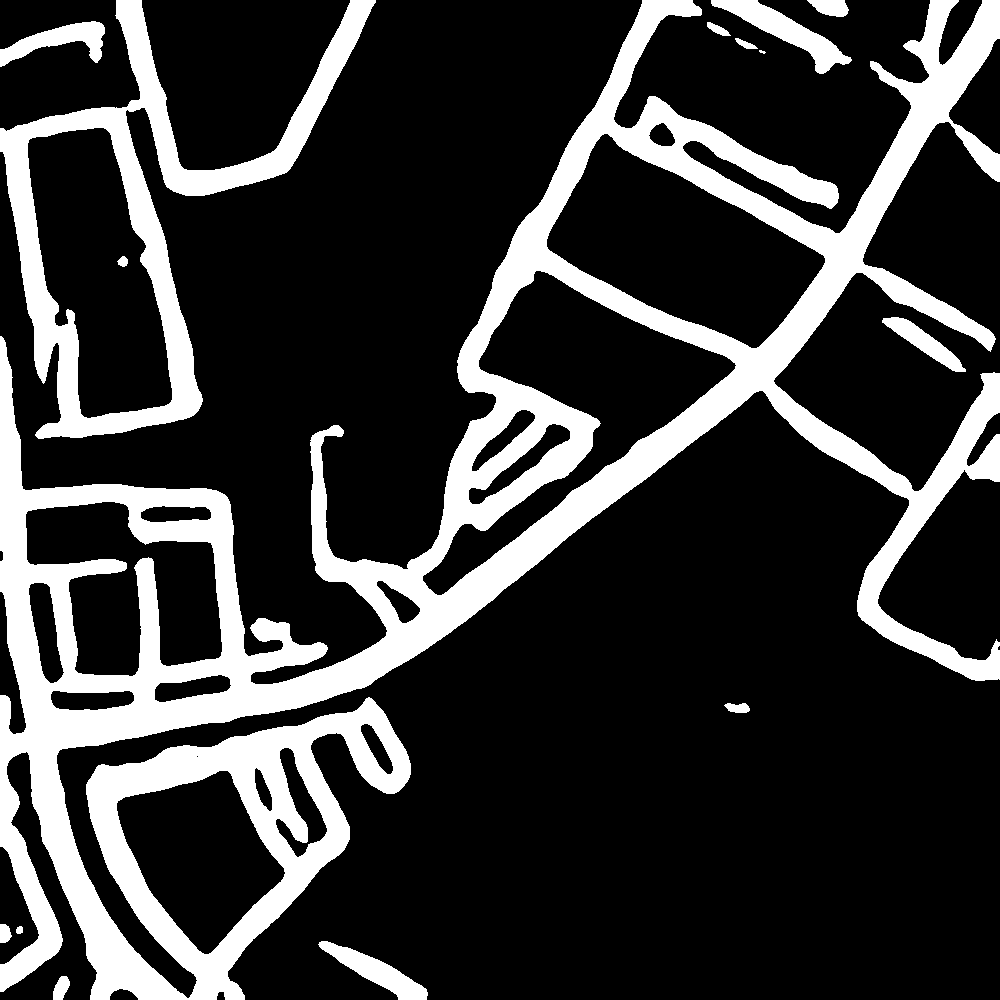}
    & \qimg{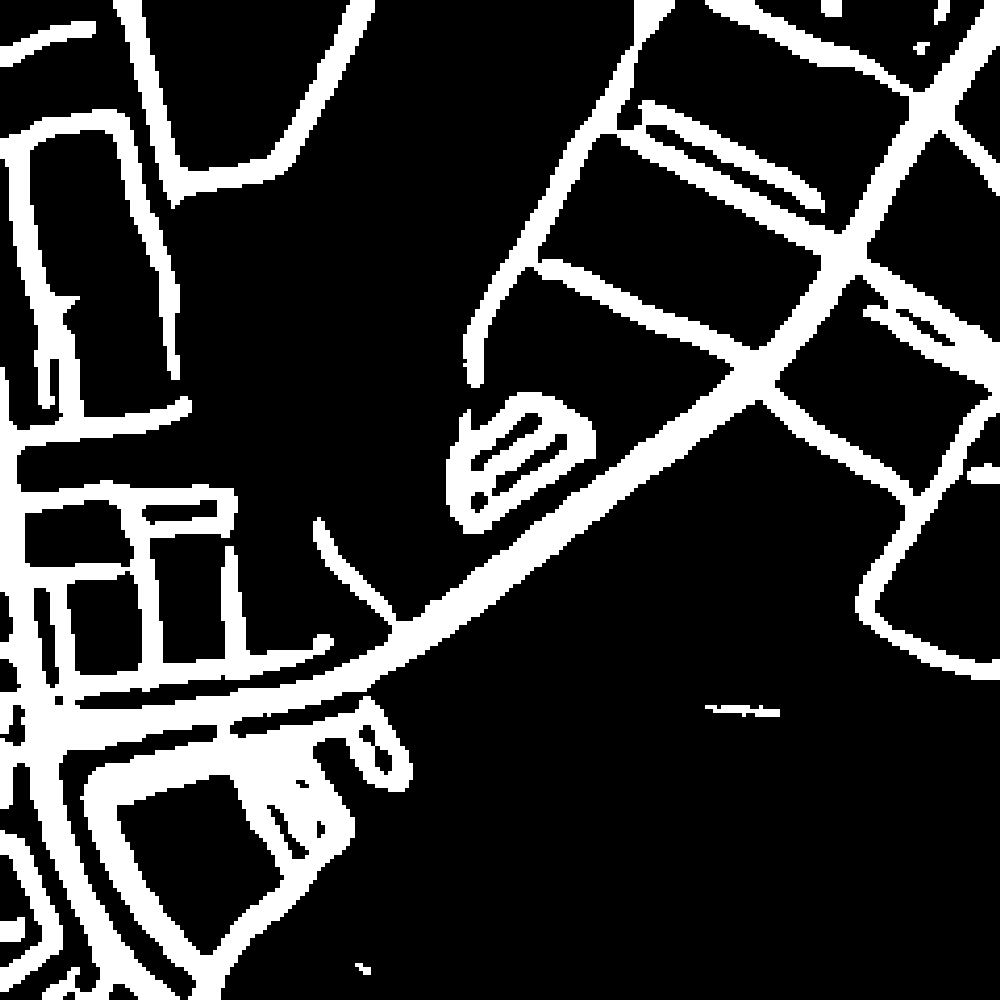}
    & \qimg{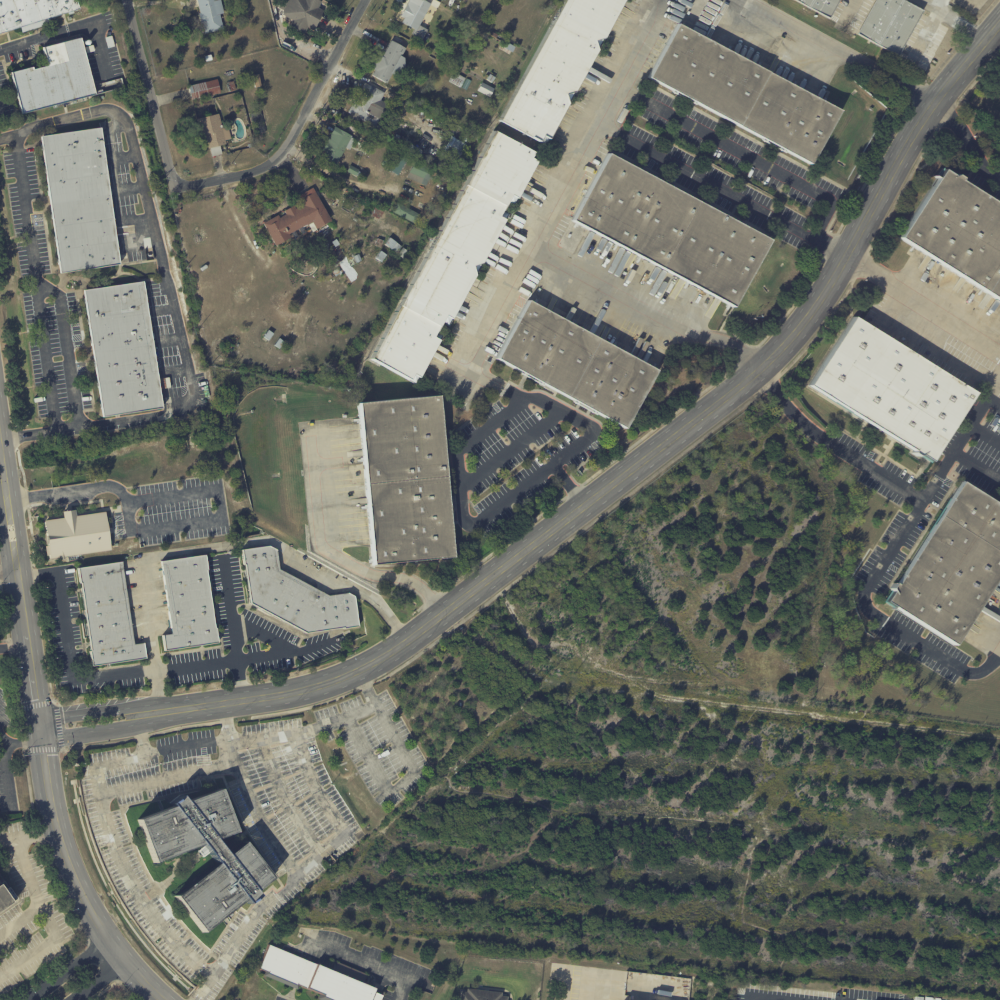}
    & \qimg{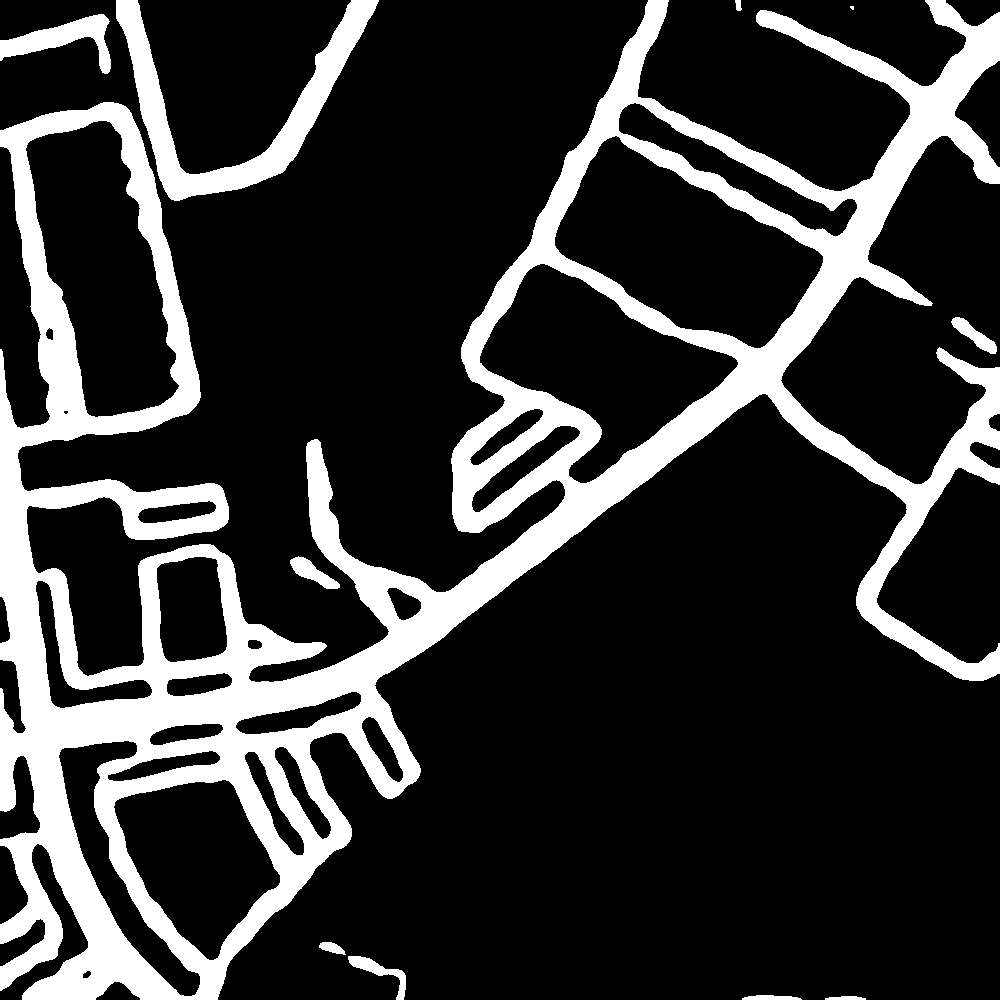}
    \\[\imggap]

    \rotatebox{90}{\small \quad Vermont LC}
    & \qimg{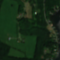}
    & \qimg{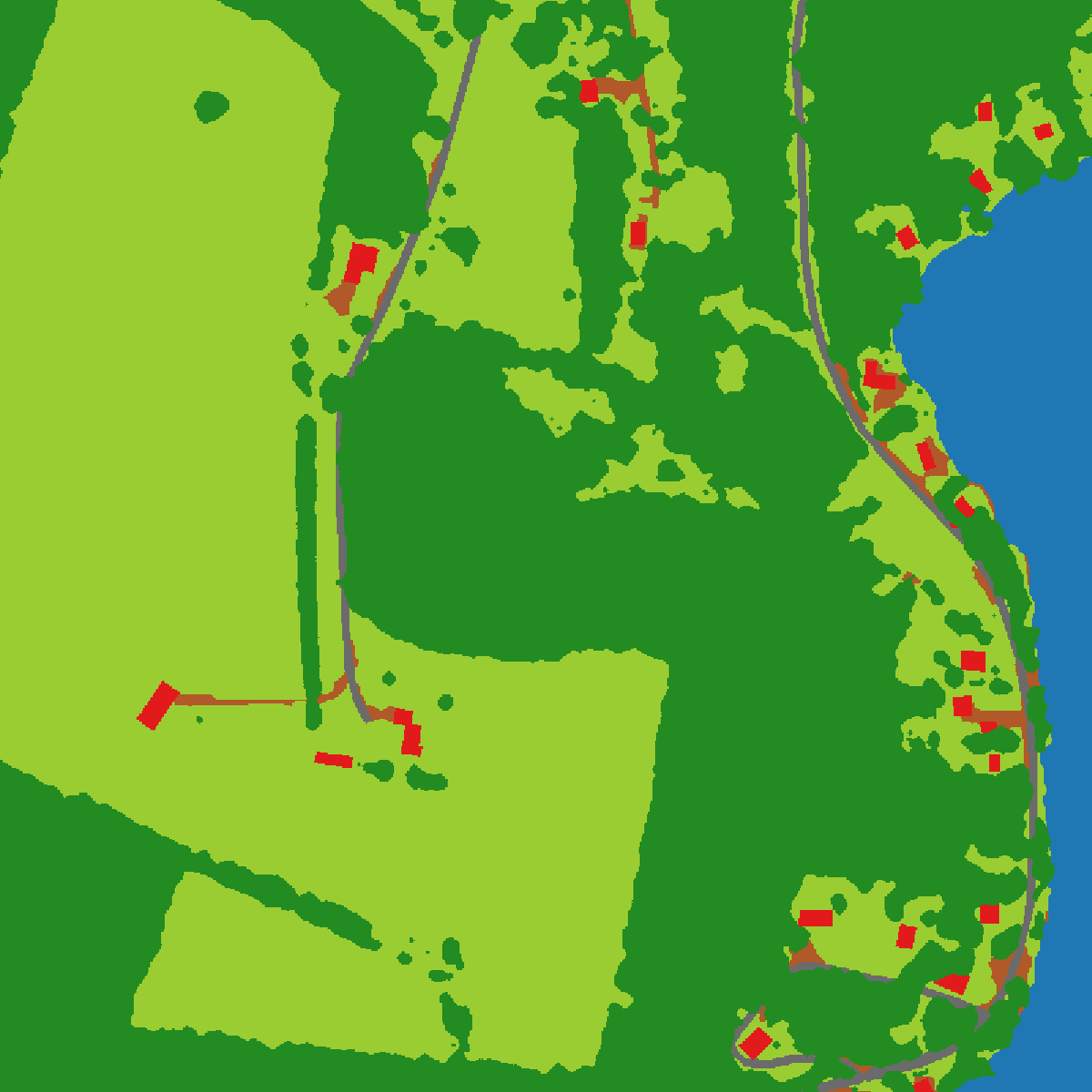}
    & \qimg{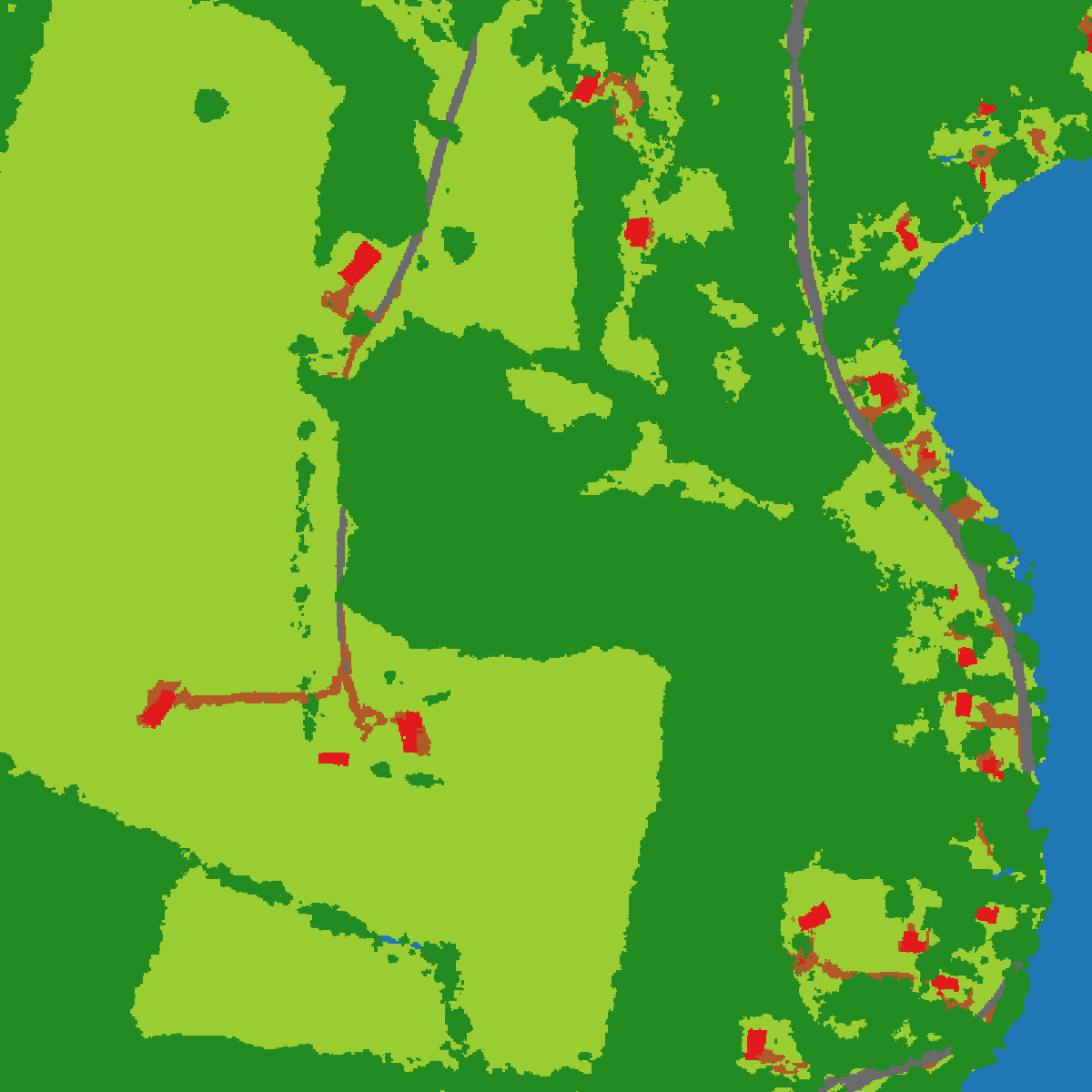}
    & \qimg{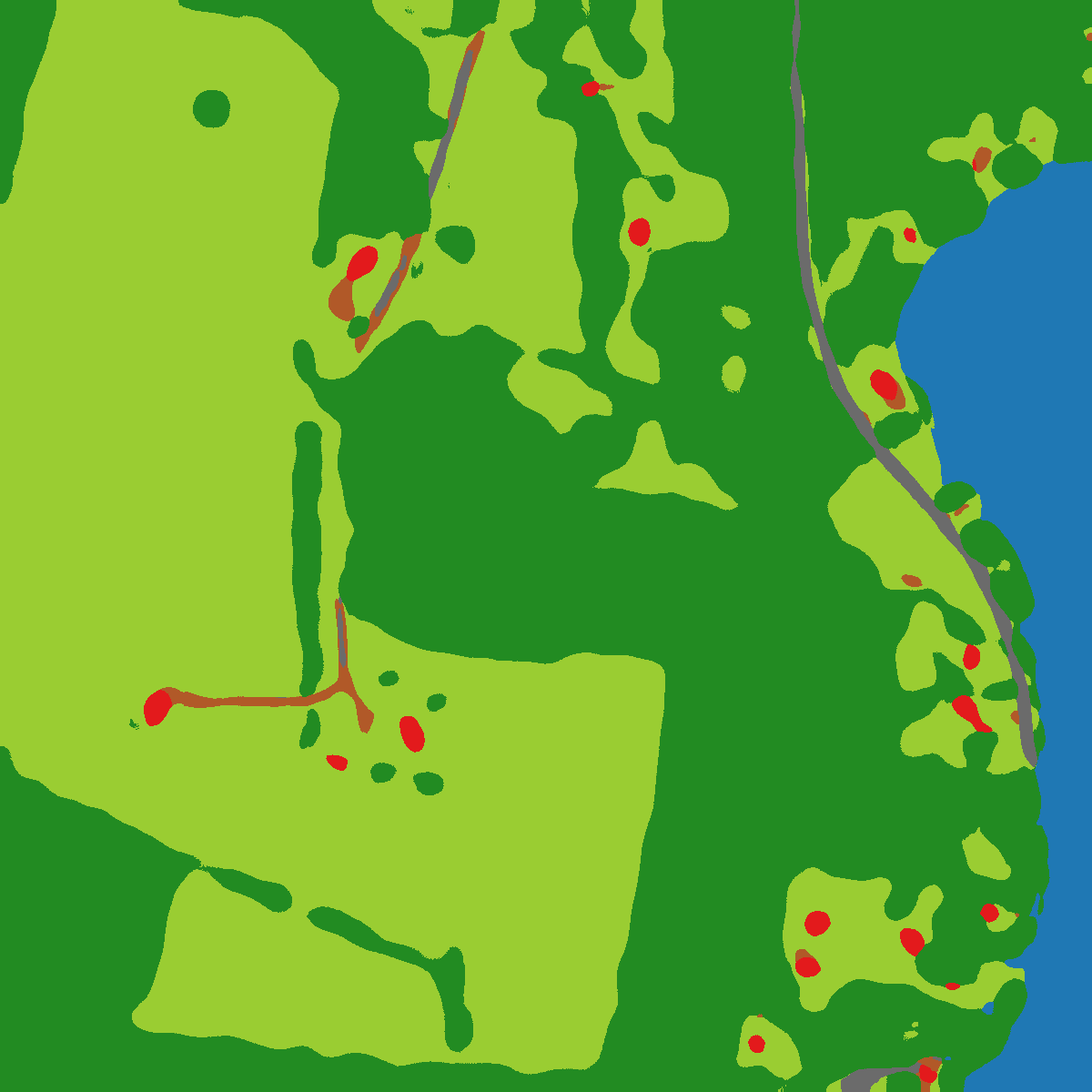}
    & \qimg{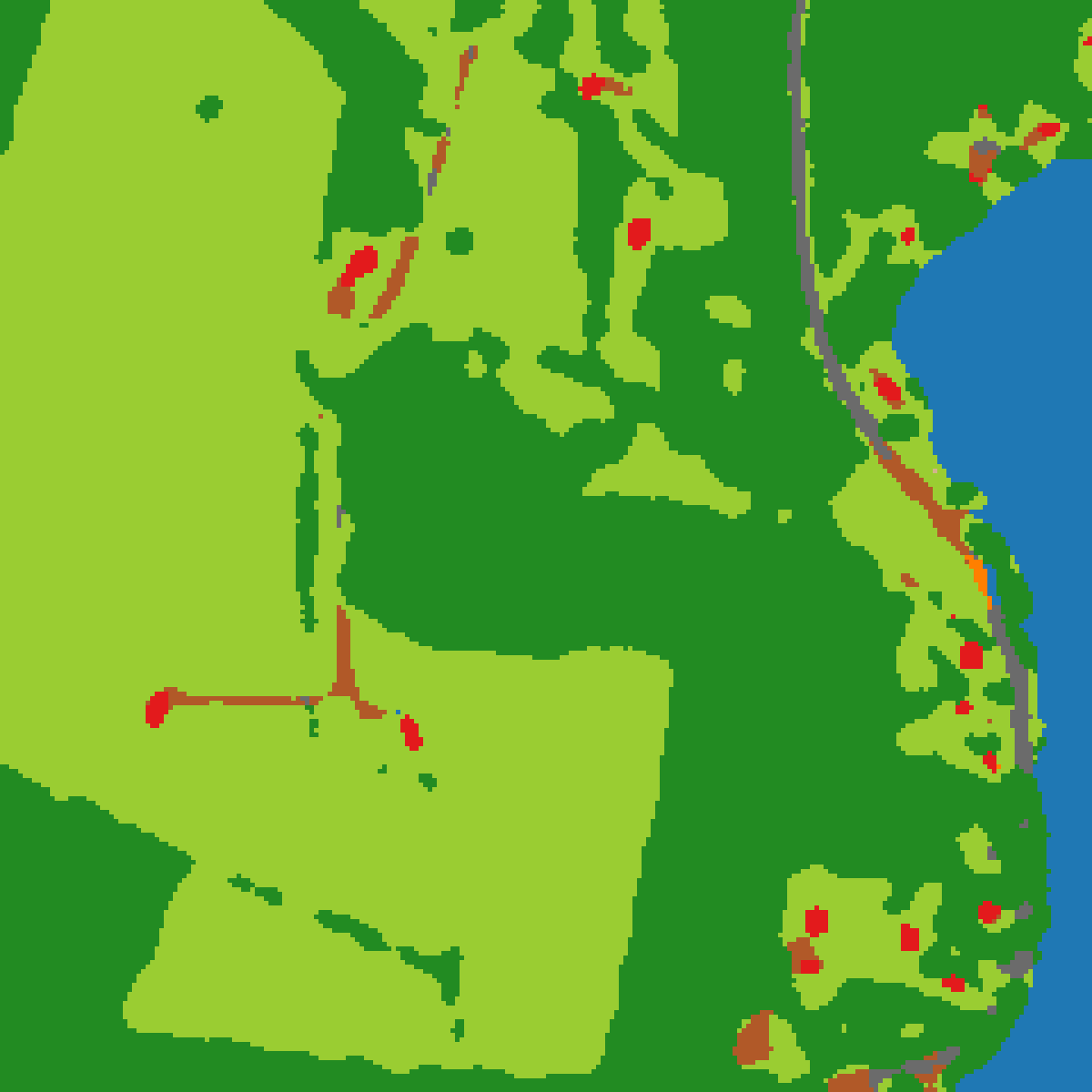}
    & \qimg{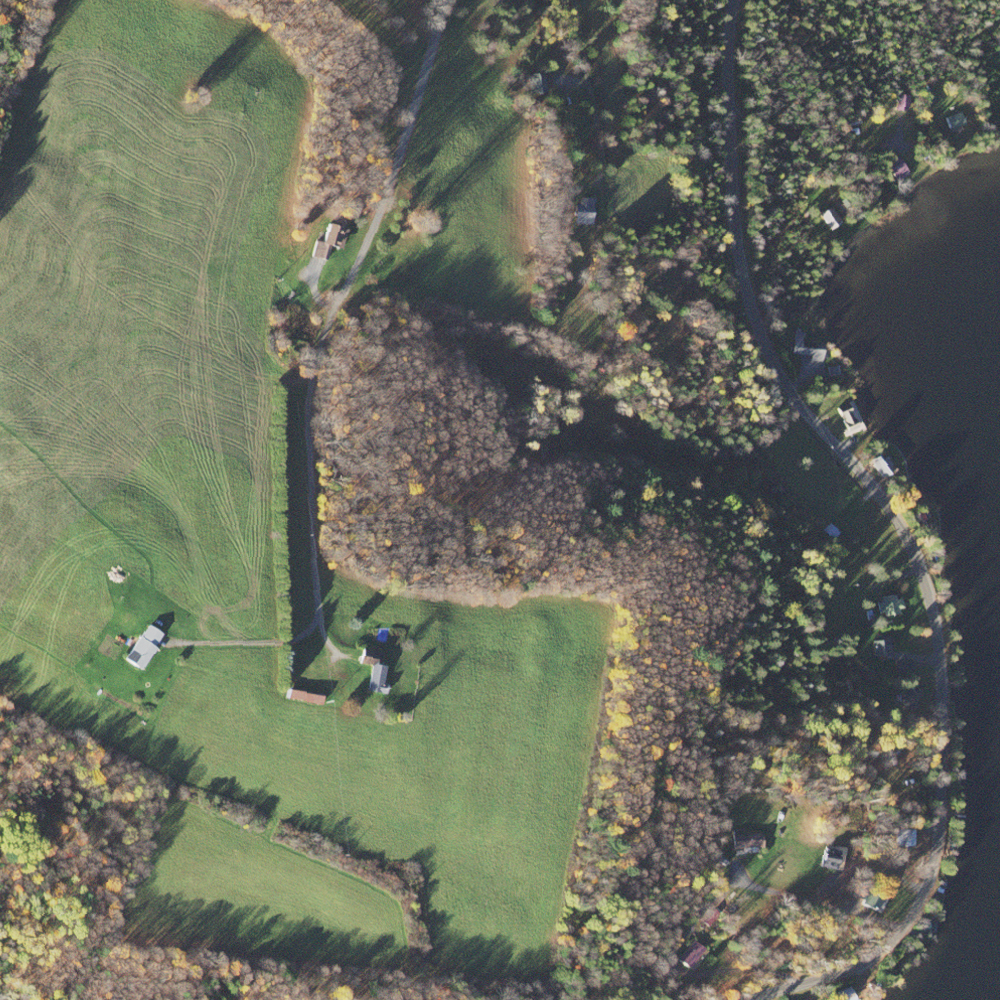}
    & \qimg{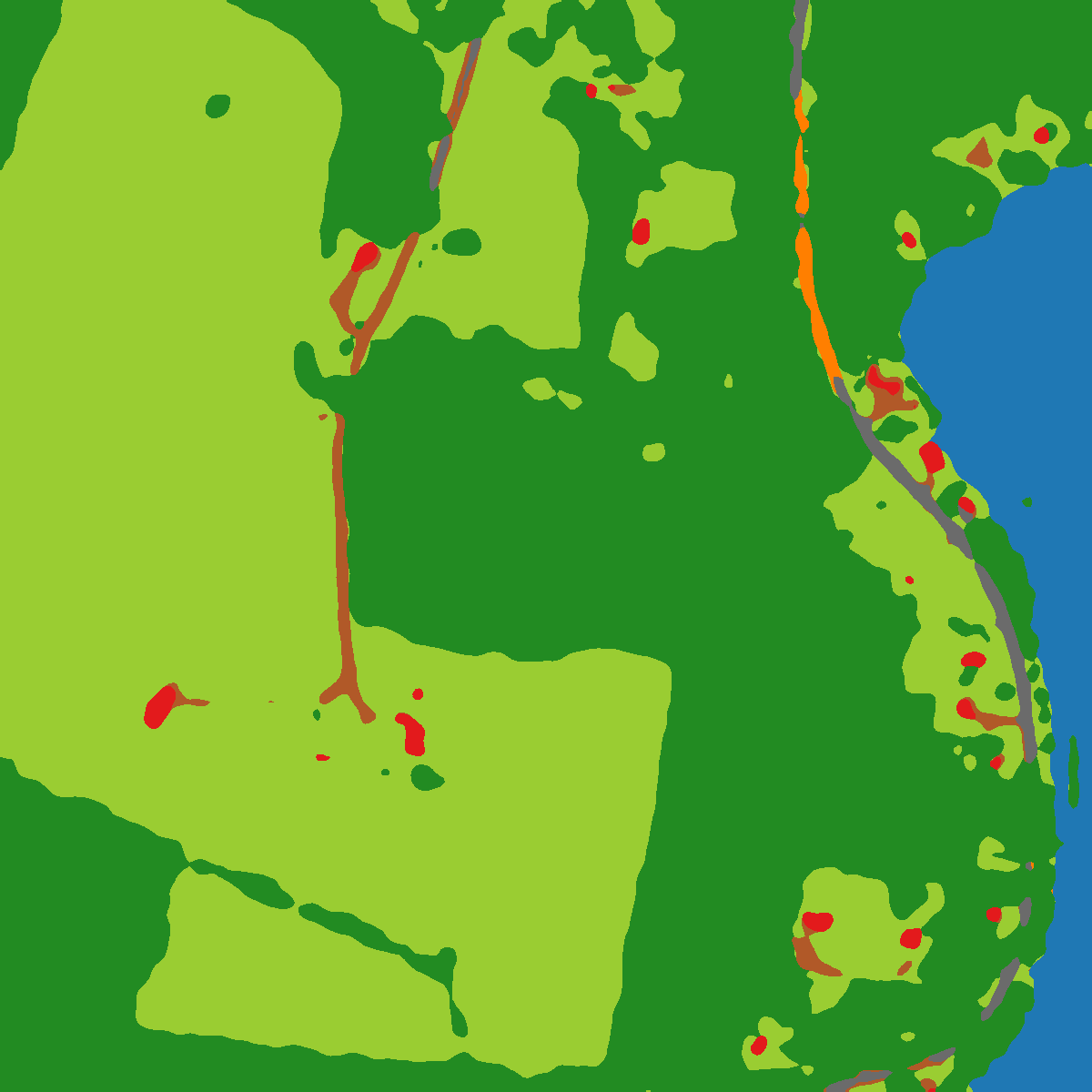}
    \\[\imggap]

    \rotatebox{90}{\small ChesapeakeRSC}
    & \qimg{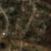}
    & \qimg{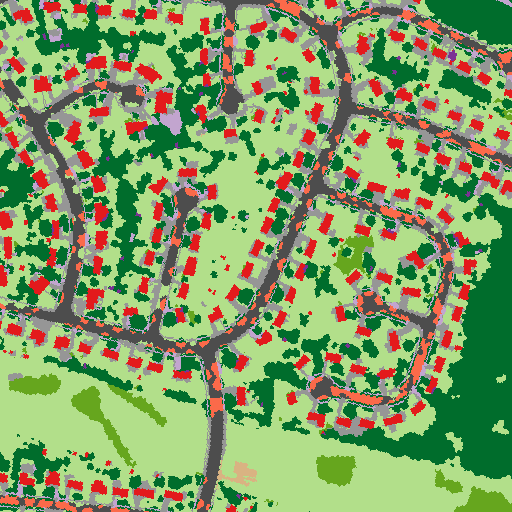}
    & \qimg{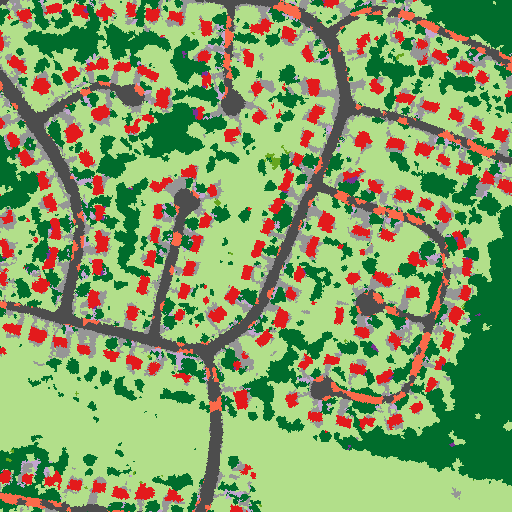}
    & \qimg{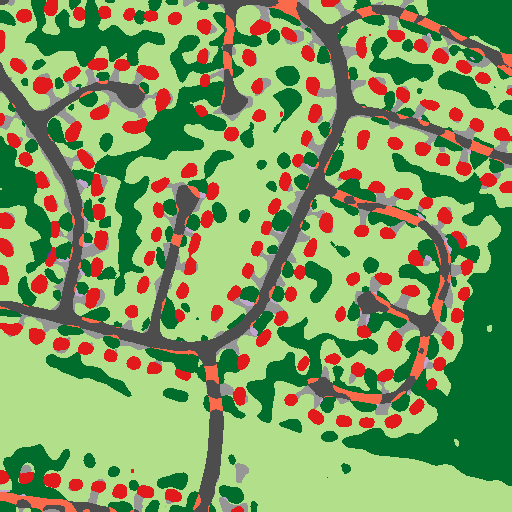}
    & \qimg{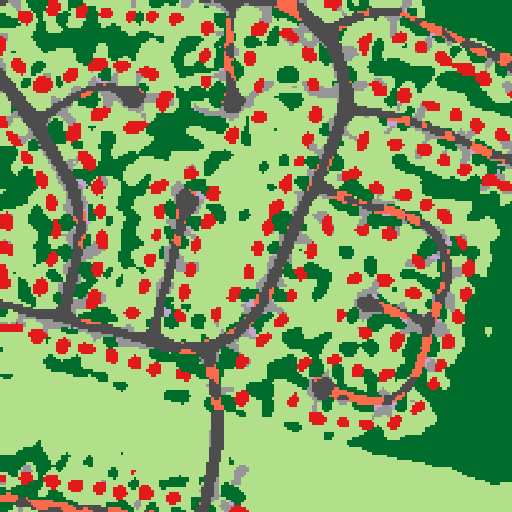}
    & \qimg{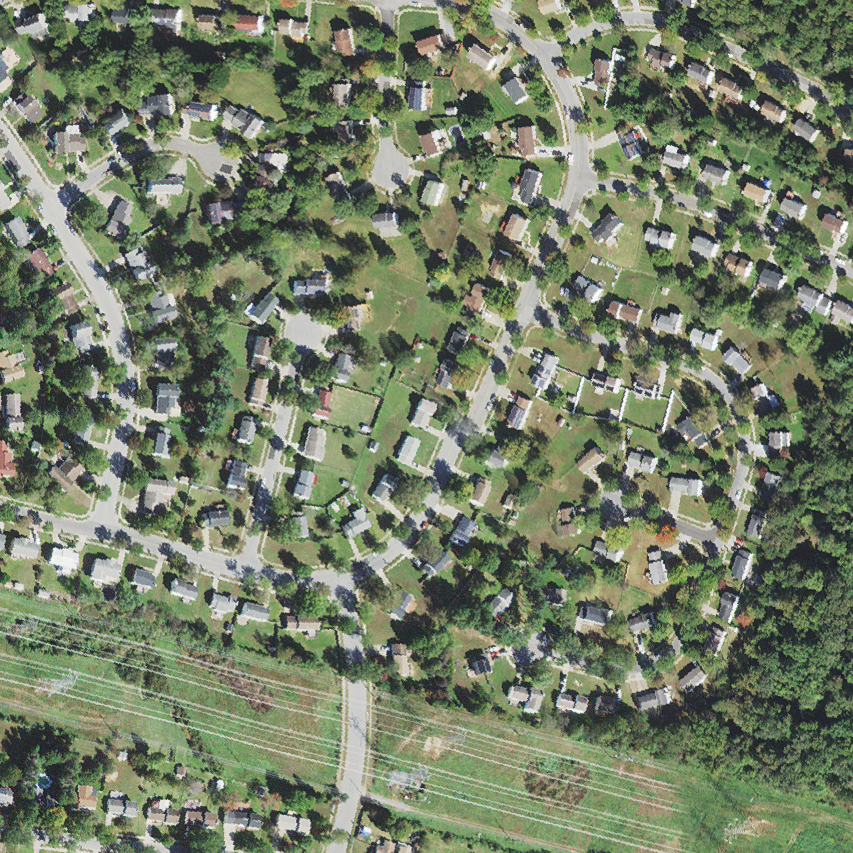}
    & \qimg{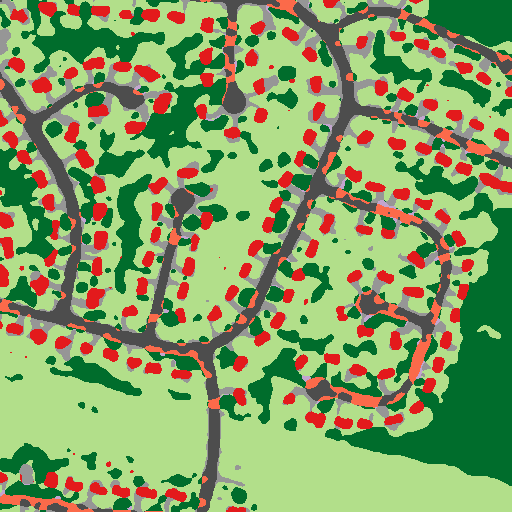}
    \\[\imggap]

    \rotatebox{90}{\small \quad PASTIS-1m}
    & \qimg{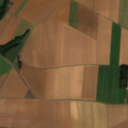}
    & \qimg{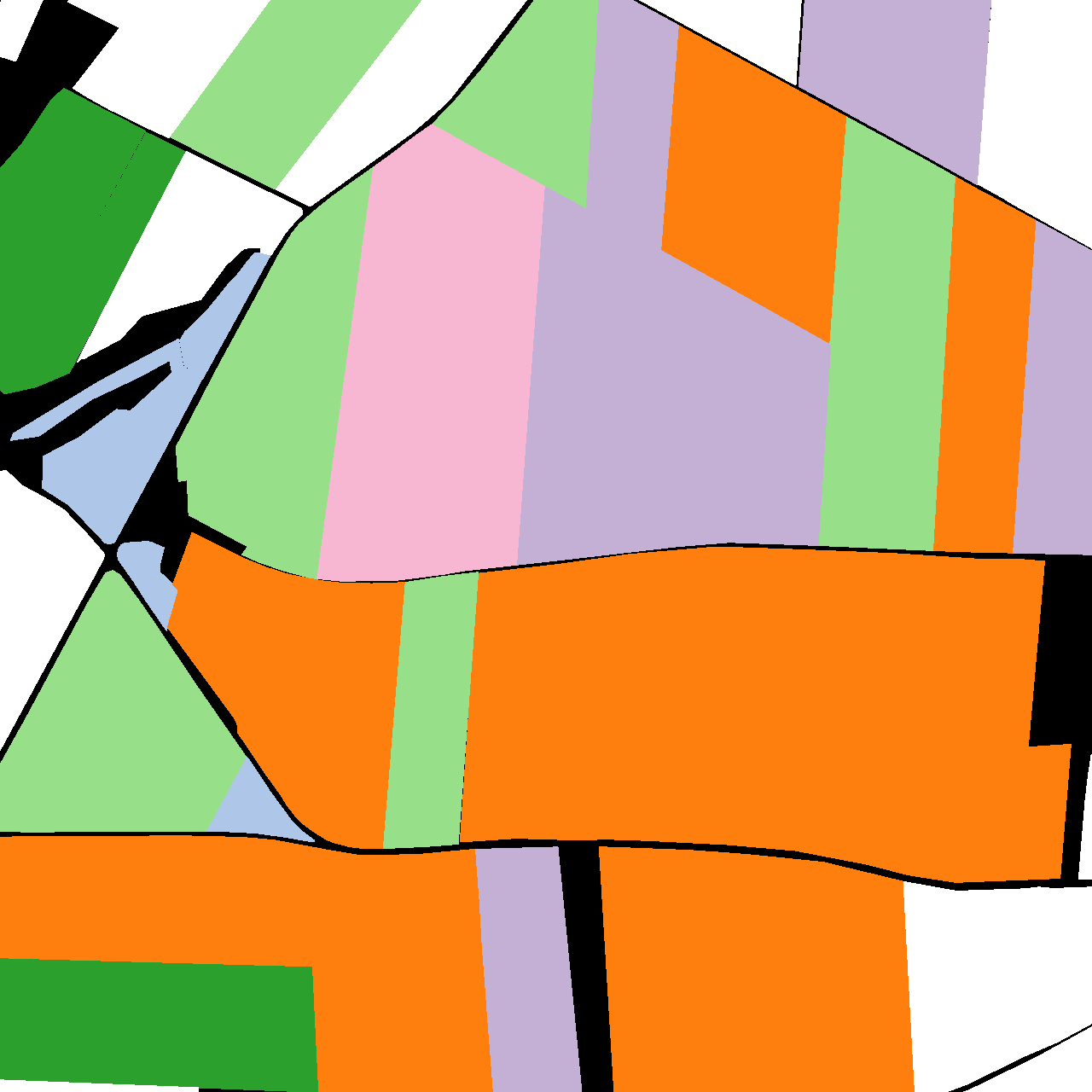}
    & \qimg{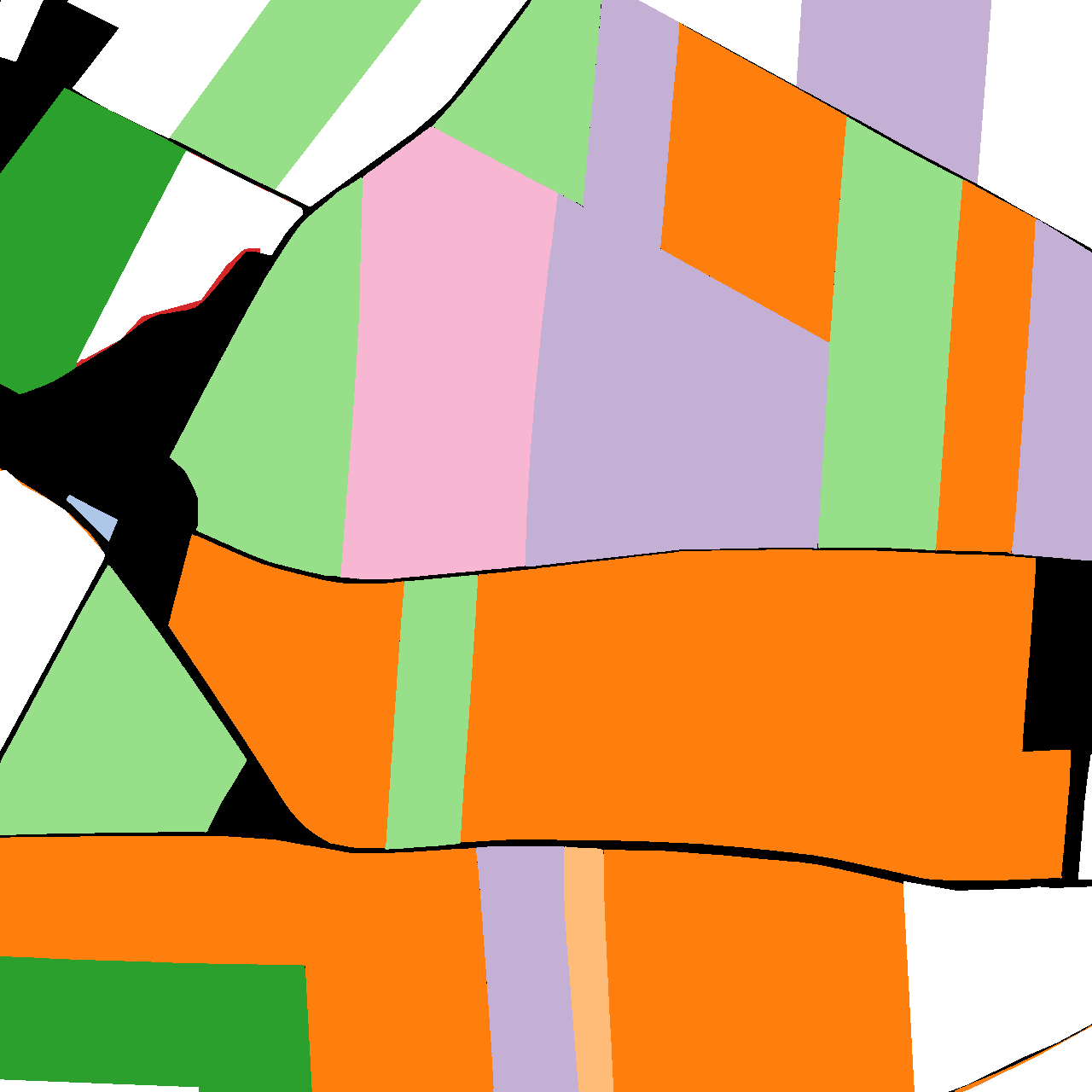}
    & \qimg{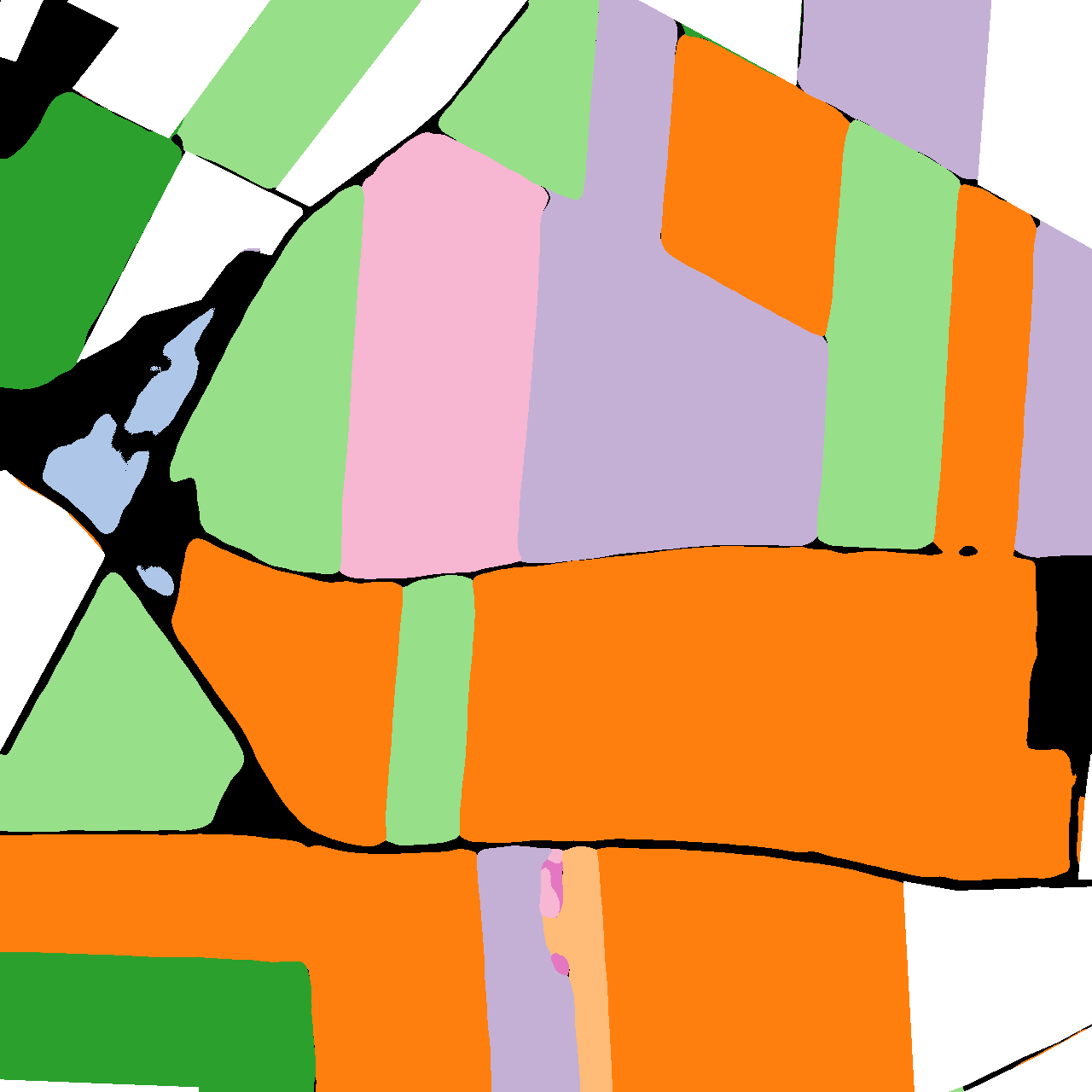}
    & \qimg{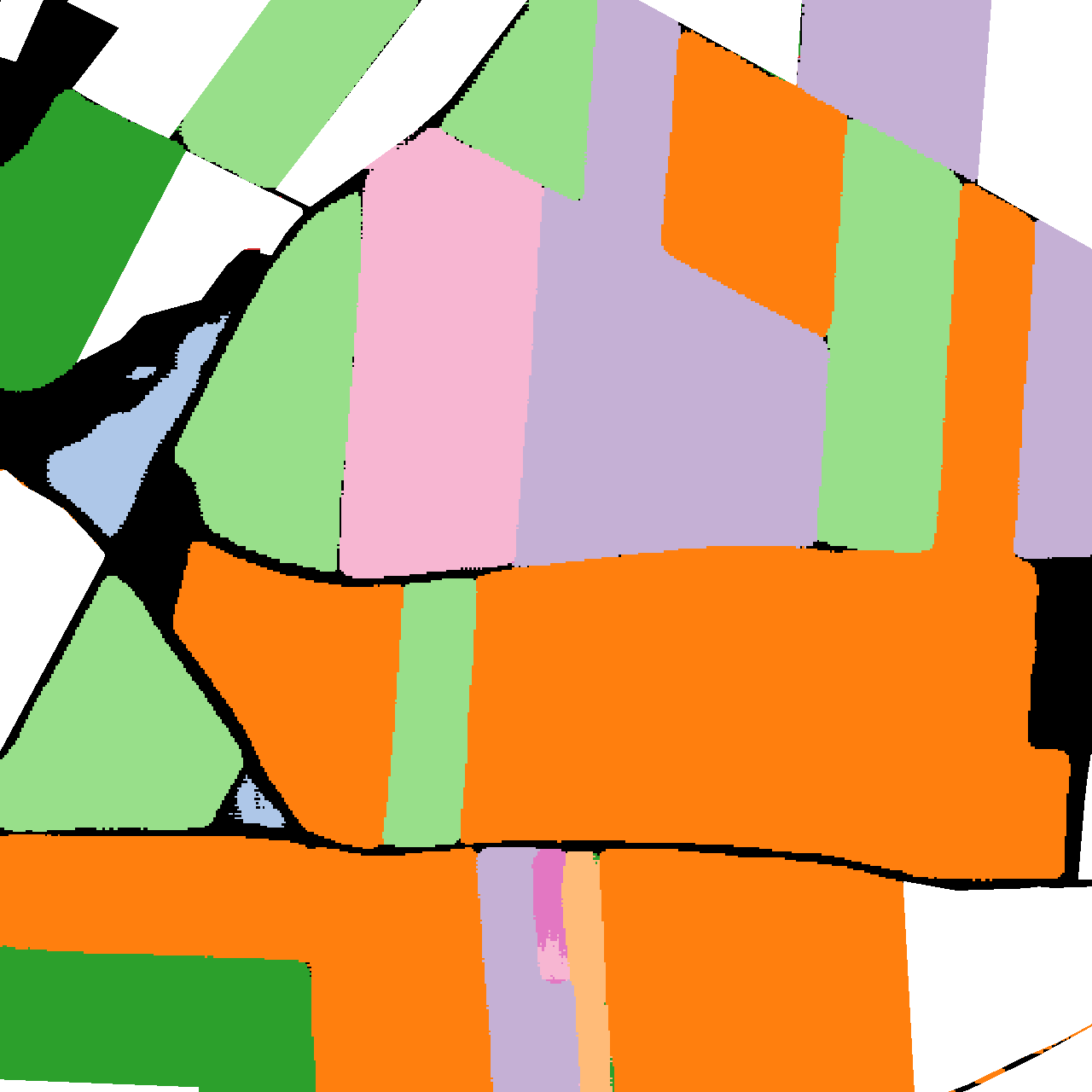}
    & \qimg{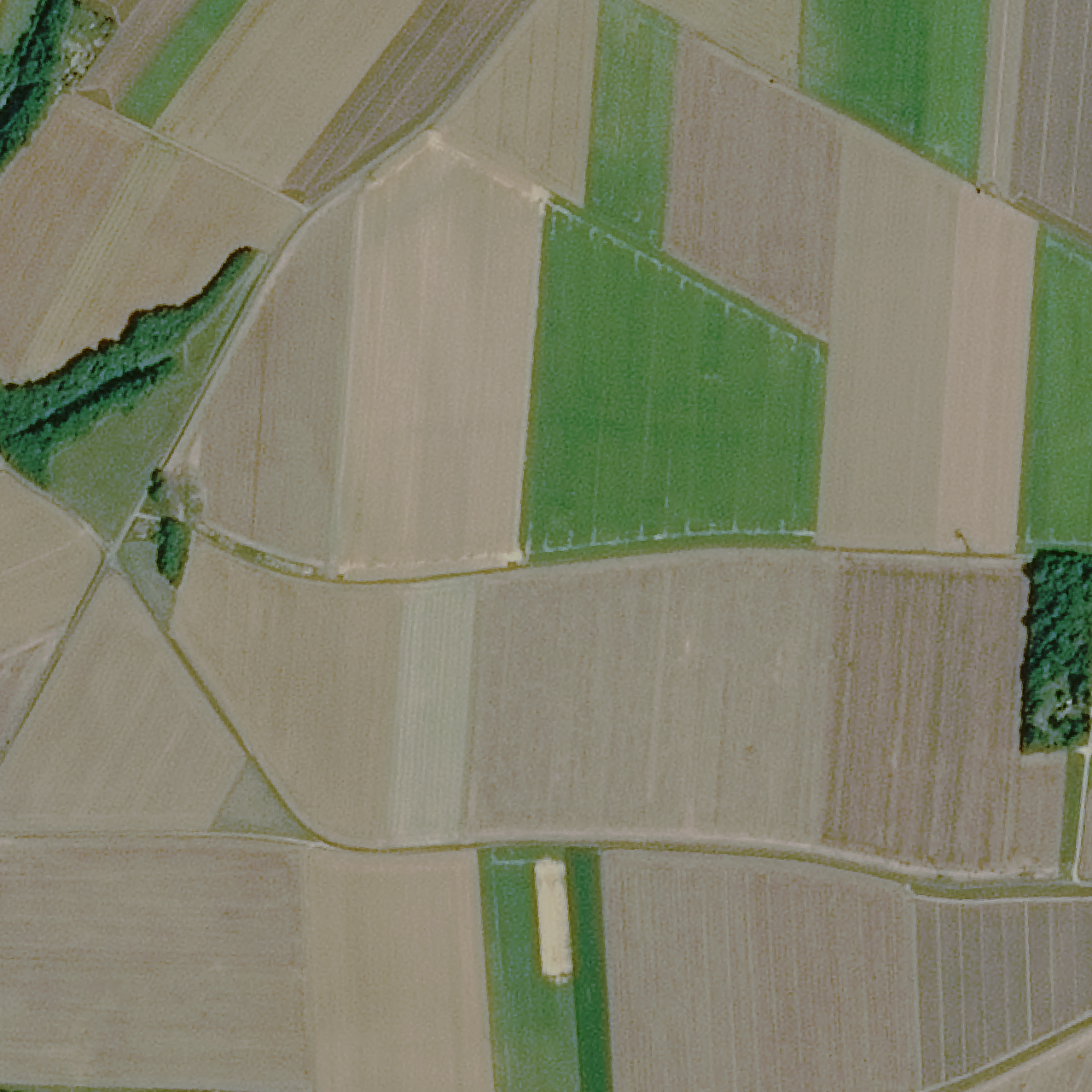}
    & \qimg{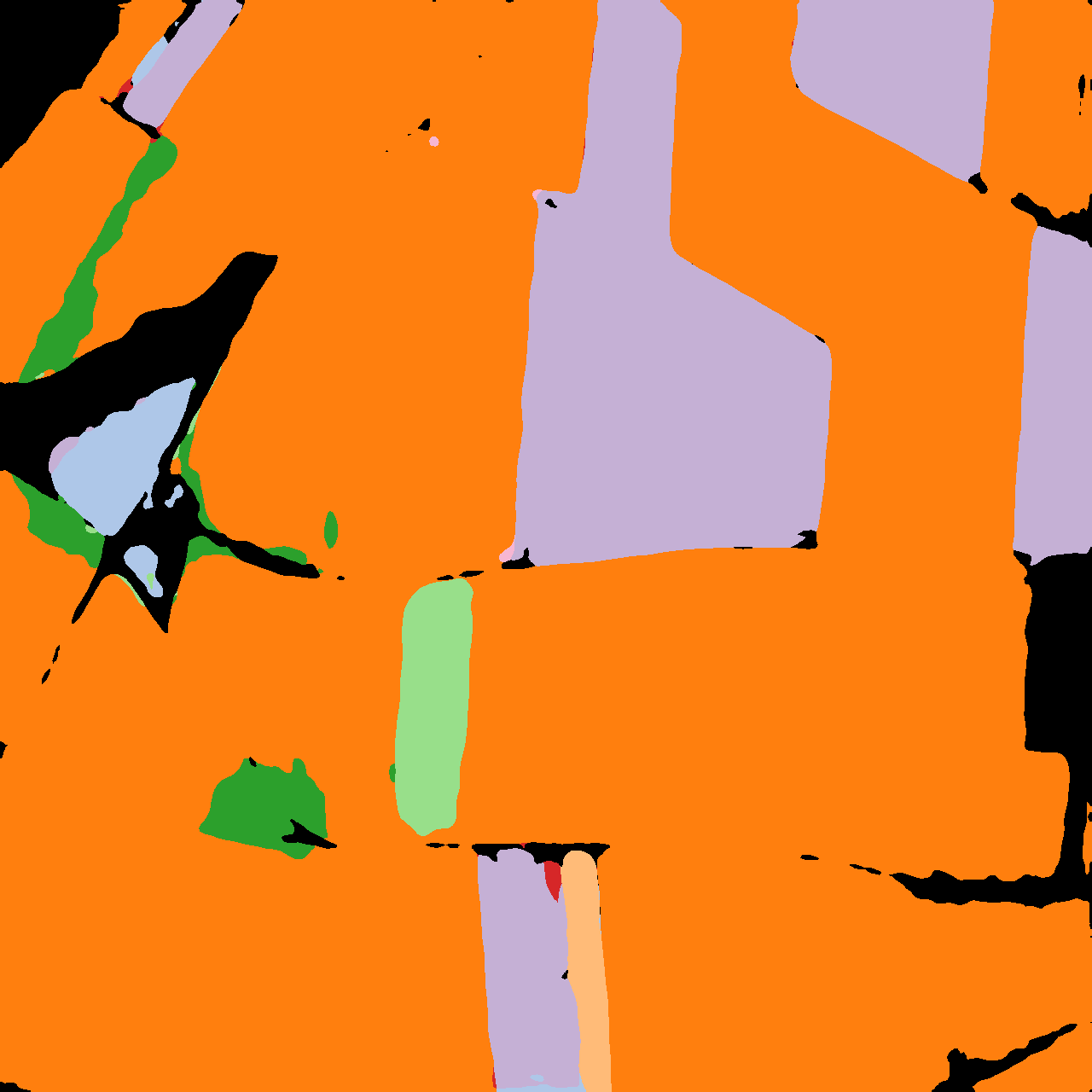}
    \\[\imggap]

    \rotatebox{90}{\small \quad FLAIR-HUB}
    & \qimg{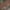}
    & \qimg{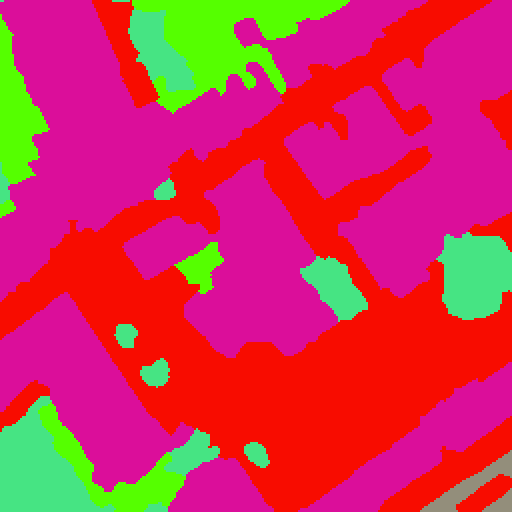}
    & \qimg{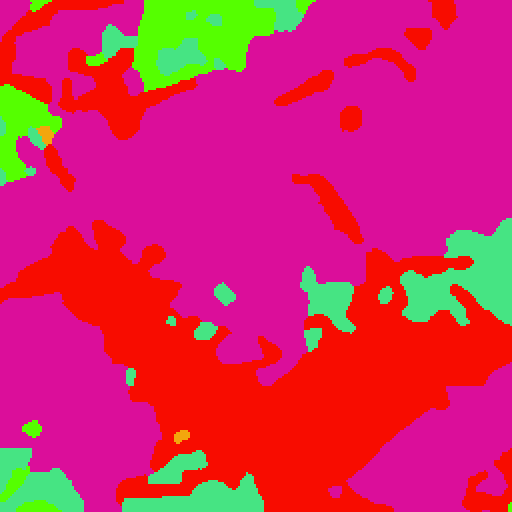}
    & \qimg{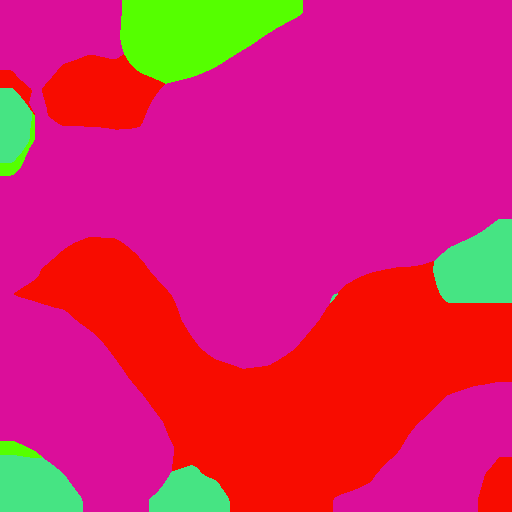}
    & \qimg{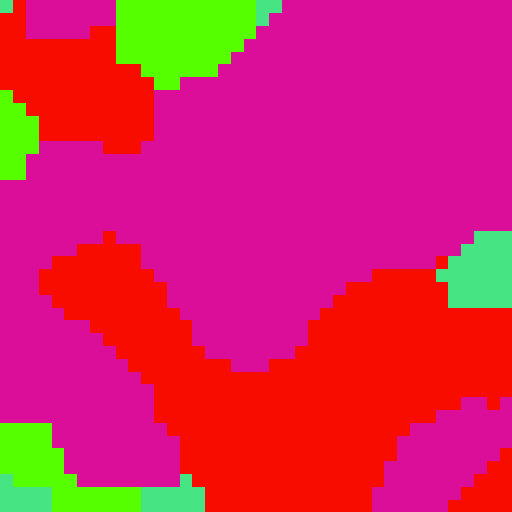}
    & \qimg{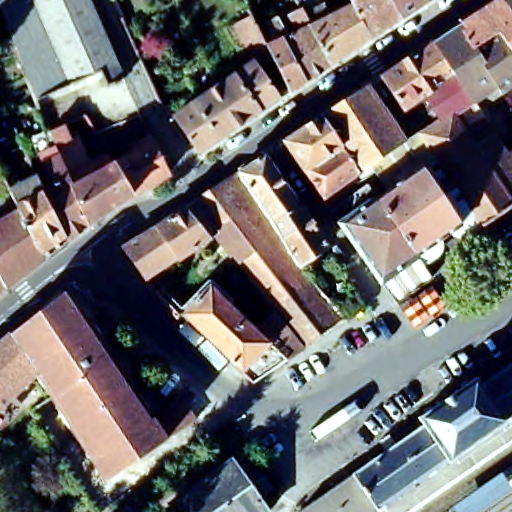}
    & \qimg{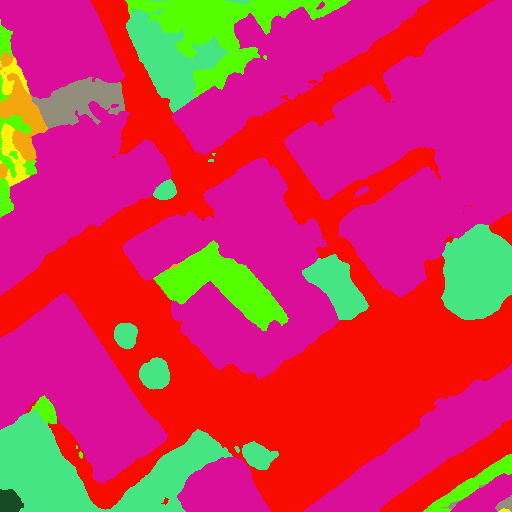}

\end{tabular}
}
\caption{\textbf{Qualitative comparison.}
\ModelName{}, \FlowModelName{}, and SERA-H predict high-resolution semantic maps
from 10\,m Sentinel-2 (S2) time series, while Swin VHR operates directly
on the VHR reference imagery (0.2--1.5\,m).
Only one Sentinel-2 observation is shown. Despite the coarse inputs, MOSS recovers fine-scale structures
and sharp semantic boundaries.}
  \label{fig:exp:quali}
\end{figure*}

We report quantitative results on GeoSR-Bench-TS
(\cref{tab:geo_sr_bench_ours_reorganized}), PASTIS-1m and FLAIR-HUB (\cref{tab:flair_and_pastis_results}), and qualitative comparisons in \cref{fig:exp:quali}.
We follow the original benchmarks' conventions, reporting macro F1 and F1 of the positive class for the binary tasks on GeoSR-Bench-TS and mIoU on others.

\paragraph{Temporal information is critical.}
Across all four GeoSR-Bench-TS datasets, even a simple
U-TAE~\citep{garnot2021panoptic} operating at the native Sentinel-2 resolution outperforms every single-date Sentinel-2 baseline, including those using image super-resolution, by $+1.8$ to $+3.7$ F1 points.
This highlights the importance of exploiting temporal information rather than simply increasing the resolution of individual acquisitions.
\vspace{-0.1 em}

\paragraph{Direct semantic prediction outperforms image super-resolution.}
Given the same Sentinel-2 time series, \ModelName{} outperforms the two-stage Sen2SRLite+U-TAE pipeline on all four GeoSR-Bench-TS tasks, with F1 gains of $+2.3$ to $+11.4$ points and consistently lower boundary Chamfer distances.
This holds despite Sen2SRLite~\citep{aybar2026radiometrically}
being pretrained on a large super-resolution corpus, whereas
\ModelName{} is trained on only 1,440 samples per task.
These results favor optimizing directly for semantic prediction rather than relying on intermediate image reconstruction.
\vspace{-0.1 em}

\paragraph{\ModelName: simple, efficient, and accurate.}
Despite its simple and lightweight architecture, our baseline \ModelName{} outperforms SERA-H on three of four GeoSR-Bench-TS tasks, using only 3.1\,M parameters compared with 41.8--46.6\,M, and requiring $15$--$34\times$ fewer FLOPs.
Remarkably, it even surpasses Swin operating on 0.6\,m NAIP
imagery by $+5.1$ F1 points on Vermont LC, while matching its
accuracy on ChesapeakeRSC, despite relying exclusively on
10\,m Sentinel-2 time series.
As illustrated in \cref{fig:exp:quali}, \ModelName{} recovers
fine-scale structures barely discernible in individual acquisitions.
These results demonstrate that accurate SRSS does not require
large, computationally expensive architectures.
Moreover, increasing the upsampling factor of competing methods does not systematically improve accuracy, whereas MOSS directly adapts to the target resolution.

\paragraph{\FlowModelName: {I}mproved realism and boundary localization.}
\FlowModelName{} achieves lower P-KID
and boundary Chamfer distance than \ModelName{} {on all four GeoSR-Bench-TS, while improving F1 on three of them}.
The qualitative comparisons in \cref{fig:exp:quali} illustrate
how generative modeling produces sharper boundaries and more
realistic fine-scale structures.
Importantly, improvements in boundary localization indicate that these benefits extend beyond distributional realism.
Despite iterative sampling, \FlowModelName{} requires approximately $10\times$ fewer FLOPs than SERA-H ($\times4$).
\begin{table}[!t]
  \centering
  \caption{\textbf{Super-resolved semantic segmentation on FLAIR-HUB
    and PASTIS-1m.}
    Inputs include orthophotography (Ortho, 0.2\,m), SPOT-6
    images (SPOT, 1.5\,m), and
    Sentinel-2 time series (S2-TS, 10\,m).
    Model-name colors distinguish
    \captionhl{singlebg}{single-date VHR} and
    \captionhl{temporalbg}{multi-temporal methods}.
    Cell color goes from best value of the column (\captionhl{hmhigh!70!white}{green}) to same as or worse than U-TAE (white); \captionhl{singlebg}{single-date VHR} excluded from best value. P-KID is reported $\times 10^2$.
  }
  \label{tab:flair_and_pastis_results}
  \hmset{fm}{46.5}{34.2} \hmset{fk}{0.5}{5.5} \hmset{fc}{6.2}{7.7} %
\hmset{pm}{66.3}{62.5} \hmset{pk}{0.5}{10.5} \hmset{pc}{7.1}{8.2} %
\resizebox{\linewidth}{!}{%
  \begin{tabular}{l@{\;\;}c@{\;\;}c@{\;\;}cccc}
    \toprule
    \textbf{Model} &
    \shortstack{\textbf{Param.}\\$\times10^6$} &
    \shortstack{\textbf{SR}\\\textbf{ratio}} & \bf Input  &
    mIoU $\uparrow$ & P-KID $\downarrow$ & Cham $\downarrow$ \\
    \midrule
    \multicolumn{7}{c}{\textbf{FLAIR-HUB}} \\
    \midrule
    \hmname{singlebg} \textcolor{gray}{Swin+UPerNet} &
    \textcolor{gray}{89.4}& \textcolor{gray}{$\times
    1$} & \textcolor{gray}{Ortho} & \hm[\textcolor{gray}]{fm}{64.1}  &
    \hm[\textcolor{gray}]{fk}{1.7} & \hm[\textcolor{gray}]{fc}{2.8} \\
    \hmname{singlebg} \textcolor{gray}{Swin+UPerNet}&
    \textcolor{gray}{89.2} & \textcolor{gray}{$\times 1$} &
    \textcolor{gray}{SPOT}
    & \hm[\textcolor{gray}]{fm}{43.5} & \hm[\textcolor{gray}]{fk}{5.0} &
    \hm[\textcolor{gray}]{fc}{5.2} \\
    \greyrule
    \hmname{temporalbg} U-TAE (LC-G) & 0.9 & $ \times 1 $ & S2-TS
    & \hm{fm}{34.2} & \hm{fk}{5.5} & \hm{fc}{7.7} \\
    \hmname{temporalbg} THREASURE-Net & 1.1 & $\times 4$ & S2-TS
    & \hm{fm}{45.4} & \hm{fk}{9.8} & \hm{fc}{6.9} \\
    \hmname{temporalbg} SERA-H & 44.2 & $\times 4$ & S2-TS
    & \bf\hm{fm}{46.5} & \hm{fk}{9.8} & \hm{fc}{6.7} \\ %
    \greyrule
    \hmname{temporalbg} \bf \ModelName& 1.8 & $\times 50$ & S2-TS
    & \hm{fm}{45.8} & \hm{fk}{4.2} & \hm{fc}{6.9} \\
    \hmname{temporalbg} \bf \FlowModelName & 4.2 &
    $\times 50$ & S2-TS
    & \hm{fm}{45.9} & \bf\hm{fk}{0.5} & \bf\hm{fc}{6.2} \\

    \midrule
    \multicolumn{7}{c}{\textbf{PASTIS-1m}} \\
    \midrule
    \hmname{singlebg} \textcolor{gray}{Swin} & \textcolor{gray}{59.0} & \textcolor{gray}{$\times 1$} & \textcolor{gray}{SPOT}
    & \hm[\textcolor{gray}]{pm}{28.5} & \hm[\textcolor{gray}]{pk}{7.2} & \hm[\textcolor{gray}]{pc}{10.0} \\ %
    \greyrule
    \hmname{temporalbg} U-TAE & 1.1 & $\times 1$ & S2-TS
    & \hm{pm}{62.5} & \hm{pk}{10.5} & \hm{pc}{8.2} \\
    \hmname{temporalbg} THREASURE-Net & 1.1 & $\times 4$ & S2-TS
    & \hm{pm}{62.7} & \hm{pk}{5.7} & \hm{pc}{8.0} \\
    \hmname{temporalbg} SERA-H & 44.2 & $\times 4$ & S2-TS
    & \hm{pm}{64.4} & \hm{pk}{5.3} & \hm{pc}{7.8} \\
    \greyrule
    \hmname{temporalbg} \bf \ModelName & 0.7 & $\times 10$ & S2-TS
    & \bf\hm{pm}{66.3} & \hm{pk}{5.8} & \hm{pc}{7.3} \\
    \hmname{temporalbg} \bf \FlowModelName & 3.2 & $\times 10$ & S2-TS
    & \hm{pm}{64.9} & \bf\hm{pk}{0.5} & \bf\hm{pc}{7.1} \\
    \bottomrule
  \end{tabular}%
}

\end{table}

\paragraph{Experiments on PASTIS-1m and FLAIR-HUB.}
On both datasets (\cref{tab:flair_and_pastis_results}), MOSS achieves competitive or superior segmentation accuracy while substantially outperforming existing methods in distributional realism and matching or improving their boundary localization.
In particular, \FlowModelName{} reduces P-KID by a factor of 11 on PASTIS-1m and 19 on FLAIR-HUB compared with SERA-H, while also improving boundary Chamfer-L1 on both datasets. These gains are partly enabled by our ability to predict directly at target resolutions, without the fixed upsampling factors of competing methods\ARXIV{ (\cref{sec:supp:coarse-grid})}{}. On FLAIR-HUB, the extreme resolution gap (10\,m to 0.2\,m) makes fine-scale predictions particularly ambiguous: generative modeling favors realistic structures that may not match the ground truth, which can reduce semantic accuracy.
Fewer sampling steps mitigate this trade-off (see \ARXIV{\cref{sec:supp:steps-flairhub}}{supplementary material}).
Overall, these results demonstrate the robustness of MOSS across
six datasets, diverse mapping tasks, and target resolutions
(0.2--1\,m), with minimal dataset-specific adaptation.

\subsection{Ablation Study}
\label{sec:exp:ablation}

We assess the main components of \ModelName{} and \FlowModelName{}
on USBuildings and PASTIS-1m (\cref{tab:ablation}).
Additional hyperparameter analyses are provided in \ARXIV{the appendix (\cref{sec:supp:robustness})}{the supplementary material}.
\\
\begin{itemize} 
\setlength\itemsep{0.7em}
\item\textbf{Temporal information.}
Using a single acquisition instead of a time series substantially degrades performance, reducing F1 from $80.3$ to $59.5$ on USBuildings and mIoU from $66.3$ to $14.9$ on PASTIS-1m. The particularly large drop on PASTIS-1m reflects the importance of temporal spectral signatures for distinguishing crops through their phenological cycles.

\item\textbf{Intermediate-resolution features.}
Performing temporal aggregation at the native resolution ($s=1$) roughly halves computational cost but reduces accuracy. An analysis of the intermediate resolution impact can be found in \ARXIV{\cref{sec:supp:coarse-grid}}{the supplementary material}. Our intermediate resolution ($s=2$) provides a favorable accuracy-efficiency trade-off.

\item\textbf{Discrete versus continuous flow matching.}
Replacing discrete flow matching with its continuous counterpart {degrades semantic accuracy, distributional realism, and boundary localization on both datasets}. This supports modeling semantic maps directly as categorical variables.

\begin{table}[t]
  \caption{\textbf{Ablation study} on USBuildings and PASTIS-1m.
    {\textbf{Bold} indicates the best value within each model group. \captionhl{red!24}{Red}/\captionhl{hmhigh!70!white}{Green} shading indicates degradation/improvement relative to the corresponding reference model. P-KID is reported $\times 10^2$.}}
  \centering
  \resizebox{\linewidth}{!}{\begin{tabular}{@{}lrrrrrr@{}}\toprule
& \multicolumn{3}{c}{USBuildings} & \multicolumn{3}{c}{PASTIS-1m}\\
\cmidrule(lr){2-4}\cmidrule(lr){5-7}
Variant & F1 $\uparrow$ & P-KID $\downarrow$ & Cham $\downarrow$ & mIoU $\uparrow$ &  P-KID $\downarrow$& Cham $\downarrow$\\\midrule
\rowcolor{black!5}
\textbf{\ModelName} & \textbf{80.3} & 8.3 & \textbf{2.0} & \textbf{66.3} & 5.8 & 7.3 \\
\quad Single-date & \cellcolor{red!24.0} 59.5 & \cellcolor{red!24.0} 13.0 & \cellcolor{red!22.8} 3.9 & \cellcolor{red!24.0} 14.9 & \cellcolor{red!14.4} 7.0 & \cellcolor{red!24.0} 12.4 \\
\quad Muon $\rightarrow$ Adam & \cellcolor{red!8.9} 76.6 & \cellcolor{red!24.0} 10.8 & \cellcolor{red!2.4} 2.2 & \cellcolor{red!4.1} 64.6 & \cellcolor{hmhigh!10.5!white} \textbf{5.5} & \cellcolor{red!8.4} 8.0 \\
\quad LR cond. (s=1) & \cellcolor{red!7.7} 77.1 & \cellcolor{red!12.0} 9.3 & \cellcolor{red!3.6} 2.3 & \cellcolor{red!3.8} 64.7 & \cellcolor{red!7.2} 6.4 & \cellcolor{red!3.6} 7.6 \\
\quad Learned aligner & \textbf{80.3} & \cellcolor{hmhigh!10.5!white} \textbf{8.0} & \cellcolor{red!1.2} 2.1 & \cellcolor{red!0.7} 66.0 & 5.8 & \cellcolor{hmhigh!7.0!white} \textbf{7.1} \\
\quad GNLK aligner & \cellcolor{red!1.0} 79.9 & \cellcolor{red!3.6} 8.6 & \cellcolor{red!1.2} 2.1 & \cellcolor{red!0.5} 66.1 & \cellcolor{red!3.6} 6.1 & 7.3 \\
\midrule
\rowcolor{black!5}
\textbf{\FlowModelName} & \textbf{82.5} & \textbf{0.8} & \textbf{1.9} & 64.9 & \textbf{0.5} & 7.1 \\
\quad Continuous FM & \cellcolor{red!24.0} 68.5 & \cellcolor{red!24.0} 5.4 & \cellcolor{red!15.6} 3.2 & \cellcolor{red!24.0} 51.0 & \cellcolor{red!24.0} 4.2 & \cellcolor{red!9.6} 7.9 \\
\quad Muon $\rightarrow$ Adam & \cellcolor{red!8.9} 78.8 & \cellcolor{red!9.6} 1.6 & \cellcolor{red!1.2} 2.0 & \cellcolor{red!3.8} 63.3 & \cellcolor{red!12.0} 1.5 & \cellcolor{red!7.2} 7.7 \\
\quad No Corrector & -- & -- & -- & \cellcolor{hmhigh!5.6!white} \textbf{65.7} & \cellcolor{red!15.6} 1.8 & \cellcolor{hmhigh!7.0!white} \textbf{6.9} \\
\bottomrule\end{tabular}}%

  \label{tab:ablation}
\end{table}
\item\textbf{Optimization.}
Replacing Muon~\citep{jordan2024muon} with Adam degrades both models ($-3.7$ F1 on USBuildings, $-1.6$ to $-1.7$ mIoU on PASTIS-1m) and approximately halves the training speed.

\item \textbf{Corrector sampling.}
Corrector sampling improves P-KID on PASTIS-1m (from 1.8 to 0.5) but slightly lowers mIoU ($-0.8$) and worsens boundary localization ($+0.2$ Chamfer). It produces sharper parcel boundaries, improving visual realism but sometimes introducing transitions that do not match the ground truth.

\item\textbf{Spatial alignment.}
Residual misregistration between Sentinel-2 acquisitions may blur
fine-scale structures during temporal aggregation.
We test aligning features to their temporal median using either
Gauss--Newton Lucas--Kanade (GNLK)~\citep{lucas1981iterative}
or a learned aligner.
Neither aligner improves accuracy: both stay within 0.4 F1 or mIoU of the unaligned \ModelName{},
despite successfully aligning observations without explicit supervision.
This suggests that alignment can emerge from the segmentation objective,
but does not establish whether subpixel shifts explain the temporal gains,
as the model may already account for them implicitly.
Further details are provided in \ARXIV{the appendix (\cref{sec:supp:aligner})}{the supplementary material}.
\end{itemize}

\paragraph{Limitations.}
Our evaluation is constrained by the size and quality of available
high-resolution annotations.
GeoSR-Bench-TS contains relatively small datasets with
imperfect labels, while PASTIS-1m relies on farmer-declared parcel
boundaries.
Moreover, generative models learn the distribution of their training labels, including systematic annotation artifacts.
Consequently, distributional realism does not necessarily imply
geographic accuracy.
Evaluation on FLAIR-HUB, which provides manually annotated and validated
high-resolution labels, partially mitigates these limitations.

\section{Conclusion}
We investigated super-resolved semantic segmentation from satellite
image time series, introducing two complementary models and a
benchmark spanning six datasets and multiple target resolutions.
Our results showed that temporal observations can support meaningful
predictions beyond the native sensor resolution, while generative
modeling produces more realistic fine-scale structures.
In some cases, our models even outperformed baselines with access to
VHR imagery.
These findings demonstrate the potential of freely available
satellite image time series for high-resolution mapping, opening new
possibilities for large-scale environmental monitoring without
relying on costly VHR acquisitions.

\ARXIV{\section*{Acknowledgements}
\paragraph{Funding and Compute.}
This research was funded, in whole or in part, by the French National
Research Agency (ANR) under the project DEEPFOREST
({\urlstyle{same}\url{https://doi.org/10.67599/ANR-25-CE56-6071}}).
It was also supported by ANR project SHARP (ANR-23-PEIA-0008) in the
context of the PEPRIA, and was granted access to the HPC resources of IDRIS under the
allocation AD011017911 and access to the CINES resources A0200116178 made by GENCI.

\paragraph{Personal Acknowledgements.}
We thank Thomas Boudras for sharing SERA-H code and for inspiring discussions. We would also like to thank Arijit Ghosh, Paul Borne-\ -Pons and Tristan Quétin for many insightful discussions.
}{}

\section*{LLM Usage Statement}

LLMs (Anthropic, Z.ai, OpenAI, DeepSeek) were used as coding and writing
assistants. Assisting the implementation of parts of the codebase and
polishing the language
of some sections. They did not contribute to the research ideas, method
design, experimental protocol, or analysis. Authors take full
responsibility for the paper.

{\bibliographystyle{templates/CVPR/ieeenat_fullname}
  \small
  {
    \bibliography{references}
  }
}

\newcommand{\AppendixSetup}{%
  \setcounter{section}{0}
  \setcounter{figure}{0}
  \setcounter{table}{0}
  \setcounter{equation}{0}
  \renewcommand*{\theHsection}{appendix.\the\value{section}}
  \renewcommand\thesection{\Alph{section}}
  \renewcommand\thefigure{A\arabic{figure}}
  \renewcommand\thetable{A\arabic{table}}
  \renewcommand\theequation{A\arabic{equation}}
  \renewcommand*{\theHfigure}{A\arabic{figure}}
  \renewcommand*{\theHtable}{A\arabic{table}}
  \renewcommand*{\theHequation}{A\arabic{equation}}
}

\ARXIV{
  \FloatBarrier
  \AppendixSetup
  \twocolumn[{\centering{\LARGE\bfseries Appendix\par}\vspace{1.5em}
    \newlength{\kidcell}
\setlength{\kidcell}{0.135\textwidth}
\newcommand{\kidmap}[3]{{\setlength{\fboxsep}{0pt}\setlength{\fboxrule}{0.3pt}%
    \fbox{\includegraphics[width=\kidcell]{assets/kid_palette/#1/#2_#3.png}}}}
\newcommand{\kidlegend}[2]{%
  \includegraphics[width=\kidcell,height=0.1\kidcell]{assets/kid_palette/#1/#2_legend.png}}
\newcommand{\kidblock}[2]{%
  \multicolumn{7}{@{}l}{\footnotesize\textbf{#1}} \\[3pt]
  \kidmap{#2}{dataset}{target} & \kidmap{#2}{Set3}{target}
  & \kidmap{#2}{tab20}{target} & \kidmap{#2}{Paired}{target}
  & \kidmap{#2}{random0}{target} & \kidmap{#2}{random1}{target}
  & \kidmap{#2}{random2}{target} \\[1pt]
  \kidlegend{#2}{dataset} & \kidlegend{#2}{Set3} & \kidlegend{#2}{tab20}
  & \kidlegend{#2}{Paired} & \kidlegend{#2}{random0} & \kidlegend{#2}{random1}
  & \kidlegend{#2}{random2} \\[6pt]}
\newcommand{\kidheader}{%
  \footnotesize Official & \footnotesize Set3 & \footnotesize tab20
  & \footnotesize Paired & \footnotesize Random 0 & \footnotesize Random 1
  & \footnotesize Random 2 \\[4pt]}
\newenvironment{kidgrid}{%
  \setlength{\tabcolsep}{1pt}\renewcommand{\arraystretch}{0}%
  \begin{tabular}{@{}*{7}{c}@{}}\kidheader}{\end{tabular}}

\centering
\begin{kidgrid}
  \kidblock{ChesapeakeRSC}{chesapeake_rsc}
  \kidblock{USBuildings}{us_buildings}
\end{kidgrid}
\captionof{figure}{\textbf{Color palettes.} Ground truth of one test sample from ChesapeakeRSC
  and USBuildings rendered
  with each palette.}
\label{fig:kid_palette}
\par\vspace{1em}}]
  
\newcommand{\supptocline}[1]{%
  \noindent\makebox[1.5em][l]{\ref*{#1}.}%
  {\def\texorpdfstring##1##2{}\nameref*{#1}}%
  \dotfill\pageref*{#1}\par}

\medskip
\noindent\textbf{Contents}\par\smallskip
{\small
\supptocline{sec:supp:kid-robustness}
\supptocline{sec:supp:speed}
\supptocline{sec:supp:coarse-grid}
\supptocline{sec:supp:aligner}
\supptocline{sec:supp:diversity}
\supptocline{sec:supp:robustness}
\supptocline{sec:supp:implementation}
\supptocline{sec:supp:datasets}
}
\medskip

\ifdefined\kidcell\else
\begin{figure*}[t]
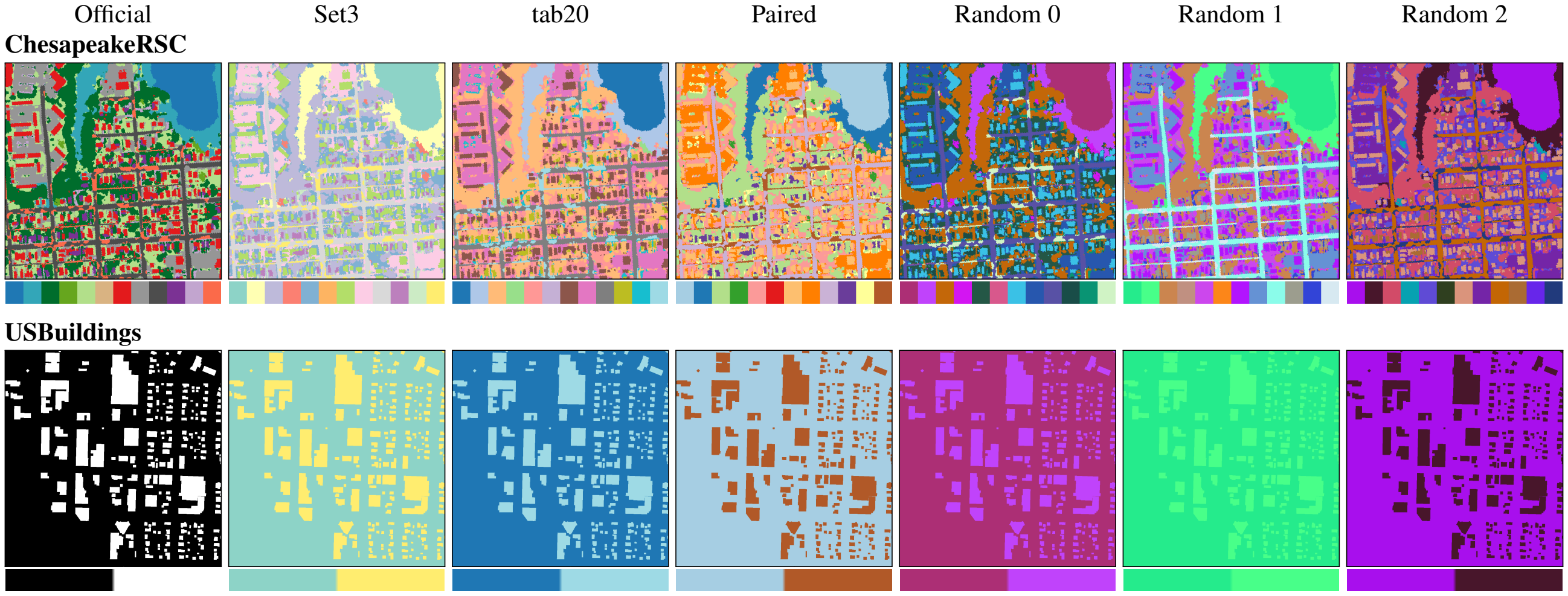

  \newlength{\kidcell}
\setlength{\kidcell}{0.135\textwidth}
\newcommand{\kidmap}[3]{{\setlength{\fboxsep}{0pt}\setlength{\fboxrule}{0.3pt}%
    \fbox{\includegraphics[width=\kidcell]{assets/kid_palette/#1/#2_#3.png}}}}
\newcommand{\kidlegend}[2]{%
  \includegraphics[width=\kidcell,height=0.1\kidcell]{assets/kid_palette/#1/#2_legend.png}}
\newcommand{\kidblock}[2]{%
  \multicolumn{7}{@{}l}{\footnotesize\textbf{#1}} \\[3pt]
  \kidmap{#2}{dataset}{target} & \kidmap{#2}{Set3}{target}
  & \kidmap{#2}{tab20}{target} & \kidmap{#2}{Paired}{target}
  & \kidmap{#2}{random0}{target} & \kidmap{#2}{random1}{target}
  & \kidmap{#2}{random2}{target} \\[1pt]
  \kidlegend{#2}{dataset} & \kidlegend{#2}{Set3} & \kidlegend{#2}{tab20}
  & \kidlegend{#2}{Paired} & \kidlegend{#2}{random0} & \kidlegend{#2}{random1}
  & \kidlegend{#2}{random2} \\[6pt]}
\newcommand{\kidheader}{%
  \footnotesize Official & \footnotesize Set3 & \footnotesize tab20
  & \footnotesize Paired & \footnotesize Random 0 & \footnotesize Random 1
  & \footnotesize Random 2 \\[4pt]}
\newenvironment{kidgrid}{%
  \setlength{\tabcolsep}{1pt}\renewcommand{\arraystretch}{0}%
  \begin{tabular}{@{}*{7}{c}@{}}\kidheader}{\end{tabular}}

\centering
\begin{kidgrid}
  \kidblock{ChesapeakeRSC}{chesapeake_rsc}
  \kidblock{USBuildings}{us_buildings}
\end{kidgrid}
\captionof{figure}{\textbf{Color palettes.} Ground truth of one test sample from ChesapeakeRSC
  and USBuildings rendered
  with each palette.}
\label{fig:kid_palette}

\end{figure*}
\fi

\begin{figure*}[t]
  \centering
  \definecolor{kidsera}{RGB}{230,115,55}
\definecolor{kidlite}{HTML}{78A8F5}
\definecolor{kidflow}{RGB}{138,82,214}
\definecolor{medalgold}{RGB}{230,190,60}
\definecolor{medalsilver}{RGB}{195,195,200}
\definecolor{medalbronze}{RGB}{205,127,50}
\newcommand{\kidmedal}[2]{%
  \tikz[baseline=-0.6ex]\node[circle, anchor=center, inner sep=0pt,
    minimum size=2.2ex, fill=#1, draw=#1!60!black, line width=0.4pt,
    font=\tiny\bfseries, text=black!80]{#2};}
\pgfplotsset{
  kidmodel/.style={#1, thick, mark size=1.5pt,
    mark options={solid, fill=#1!35, draw=#1!70!black}},
}
\newcommand{\kidrkpanel}[3]{%
  \begin{tikzpicture}
    \begin{axis}[
      scale only axis,
      width=0.115\textwidth, height=0.08\textwidth,
      y dir=reverse,
      ymin=0.6, ymax=3.4,
      ytick={1,2,3},
      yticklabels={},
      ymajorgrids,
      grid style={black!10},
      xmin=-0.4, xmax=6.4,
      xtick={0,...,6},
      xticklabels={\textbf{Official},Set3,tab20,Paired,Random 0,Random 1,Random 2},
      xticklabel style={rotate=60, anchor=north east, font=\scriptsize,
        inner sep=1pt, text=black!75},
      yticklabel style={font=\scriptsize, text=black!75},
      axis x line*=bottom,
      axis y line*=left,
      y axis line style={draw=none},
      tick style={black!65},
      major y tick style={draw=none},
      title style={font=\footnotesize, yshift=-4pt},
      title={#1\strut}, #3]
      \addplot[kidmodel=kidsera, mark=square*] table[x=pal, y=#2Sera]
        {figures/kid_palette_rank.dat};
      \addplot[kidmodel=kidlite, mark=*] table[x=pal, y=#2Lite]
        {figures/kid_palette_rank.dat};
      \addplot[kidmodel=kidflow, mark=diamond*] table[x=pal, y=#2Flow]
        {figures/kid_palette_rank.dat};
    \end{axis}
  \end{tikzpicture}}

\begin{tikzpicture}
  \begin{axis}[hide axis, scale only axis, width=1pt, height=1pt,
      xmin=0, xmax=1, ymin=0, ymax=1,
      legend columns=3,
      legend style={draw=none, font=\footnotesize, at={(0.5,0.5)},
        anchor=center, /tikz/every even column/.append style={column sep=10pt}}]
    \addlegendimage{kidmodel=kidsera, mark=square*}
    \addlegendentry{SERA-H}
    \addlegendimage{kidmodel=kidlite, mark=*}
    \addlegendentry{\ModelName}
    \addlegendimage{kidmodel=kidflow, mark=diamond*}
    \addlegendentry{\FlowModelName}
  \end{axis}
\end{tikzpicture}\\[2pt]
\kidrkpanel{ChesapeakeRSC}{ches}{yticklabels={\kidmedal{medalgold}{1},\kidmedal{medalsilver}{2},
    \kidmedal{medalbronze}{3}},
  ylabel={P-KID rank}, ylabel style={font=\small}}%
\hfill
\kidrkpanel{Vermont LC}{vt}{}%
\hfill
\kidrkpanel{Road Detection}{road}{}%
\hfill
\kidrkpanel{USBuildings}{bld}{}%
\hfill
\kidrkpanel{PASTIS-1m}{pastis}{}%
\hfill
\kidrkpanel{FLAIR-HUB}{flair}{}
  \caption{\textbf{Ranking of the models across color palettes.}
    Rank of the P-KID of each model under each palette of
    \cref{fig:kid_palette} (1st: lowest P-KID). SERA-H: $\times4$ setting.}
  \label{fig:kid_palette_ranking}
\end{figure*}
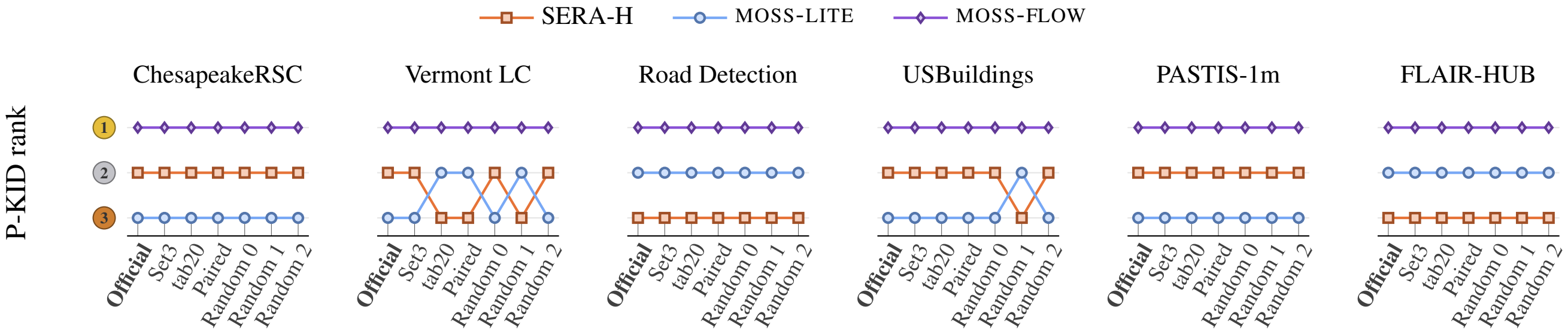

\section{Robustness of KID}
\label{sec:supp:kid-robustness}

Since KID is computed on RGB renderings of the semantic maps, we check that our conclusions do not depend on the class color palette.

\subsection{Robustness to Color Palettes}
\label{sec:supp:kid}

We evaluate seven palettes: the official dataset colors,
three Matplotlib palettes (\texttt{Set3}, \texttt{tab20},
\texttt{Paired}), and three random RGB palettes
(\cref{fig:kid_palette}).
Only the rendering changes between palettes; the predictions stay the same.
Although absolute P-KID values vary across palettes (e.g., from 3.2 to
8.3 for \ModelName{} on Vermont LC), the model rankings are identical
across all seven palettes on four of the six datasets
(\cref{fig:kid_palette_ranking}).
On Vermont LC and USBuildings, SERA-H and \ModelName{} exchange second and third place under three palettes and one palette, respectively.
\FlowModelName{} ranks first under every palette on all six datasets, which confirms that our main conclusion is robust to the choice of colors.

\subsection{FID and Train/Test Reference}
\label{sec:supp:fid}

\paragraph{FID.} We also compute FID with the official palettes
(\cref{tab:fid_official}).
FID, KID and P-KID yield identical model rankings on five datasets; on PASTIS-1m, SERA-H and \ModelName{} exchange second and third place under FID.

\paragraph{Train/test reference.} For reference, we also compute KID and FID between the
training and test ground-truth maps.
These values measure the variation between two sets of real semantic
maps; a model can still reach a smaller distance to the test
distribution than the training ground truth.
These experiments support the robustness of our
distributional comparisons.\looseness=-1

\begin{table*}[t]
  \centering
  \caption{\textbf{FID and KID with the official palette.}
    \FlowModelName{}: mean over 16 samples per test input on GeoSR-Bench-TS, one sample on
    PASTIS-1m and FLAIR-HUB.
    SERA-H: $\times4$ setting.
    Train/test ref.: FID and KID between the training and test ground
    truth. P-KID and KID are reported $\times 10^2$.}
  \label{tab:fid_official}
  \resizebox{\linewidth}{!}{\begin{tabular}{@{}l*{18}{r}@{}}\toprule
& \multicolumn{3}{c}{ChesapeakeRSC} & \multicolumn{3}{c}{Vermont LC} & \multicolumn{3}{c}{Road Detection} & \multicolumn{3}{c}{USBuildings} & \multicolumn{3}{c}{PASTIS-1m} & \multicolumn{3}{c}{FLAIR-HUB}\\
\cmidrule(lr){2-4}\cmidrule(lr){5-7}\cmidrule(lr){8-10}\cmidrule(lr){11-13}\cmidrule(lr){14-16}\cmidrule(l){17-19}
Model & FID $\downarrow$ & KID $\downarrow$ & P-KID $\downarrow$ & FID $\downarrow$ & KID $\downarrow$ & P-KID $\downarrow$ & FID $\downarrow$ & KID $\downarrow$ & P-KID $\downarrow$ & FID $\downarrow$ & KID $\downarrow$ & P-KID $\downarrow$ & FID $\downarrow$ & KID $\downarrow$ & P-KID $\downarrow$ & FID $\downarrow$ & KID $\downarrow$ & P-KID $\downarrow$\\\midrule
\textcolor{gray}{Train/test ref.} & \textcolor{gray}{51.3} & \textcolor{gray}{0.80} & \textcolor{gray}{0.70} & \textcolor{gray}{87.6} & \textcolor{gray}{2.72} & \textcolor{gray}{1.06} & \textcolor{gray}{38.2} & \textcolor{gray}{0.01} & \textcolor{gray}{0.00} & \textcolor{gray}{22.1} & \textcolor{gray}{0.05} & \textcolor{gray}{0.11} & \textcolor{gray}{31.6} & \textcolor{gray}{0.02} & \textcolor{gray}{0.01} & \textcolor{gray}{2.2} & \textcolor{gray}{0.07} & \textcolor{gray}{0.05} \\\midrule
SERA-H & 75.5 & 2.13 & 5.42 & 72.1 & 2.79 & 5.50 & 154.5 & 9.84 & 6.29 & 52.1 & 2.26 & 3.32 & 91.6 & 4.80 & 5.26 & 127.2 & 10.79 & 9.75 \\
\ModelName & 134.9 & 8.66 & 8.74 & 131.0 & 10.04 & 6.38 & 82.1 & 3.17 & 3.19 & 74.3 & 4.05 & 8.27 & 88.7 & 4.96 & 5.83 & 74.9 & 5.20 & 4.15 \\
\FlowModelName & \textbf{50.9} & \textbf{0.51} & \textbf{0.36} & \textbf{64.1} & \textbf{2.08} & \textbf{1.24} & \textbf{38.1} & \textbf{0.09} & \textbf{0.28} & \textbf{18.8} & \textbf{0.01} & \textbf{0.77} & \textbf{34.6} & \textbf{0.21} & \textbf{0.48} & \textbf{32.5} & \textbf{1.96} & \textbf{0.52} \\
\bottomrule\end{tabular}}%

\end{table*}

\section{Training and Inference Speed}
\label{sec:supp:speed}

We examine the computational cost of training and inference, and investigate whether joint training speeds up convergence.

\subsection{Inference Time}
\label{sec:supp:inference}
We measure inference throughput for \ModelName{},
\FlowModelName{}, and SERA-H ($\times4$) on a single H100 (80\,GB),
using the full time series of each test sample.
\FlowModelName{} uses the sampler of the main results
(\cref{sec:supp:config}).
All models use bfloat16 and \texttt{torch.compile}, with
batch sizes optimized for throughput.
We exclude data loading and compilation overhead.
\Cref{tab:throughput} reports throughput in hectares per second
and output pixels per second, before interpolation to the
annotation grid.

\paragraph{Throughput and output resolution.}
\ModelName{} processes geographic areas $3.5$--$20\times$ faster than SERA-H across datasets.
Importantly, MOSS predicts directly at the target resolution (0.2--1\,m), while SERA-H predicts at approximately 2.5\,m, producing $6$--$156\times$ fewer output pixels for the same area.
Despite iterative sampling and a higher number of predicted pixels, \FlowModelName{} remains faster than SERA-H on ChesapeakeRSC.
On PASTIS-1m and FLAIR-HUB, its corrector sampler is $2.4\times$ and $41\times$ slower per area, but produces $6.25\times$ and $156\times$ as many output pixels per hectare.
This highlights the computational efficiency of MOSS.

To put these throughputs into perspective, a single H100 running \ModelName{} could process an area equivalent to Earth's entire land surface (148.9 million km$^2$) in 11 days at 1\,m
(PASTIS-1m), or 94 days at 0.2\,m (FLAIR-HUB).
These extrapolations account for model inference only, excluding data acquisition and preprocessing.

\begin{table}[t]
  \centering
\caption{\textbf{Inference throughput on an H100.}
Geographic area (ha/s) and output pixels (Mpx/s),
before interpolation to the annotation grid. $\langle T\rangle$ is the mean number of Sentinel-2 acquisitions per test sample. $^\star$\,:\,SERA-H predicts at 2.5\,m resolution.}
\label{tab:throughput}
  
\resizebox{\linewidth}{!}
{\begin{tabular}{@{}l c rr rr rr@{}}
\toprule
& & \multicolumn{2}{c}{\ModelName}
    & \multicolumn{2}{c}{\FlowModelName}
    & \multicolumn{2}{c}{SERA-H $4\times$} \\
\cmidrule(lr){3-4}
\cmidrule(lr){5-6}
\cmidrule(l){7-8}
Dataset & $\langle T\rangle$
& ha/s & Mpx/s
& ha/s & Mpx/s
& ha/s & Mpx/s \\
\midrule
ChesapeakeRSC (1m) & 37.6 & 8,797 & 88.0 & 3,585 & 35.8 & 1,047$^\star$ & 1.7 \\
PASTIS-1m    & 48.0 & 15,147 & 151 & 313 & 3.1 & 763$^\star$ & 1.2 \\
FLAIR-HUB (0.2m)    & 78.0 & 1,829 & 457 & 12.7 & 3.2 & 527$^\star$& 0.8 \\
\bottomrule
\end{tabular}}

\end{table}

\subsection{Training Speed}
\label{sec:supp:training}

\paragraph{From scratch.}
On a single H100, \ModelName{} trains in 10 to 25 minutes on
ChesapeakeRSC, Road Detection, and Vermont LC, and in less than one
hour on USBuildings.
Training \FlowModelName{} from scratch takes a similar time as training SERA-H ($\times4$) on one H100: 3--9 hours.

\paragraph{Joint training.}
Joint training makes \FlowModelName{} converge in fewer steps (\cref{fig:training_speed}).
The joint loss is
$w\,\mathcal{L}_{\mathrm{Lite}} + (1-w)\,\mathcal{L}_{\mathrm{DFM}}$,
where $\mathcal{L}_{\mathrm{Lite}}$ is the cross-entropy of \ModelName{}
and $\mathcal{L}_{\mathrm{DFM}}$ the flow matching loss (\cref{eq:dfm-loss});
$w$ decreases from 0.9 to 0.1 along a half cosine over the first 100
epochs (20 on FLAIR-HUB), then stays at 0.1.
{On USBuildings, \FlowModelName{} reaches 78 F1 in $2.4\times$ fewer
steps when trained jointly, and comes within one point of its best
validation F1 in $1.5\times$ fewer steps (10.5k against 15.4k).
Both training strategies reach a similar final validation F1.}
Initializing \FlowModelName{} from a pretrained \ModelName{} gives a
similar speed-up, without counting the pretraining of \ModelName{}.
Joint training thus yields \ModelName{} at no extra cost.
We still report \ModelName{} trained standalone as it is most training efficient setting, although the \ModelName{} head of a joint run can be more accurate:
81.0 instead of 80.3 F1 on USBuildings, and 64.6 instead of 63.6 on
Vermont LC, but not on every dataset (52.1 instead of 52.5 on
ChesapeakeRSC).

\begin{figure}[t]
  \centering
  \definecolor{trainjoint}{RGB}{31,117,188}
\definecolor{trainscratch}{RGB}{214,83,78}
\begin{tikzpicture}
\begin{axis}[
    scale only axis,
    width=0.80\linewidth, height=0.44\linewidth,
    xmin=0, xmax=22.5,
    ymin=70, ymax=84,
    unbounded coords=jump,
    axis x line*=bottom,
    axis y line*=left,
    x axis line style={-stealth, black!65, thick},
    y axis line style={-stealth, black!65, thick},
    tick style={black!65},
    tick label style={font=\footnotesize, text=black!75},
    xlabel={Training steps ($\times10^3$)},
    xlabel near ticks,
    xlabel style={font=\small},
    ylabel={Validation F1 $\rightarrow$},
    ylabel near ticks,
    ylabel style={font=\small},
    legend style={at={(0.98,0.05)}, anchor=south east, draw=none,
        fill=white, fill opacity=0.85, text opacity=1,
        font=\footnotesize, row sep=-1pt},
    legend cell align=left,
    every axis plot/.append style={thick, no marks},
]
\addplot[trainjoint] table[x expr=\thisrow{jointStep}/1000, y=jointF1Smooth]
    {figures/training_speed.dat};
\addlegendentry{joint}
\addplot[trainscratch] table[x expr=\thisrow{scratchStep}/1000, y=scratchF1Smooth]
    {figures/training_speed.dat};
\addlegendentry{scratch}
\end{axis}
\end{tikzpicture}
  \caption{\textbf{Training efficiency.}
    \FlowModelName{} on USBuildings, trained from scratch or jointly
    with \ModelName{}.}
  \label{fig:training_speed}
\end{figure}
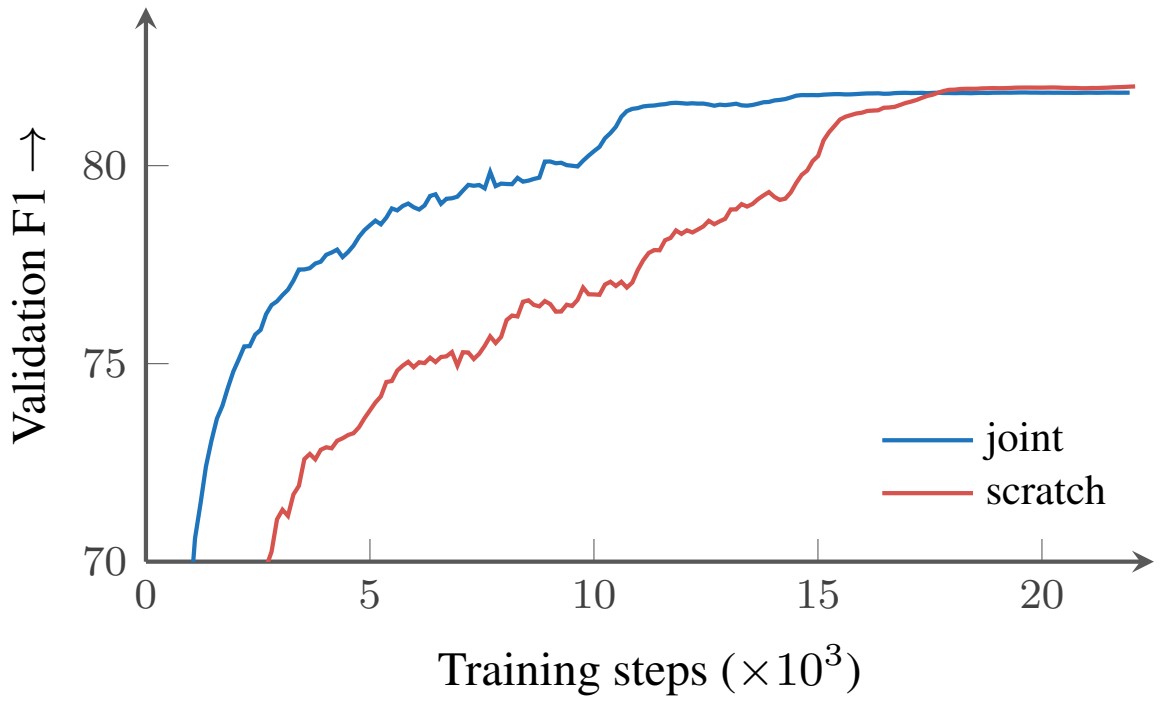

\subsection{Compute Budget and Carbon Footprint}
\label{sec:supp:carbon}
\Cref{tab:compute} gives the GPU-hours of all the jobs of this project,
including development, ablations, and failed runs.
We estimate the energy of each GPU type as its GPU-hours times its
thermal design power (TDP), times the power usage effectiveness (PUE)
of its data centre: 2,165\,kWh in total.
With the mean carbon intensity of the French electricity in 2025,
19.6\,gCO$_2$e/kWh~\cite{rte2026bilan}, this gives about
42\,kgCO$_2$e.
This estimate does not include the CPU and memory of the A100 and H100
nodes, nor the manufacture of the hardware.

\begin{table}[t]
  \caption{\textbf{Compute budget of this work.}
    }
  \label{tab:compute}
  \footnotesize
  \setlength{\tabcolsep}{3pt}
  \begin{tabular}{@{}l l r r r r@{}}\toprule
  GPU & Cluster & GPU-hours & TDP (W) & PUE & Energy (kWh) \\\midrule
  NVIDIA A100 & Jean Zay & 286 & 400 & 1.21 & 138 \\
  NVIDIA H100 & Jean Zay & 1,123 & 700 & 1.21 & 951 \\
  AMD MI300A & Adastra & 1,778 & 550 & 1.10 & 1,076 \\\midrule
  Total & & 3,187 & & & 2,165 \\\bottomrule
  \end{tabular}
\end{table}

\section{Intermediate Resolution}
\label{sec:supp:coarse-grid}

We investigate how the intermediate resolution affects the accuracy and efficiency of \ModelName{}.

\label{sec:supp:intermediate-factor}
\ModelName{} aggregates temporal features on an intermediate grid
upsampled by a factor $s=2$ (5\,m for Sentinel-2).
Beyond the $s=1$ ablations of the main text,
we evaluate $s=3$ and $s=4$ on the four GeoSR-Bench-TS datasets.
(\cref{tab:intermediate_factor}).
Increasing $s$ to $3$ and $4$ raises the computational cost by $1.8$--$2.0\times$ and $2.9$--$3.4\times$, respectively. The benefit depends on the dataset: negligible on ChesapeakeRSC, but up to +1.7 F1 on USBuildings with $s=4$. We keep $s=2$ on all datasets as a favorable accuracy--efficiency trade-off, and to use a single configuration across benchmarks.\looseness=-1

\begin{table*}[t]
  \centering
  \caption{\textbf{Intermediate upsampling factor.}
    \ModelName{} with temporal aggregation on a grid $s$ times finer
    than Sentinel-2. The default is $s=2$.
    TFLOPs for one test sample with 40 observations.
    \textbf{Bold}: best value. P-KID is reported $\times 10^2$.}
  \label{tab:intermediate_factor}
  \resizebox{\linewidth}{!}{\begin{tabular}{@{}l*{16}{r}@{}}\toprule
& \multicolumn{4}{c}{ChesapeakeRSC} & \multicolumn{4}{c}{Vermont LC} & \multicolumn{4}{c}{Road Detection} & \multicolumn{4}{c}{USBuildings}\\
\cmidrule(lr){2-5}\cmidrule(lr){6-9}\cmidrule(lr){10-13}\cmidrule(l){14-17}
$s$ & TFLOPs & F1 $\uparrow$ & P-KID $\downarrow$ & Cham $\downarrow$
    & TFLOPs & F1 $\uparrow$ & P-KID $\downarrow$ & Cham $\downarrow$
    & TFLOPs & F1 $\uparrow$ & P-KID $\downarrow$ & Cham $\downarrow$
    & TFLOPs & F1 $\uparrow$ & P-KID $\downarrow$ & Cham $\downarrow$ \\\midrule
\rowcolor{black!5}
$\times2$ & 0.51 & \textbf{52.5} & 8.7 & 2.91 & 0.88 & 63.6 & \textbf{6.4} & 4.86 & 0.80 & 81.8 & 3.2 & \textbf{3.46} & 0.80 & 80.3 & 8.3 & 2.04 \\
$\times3$ & 1.04 & \textbf{52.5} & 8.8 & 2.93 & 1.59 & 64.5 & 6.6 & 4.42 & 1.50 & \textbf{82.2} & 3.0 & 3.47 & 1.50 & 80.0 & 8.1 & 2.03 \\
$\times4$ & 1.72 & 52.4 & \textbf{8.6} & \textbf{2.90} & 2.58 & \textbf{64.7} & 6.5 & \textbf{4.37} & 2.49 & \textbf{82.2} & \textbf{2.9} & 3.51 & 2.49 & \textbf{82.0} & \textbf{7.0} & \textbf{1.89} \\
\bottomrule\end{tabular}}%

\end{table*}

\section{Subpixel Alignment}
\label{sec:supp:aligner}

Because observations are acquired from different orbits, ESA co-registers the time series; the Sentinel-2 mission specifies a multi-temporal co-registration accuracy of 0.3 pixels (3\,m) or better at 2$\sigma$~\citep{sentinel2mission}.
Residual misregistration may blur fine-scale structures during temporal aggregation.
We therefore evaluate two strategies for explicitly aligning per-observation features before aggregation.

\subsection{Gauss--Newton Lucas--Kanade (GNLK)}
We estimate a global translation for each observation relative to the temporal median of its 10\,m bands (B02, B03, B04, B08), with five Gauss--Newton iterations~\citep{lucas1981iterative}.
We bound the estimated shifts to one input pixel (10\,m) per axis and apply them to the intermediate features.
GNLK slightly degrades the accuracy of \ModelName{}: $-0.4$ F1 on USBuildings and $-0.2$ mIoU on PASTIS-1m
(\cref{tab:ablation}),
possibly because seasonal changes, clouds, and shadows violate its photometric assumptions.

\subsection{Learned Aligner}
\label{sec:supp:aligner-arch}
We designed a learned aligner (\cref{fig:aligner}): a lightweight,
differentiable module that estimates a global translation for each
observation on the low-resolution input bands $x$, and applies it to
the upsampled features $f$.
We first project each observation $x_t$ onto a single channel with
two $1\times1$ convolutions separated by a ReLU, yielding $a_t\in\mathbb{R}^{H\times W}$.
Inspired by Lucas--Kanade registration~\citep{lucas1981iterative}, we
use the pixel-wise temporal median of these projections as a reference
$M$, and compute its spatial gradients $G_x,G_y$ with Sobel filters.
For each observation, we compute the residual $R_t=a_t-M$ and extract
five alignment statistics:
\begin{align}
  m_t = \operatorname{concat}\left(
    R_tG_x,\,
    R_tG_y,\,
    G_x^2,\,
    G_y^2,\,
    G_xG_y
  \right)~,
  \label{eq:alignment-moments}
\end{align}
where $\operatorname{concat}$ denotes the channel-wise concatenation.
These statistics capture the discrepancies between each observation and
the reference, relative to the local image gradients.
After spatial average pooling, a small MLP predicts a global
translation $\delta_t=(\Delta x_t,\Delta y_t)$ for each observation.
The MLP has dimensions $5\!\rightarrow\!16\!\rightarrow\!2$ with a
ReLU activation.
To stabilize training, its output passes through a $\tanh$ scaled by 2,
which keeps each component of $\delta_t$ within two input pixels.
We translate the upsampled features $f_t$ by $s\,\delta_t$, before the
U-TAE, with bilinear resampling and reflection padding,
yielding the aligned features $\widetilde f_t$.
The aligner is trained jointly with the downstream model, without
explicit registration supervision or auxiliary alignment loss.

\paragraph{Results.}
Although trained only for segmentation, the learned aligner
co-registers the observations and reduces spatial jitter.
On the USBuildings test set (15,964 observations), the shifts predicted
by the aligner of \ModelName{} correlate with the GNLK estimates:
Pearson $r=0.65$ for $\Delta y$ and $0.55$ for $\Delta x$, and
$0.74$ and $0.70$ when we exclude the observations where GNLK reaches
its one-pixel bound.
This co-registration has little effect on the accuracy of \ModelName{}: the same F1 on USBuildings
and $-0.3$ mIoU on PASTIS-1m (\cref{tab:ablation}).
These small changes suggest that explicit registration is unnecessary
for our architecture, possibly because the model already accounts for subpixel shifts implicitly in its learned features.

\begin{figure}[t]
  \centering
  \resizebox{\linewidth}{!}{\input{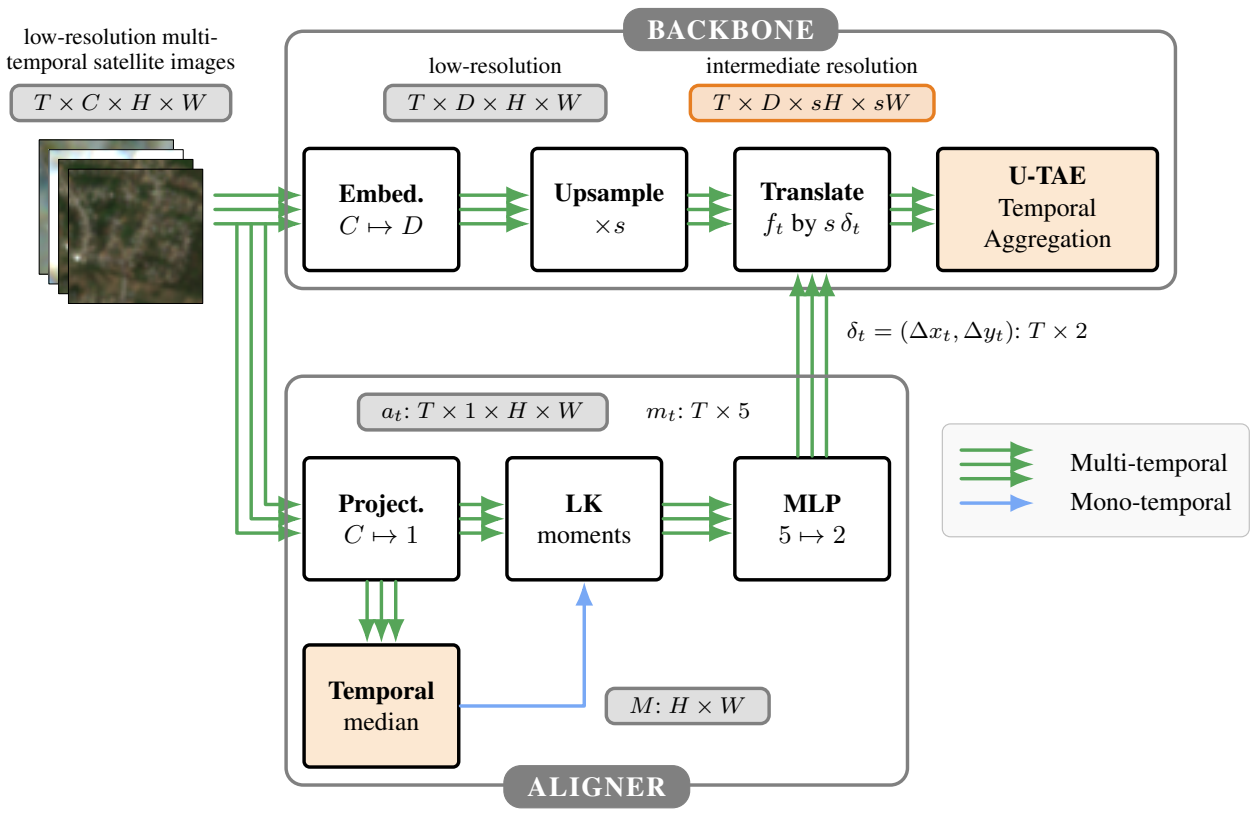}}
  \caption{\textbf{Subpixel alignment module.}
    Shifts are estimated on the low-resolution input bands and applied
    to the upsampled features $f_t$, before the U-TAE.
    Tensor shapes omit the batch dimension.}
  \label{fig:aligner}
\end{figure}

\section{Generation Diversity}
\label{sec:supp:diversity}
\FlowModelName{} learns a conditional distribution over semantic maps:
we can sample several predictions from the same Sentinel-2 time series.
\Cref{fig:diversity} shows four independent samples per dataset, along with the pixel-wise disagreement over 12 samples, measured as the fraction differing from the majority class.

On GeoSR-Bench-TS and PASTIS-1m, samples agree on the scene layout, with variations concentrated around boundaries, thin structures, and small objects.
Mean disagreement ranges from 1\% on PASTIS-1m to 14\% on
ChesapeakeRSC.
On FLAIR-HUB, where the target resolution is 0.2\,m, disagreement reaches 26\%: samples preserve large-scale structures but differ in finer details, including building shapes and vegetation boundaries.

\FloatBarrier
\section{Hyperparameters and Robustness}
\label{sec:supp:robustness}

We study the number of sampling steps of \FlowModelName{}, the number
of observations at test time, baselines trained with Muon, and the
variability of \ModelName{} over training seeds.

\subsection{Number of Sampling Steps}
\label{sec:supp:steps}
The number of sampling steps of \FlowModelName{} controls a trade-off
between accuracy and distributional fidelity (\cref{fig:exp:steps}).
More steps decrease the P-KID but also the F1: predictions become sharper
and closer to the label distribution, at the cost of accuracy.

\begin{figure}[t]
  \centering
  \definecolor{modelblue}{RGB}{31,117,188}
\pgfplotsset{
    table/stepsmean/.style={
        x expr={(\thisrow{chesPKID}+\thisrow{roadPKID}+\thisrow{bldPKID}+\thisrow{vtPKID})/4},
        y expr={25*(\thisrow{chesF1}+\thisrow{roadF1}+\thisrow{bldF1}+\thisrow{vtF1})},
        meta=step},
}
\begin{tikzpicture}
\begin{axis}[
    scale only axis,
    width=0.78\linewidth, height=0.48\linewidth,
    xmin=0.2, xmax=3.6,
    ymin=69.8, ymax=71.3,
    xtick={0.5,1,...,3.5},
    ytick={70,70.5,71},
    axis x line*=bottom,
    axis y line*=left,
    x axis line style={stealth-, black!65, thick},
    y axis line style={-stealth, black!65, thick},
    tick style={black!65},
    tick label style={font=\footnotesize, text=black!75},
    label style={font=\small, text=black!80},
    xlabel={Distribution realism (P-KID $\times 10^2$ $\leftarrow$)},
    ylabel={Segmentation accuracy (F1 $\rightarrow$)},
    xlabel near ticks,
    ylabel near ticks,
    clip=false,
]
\addplot[modelblue, thick, mark=*, mark size=1.8pt,
    mark options={fill=modelblue!35, draw=modelblue!70!black},
    point meta=explicit symbolic,
    nodes near coords,
    nodes near coords style={font=\scriptsize, text=modelblue!70!black,
        anchor=south, yshift=1pt},
] table[stepsmean] {figures/accuracyVSfidelity_steps_argmax.dat};
\node[anchor=north west, font=\scriptsize, text=modelblue!70!black]
    at (rel axis cs:0.02,0.98) {labels: number of sampling steps};
\end{axis}
\end{tikzpicture}
  \caption{\textbf{Accuracy vs.\ distributional fidelity.}
    \FlowModelName{} with the last step drawn with argmax; mean over the
    four GeoSR-Bench-TS datasets.}
  \label{fig:exp:steps}
\end{figure}
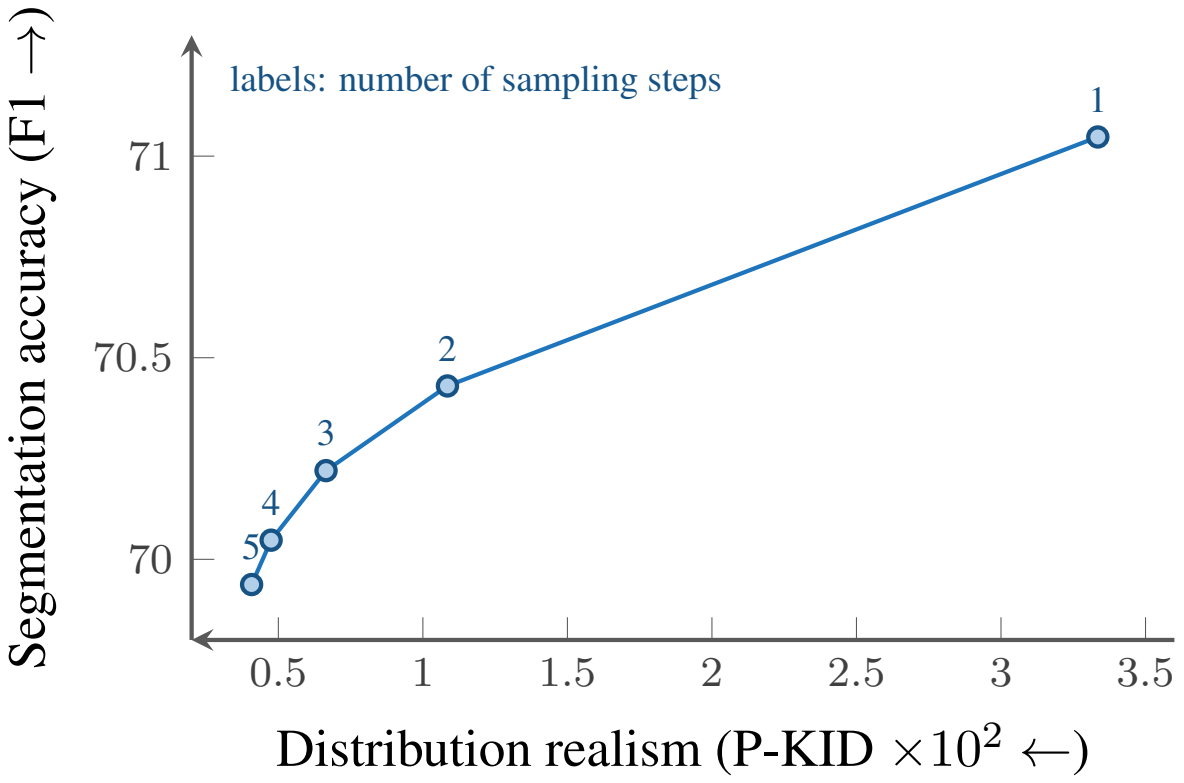

\subsection{Sampling Steps on FLAIR-HUB}
\label{sec:supp:steps-flairhub}
On FLAIR-HUB, the number of sampling steps of \FlowModelName{} also
controls the trade-off between accuracy and realism
(\cref{tab:flairhub_steps}).
A single step gives the best mIoU of \FlowModelName{} (47.0), 1.2
above \ModelName{}, with a lower P-KID (2.4 against 4.2) and the same
Chamfer distance (6.9, \cref{tab:flairhub_steps}).
With more steps, the mIoU stays between 45.5 and 45.9 for both
samplers.
With corrector sampling, the P-KID then decreases steadily with the
number of steps, down to 0.5 at 10 steps, the configuration of the
main text.
With Euler sampling, the P-KID first increases at 2 steps (6.1) and
only falls below its 1-step value at 10 steps (2.0), while the Chamfer
distance is lowest at 2 steps (5.3).
Fewer steps thus favor semantic accuracy, and the corrector is
required to turn additional steps into distributional realism.

\subsection{Impact of Temporal Sampling}
\label{sec:supp:frames}
On USBuildings, \ModelName{} is trained with at most 16
frames per time series, but since temporal aggregation relies on
attention, it can process any number of observations at test time.
We evaluate \ModelName{} when given only $N$ evenly spaced Sentinel-2
observations at test time (\cref{fig:frames_usbuildings}).
The F1 of \ModelName{} rises quickly up to about 10 frames, then
plateaus close to the full-series score.
More frames than the 16 seen during training still improve the
results: from 16 frames to the full time series, the F1 increases by
1.2.
\ModelName{} thus generalizes to longer time series than those seen
during training.
A model trained on time series transfers poorly to single-date inputs.
With a single frame, \ModelName{} reaches only 40.5 F1, far below the
same model trained on single-date inputs (59.5 F1, \cref{tab:ablation}).

\begin{table}[t]
  \centering
  \caption{\textbf{Sampling steps on FLAIR-HUB.}
    \FlowModelName{} with the last step drawn with argmax, and
    \ModelName{} for reference. Corrector strength 10.
    Shaded: configuration of the main text. P-KID is reported $\times 10^2$.}
  \label{tab:flairhub_steps}
  \footnotesize
  \begin{tabular}{@{}llrrr@{}}
  \toprule
  \textbf{Sampler} & \textbf{Steps} & mIoU $\uparrow$ & P-KID $\downarrow$ & Cham $\downarrow$ \\
  \midrule
  \multirow{5}{*}{Euler} & 1  & 47.0 & 2.4 & 6.9 \\
                         & 2  & 45.9 & 6.1 & 5.3 \\
                         & 3  & 45.8 & 4.6 & 5.6 \\
                         & 5  & 45.8 & 3.0 & 5.7 \\
                         & 10 & 45.5 & 2.0 & 5.6 \\
  \midrule
  \multirow{4}{*}{Corrector} & 1  & 47.0 & 2.4 & 6.9 \\
                             & 3  & 45.9 & 1.3 & 6.0 \\
                             & 5  & 45.9 & 0.9 & 6.1 \\
  \rowcolor{black!5}         & 10 & 45.9 & 0.5 & 6.2 \\
  \midrule
  \ModelName{} & & 45.8 & 4.2 & 6.9 \\
  \bottomrule
\end{tabular}

\end{table}

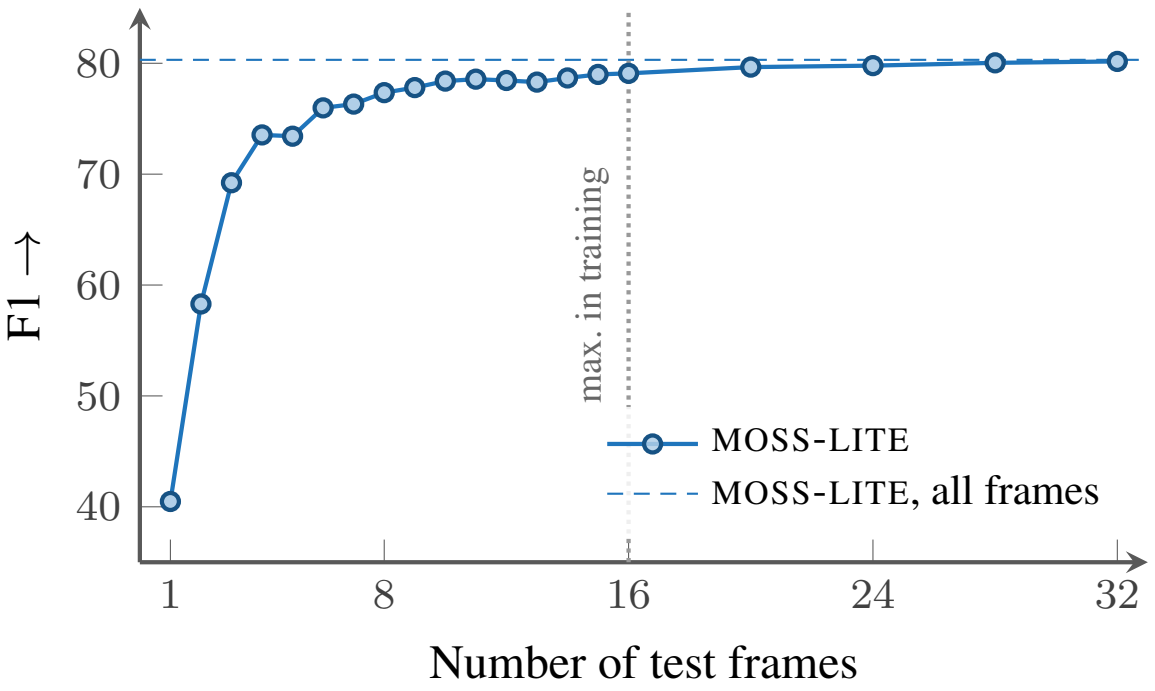
\begin{figure}[t]
  \centering
  \definecolor{framesmoss}{RGB}{31,117,188}
\begin{tikzpicture}
\begin{axis}[
    scale only axis,
    width=0.80\linewidth, height=0.44\linewidth,
    xmin=0, xmax=33,
    ymin=35, ymax=85,
    xtick={1,8,16,24,32},
    ytick={40,50,...,80},
    axis x line*=bottom,
    axis y line*=left,
    x axis line style={-stealth, black!65, thick},
    y axis line style={-stealth, black!65, thick},
    tick style={black!65},
    tick label style={font=\footnotesize, text=black!75},
    xlabel={Number of test frames},
    xlabel near ticks,
    xlabel style={font=\small},
    ylabel={F1 $\rightarrow$},
    ylabel near ticks,
    ylabel style={font=\small},
    legend style={at={(0.98,0.05)}, anchor=south east, draw=none,
        fill=white, fill opacity=0.85, text opacity=1,
        font=\footnotesize, row sep=-1pt},
    legend cell align=left,
]
\addplot[framesmoss, thick, mark=*, mark size=1.6pt,
    mark options={fill=framesmoss!35, draw=framesmoss!70!black}]
    table[x=frames, y expr=100*\thisrow{mossF1}] {figures/frames_usbuildings.dat};
\addlegendentry{\ModelName}
\addplot[framesmoss, densely dashed, domain=0:33] {80.31};
\addlegendentry{\ModelName, all frames}
\draw[black!40, densely dotted, thick] (axis cs:16,\pgfkeysvalueof{/pgfplots/ymin}) -- (axis cs:16,\pgfkeysvalueof{/pgfplots/ymax})
    node[pos=0.5, anchor=south, rotate=90, font=\scriptsize, text=black!60] {max.\ in training};
\end{axis}
\end{tikzpicture}
  \caption{\textbf{Number of test frames on USBuildings.}
    \ModelName{} given $N$ evenly spaced Sentinel-2 frames at test
    time.}
  \label{fig:frames_usbuildings}
\end{figure}

\begin{figure*}[tp]
  \centering
  \def\divwidth{0.1365}
\newlength{\divgap}
\setlength{\divgap}{2.02pt}

\newcommand{\divimg}[2]{%
  \includegraphics[width=\divwidth\linewidth]{assets/diversity/#1/#2.png}%
}

\newcommand{\divrow}[2]{%
  \rotatebox{90}{\makebox[\divwidth\linewidth]{\small #2}}
  & \divimg{#1}{s2} & \divimg{#1}{gt}
  & \divimg{#1}{sample1} & \divimg{#1}{sample2}
  & \divimg{#1}{sample3} & \divimg{#1}{sample4}
  & \divimg{#1}{disagreement}
  \\[\divgap]
}

{\renewcommand{\arraystretch}{0}%
\setlength{\tabcolsep}{0pt}%
\begin{tabular}{@{}l@{\hspace{\divgap}}*{6}{c@{\hspace{\divgap}}}c@{}}
  & \makebox[\divwidth\linewidth]{One S2 observation} & GT
  & \multicolumn{4}{c@{\hspace{\divgap}}}{\FlowModelName{}, four independent samples}
  & Disagreement
  \\[\divgap]
  \divrow{usbuildings}{USBuildings}
  \divrow{road}{Road Detection}
  \divrow{vermont}{Vermont LC}
  \divrow{chesapeake}{ChesapeakeRSC}
  \divrow{pastis}{PASTIS-1m}
  \divrow{flairhub}{FLAIR-HUB}
  & & & & & & &
  \begin{tikzpicture}[baseline=(bar.north)]
    \node[inner sep=0, anchor=north west] (bar)
      {\includegraphics[width=\divwidth\linewidth,height=4pt]{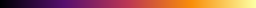}};
    \node[anchor=north west, inner sep=1pt, font=\scriptsize] at (bar.south west) {0};
    \node[anchor=north east, inner sep=1pt, font=\scriptsize] at (bar.south east) {$\geq$0.5};
  \end{tikzpicture}
\end{tabular}}

  \caption{\textbf{Generation diversity of \FlowModelName{}.}
    Samples: \FlowModelName{} with different initial noise, same sampling setting as main text.
    Disagreement: fraction of 12 independent samples that differ from
    their per-pixel majority vote.}
  \label{fig:diversity}
\end{figure*}

\subsection{Baselines Trained with Muon}
\label{sec:supp:muon}

The original implementations of THREASURE-Net and SERA-H use the Adam
optimizer.
To stay as close as possible to these implementations, we train both
baselines with Adam in the main text, and we only tune their learning
rate (\cref{sec:supp:baselines}).
Since Muon~\citep{jordan2024muon} improves \ModelName{} and
\FlowModelName{} (\cref{tab:ablation}), we also train THREASURE-Net and
SERA-H with Muon on GeoSR-Bench-TS.
We start from the optimizer settings of our models
(\cref{tab:moss_training_config}) and, as with Adam, tune the learning
rate of each baseline.
\Cref{tab:baselines_muon} reports the results.
Muon improves the F1 of every baseline variant on the four datasets,
by $0.6$ to $8.6$ points.

\paragraph{Comparison with our models.}
With Muon, the gap between the baselines and \ModelName{} becomes
smaller.
\ModelName{} remains more accurate than every baseline on ChesapeakeRSC
and Vermont LC.
On Road Detection, SERA-H exceeds \ModelName{} only with the $\times8$
setting, which requires 25.75 TFLOPs ($34\times$ more than
\ModelName{}).
On USBuildings, SERA-H is ahead with the $\times4$ (14.05 TFLOPs) and
$\times8$ settings.
\FlowModelName{} remains the best model overall, with the lowest P-KID
on all four datasets.
It is outperformed by a baseline mainly in F1 on ChesapeakeRSC, Road
Detection, and USBuildings (SERA-H $\times8$).

\begin{table*}[t]
  \centering
  \caption{\textbf{Baselines trained with Muon on GeoSR-Bench-TS.}
    Cham: boundary Chamfer distance (m).
    \textbf{Bold}: best, \underline{underlined}: second best.
    Cell colors range from \captionhl{hmhigh!70!white}{green} (best
    model) to white (at or below SSRL+U-TAE performance in
    \cref{tab:geo_sr_bench_ours_reorganized}).
    ada.: adapts to the target resolution.
    For \FlowModelName, we report mean and standard deviation over 16
    independent samples. P-KID is reported $\times 10^2$.}
  \label{tab:baselines_muon}
  \hmset{1}{52.5}{48.4}
\hmset{4}{63.9}{52.2}
\hmset{7}{82.9}{79.5}
\hmset{10}{83.4}{74.1} %
\hmset{2}{0.4}{5.7}
\hmset{5}{1.2}{5.5}
\hmset{8}{0.3}{6.4}
\hmset{11}{0.8}{3.6} %
\hmset{3}{2.6}{3.2}
\hmset{6}{4.0}{5.2}
\hmset{9}{3.3}{3.8}
\hmset{12}{1.9}{2.4} %
\providecommand{\std}[1]{\,{\scriptsize$\scriptscriptstyle\pm$#1}}

\resizebox{\textwidth}{!}{%
  \begin{tabular}{l@{\;\;}c*{4}{*{3}{w{c}{1.15cm}}}}
    \toprule
    & &
    \multicolumn{3}{c}{\textbf{ChesapeakeRSC (1m)}} &
    \multicolumn{3}{c}{\textbf{Vermont LC (0.5m)}} &
    \multicolumn{3}{c}{\textbf{Road Detection (0.6m)}} &
    \multicolumn{3}{c}{\textbf{USBuildings (0.6m)}} \\
    \cmidrule(lr){3-5}
    \cmidrule(lr){6-8}
    \cmidrule(lr){9-11}
    \cmidrule(lr){12-14}
    \textbf{Model} & \shortstack{\textbf{SR}\\\textbf{ratio}} &
    F1 $\uparrow$ & {P-KID $\downarrow$} & Cham $\downarrow$ &
    F1 $\uparrow$ & {P-KID $\downarrow$} & Cham $\downarrow$ &
    F1 $\uparrow$ & {P-KID $\downarrow$} & Cham $\downarrow$ &
    F1 $\uparrow$ & {P-KID $\downarrow$} & Cham $\downarrow$ \\
    \midrule
    \hmname{temporalbg!100} & $\times 2$
    & \hm{1}{48.6} & \hm{2}{17.7} & \hm{3}{3.3}
    & \hm{4}{59.6} & \hm{5}{13.7} & \hm{6}{4.7}
    & \hm{7}{79.5} & \hm{8}{10.2} & \hm{9}{3.9}
    & \hm{10}{71.0} & \hm{11}{5.0} & \hm{12}{2.6} \\
    \hmname{temporalbg!100} & $\times 4$
    & \hm{1}{50.3} & \hm{2}{5.3} & \hm{3}{3.0}
    & \hm{4}{60.5} & \hm{5}{5.7} & \hm{6}{4.5}
    & \hm{7}{80.4} & \hm{8}{6.4} & \hm{9}{3.7}
    & \hm{10}{75.0} & \hm{11}{3.7} & \hm{12}{2.3} \\
    \hmname{temporalbg!100} \multirow{-3}{*}{THREASURE-Net} & $\times 8$
    & \hm{1}{51.0} & \hm{2}{4.6} & \hm{3}{2.9}
    & \hm{4}{61.5} & \hm{5}{2.0} & \hm{6}{4.5}
    & \hm{7}{81.5} & \hm{8}{3.8} & \hm{9}{3.5}
    & \hm{10}{76.2} & \hm{11}{6.8} & \hm{12}{2.3} \\
    \greyrule
    \hmname{temporalbg!100} & $\times 2$
    & \hm{1}{50.5} & \hm{2}{17.7} & \hm{3}{3.2}
    & \hm{4}{60.8} & \hm{5}{13.8} & \hm{6}{4.6}
    & \hm{7}{80.0} & \hm{8}{10.1} & \hm{9}{3.7}
    & \hm{10}{76.4} & \hm{11}{5.1} & \hm{12}{2.4} \\
    \hmname{temporalbg!100} & $\times 4$
    & \hm{1}{51.7} & \hm{2}{5.3} & \hm{3}{2.9}
    & \hm{4}{62.1} & \hm{5}{5.7} & \hm[\underline]{6}{4.3}
    & \hm{7}{81.6} & \hm{8}{6.3} & \hm{9}{3.5}
    & \hm{10}{81.7} & \hm{11}{3.2} & \hm[\underline]{12}{2.0} \\
    \hmname{temporalbg!100} \multirow{-3}{*}{SERA-H} & $\times 8$
    & \hm[\underline]{1}{52.0} & \hm[\underline]{2}{4.1} & \hm[\underline]{3}{2.8}
    & \hm{4}{61.6} & \hm[\underline]{5}{1.8} & \hm{6}{4.6}
    & \hm[\textbf]{7}{82.9} & \hm{8}{3.3} & \hm[\textbf]{9}{3.3}
    & \hm[\textbf]{10}{83.4} & \hm[\underline]{11}{3.1} & \hm[\underline]{12}{2.0} \\
    \greyrule
    \hmname{temporalbg!100} \bf \ModelName & ada.
    & \hm[\textbf]{1}{52.5} & \hm{2}{8.7} & \hm{3}{2.9}
    & \hm[\underline]{4}{63.6} & \hm{5}{6.4} & \hm{6}{4.9}
    & \hm{7}{81.8} & \hm[\underline]{8}{3.2} & \hm{9}{3.5}
    & \hm{10}{80.3} & \hm{11}{8.3} & \hm[\underline]{12}{2.0} \\
    \hmname{temporalbg!100} \bf \FlowModelName & ada.
    & \hm{1}{51.9}\std{0.02} & \hm[\textbf]{2}{0.4}\std{0.01} & \hm[\textbf]{3}{2.6}\std{0.004}
    & \hm[\textbf]{4}{63.9}\std{0.02} & \hm[\textbf]{5}{1.2}\std{0.01} & \hm[\textbf]{6}{4.0}\std{0.006}
    & \hm[\underline]{7}{82.6}\std{0.01} & \hm[\textbf]{8}{0.3}\std{0.01} & \hm[\underline]{9}{3.3}\std{0.004}
    & \hm[\underline]{10}{82.5}\std{0.01} & \hm[\textbf]{11}{0.8}\std{0.01} & \hm[\textbf]{12}{1.9}\std{0.006} \\
    \bottomrule
  \end{tabular}%
}

\end{table*}

\subsection{Variability over Training Seeds}
\label{sec:supp:seeds}
To measure the variability of the training, we train \ModelName{}
with 4 additional seeds on each GeoSR-Bench-TS task, and evaluate
the 5 resulting models (\cref{tab:moss_lite_seeds}).

\begin{table}[t]
  \centering
  \caption{\textbf{\ModelName{} over 5 training seeds on
    GeoSR-Bench-TS.}
    Mean and standard deviation over the 4 additional seeds and the run
    of \cref{tab:geo_sr_bench_ours_reorganized}, which is also
    reported separately. P-KID is reported $\times 10^2$.}
  \label{tab:moss_lite_seeds}
  \providecommand{\std}[1]{\,{\scriptsize$\scriptscriptstyle\pm$#1}}
\resizebox{\linewidth}{!}{%
  \begin{tabular}{@{}lccc@{\hspace{1.2em}}ccc@{}}
    \toprule
    & \multicolumn{3}{c}{\textbf{5 training seeds}}
    & \multicolumn{3}{c}{\textbf{Main table run}} \\
    \cmidrule(lr){2-4}
    \cmidrule(l){5-7}
    \textbf{Dataset}
    & F1 $\uparrow$
    & {P-KID $\downarrow$} & Cham $\downarrow$
    & F1 $\uparrow$
    & {P-KID $\downarrow$} & Cham $\downarrow$ \\
    \midrule
    ChesapeakeRSC  & 51.61\std{0.58} & 8.84\std{0.11} & 3.03\std{0.15} & 52.5 & 8.74 & 2.91 \\
    Vermont LC     & 63.53\std{1.80} & 6.48\std{0.09} & 4.56\std{0.31} & 63.6 & 6.38 & 4.86 \\
    Road Detection & 81.88\std{0.06} & 3.22\std{0.05} & 3.47\std{0.03} & 81.8 & 3.19 & 3.46 \\
    USBuildings    & 80.35\std{0.20} & 8.26\std{0.25} & 2.03\std{0.02} & 80.3 & 8.27 & 2.04 \\
    \bottomrule
  \end{tabular}%
}

\end{table}

\paragraph{Comparison with the baselines.}
Over 5 seeds, \ModelName{} stays ahead of the baselines of
\cref{tab:geo_sr_bench_ours_reorganized} on three of the four
datasets, as in the main text.
On ChesapeakeRSC and Road Detection, every seed of \ModelName{}
outperforms all baselines (best baselines: SSRL+U-TAE, 48.4 F1, and
SERA-H $\times8$, 81.4 F1).
On Vermont LC, the mean F1 (63.5) remains above the best baseline
(SERA-H $\times4$, 60.8), but the worst seed is below it.
On USBuildings, SERA-H $\times8$ (82.6) remains ahead of all seeds.

\section{Implementation Details}
\label{sec:supp:implementation}

We complement \cref{sec:exp:implementation} with the configuration of
\ModelName{} and \FlowModelName{}, the adaptation of THREASURE-Net and
SERA-H, and the implementation of KID and Boundary Chamfer-L1.

\subsection{\ModelName{} and \FlowModelName{}}
\label{sec:supp:config}
\Cref{tab:moss_training_config} details the training and sampling
configuration of our models on each benchmark.
The number of U-TAE levels follows the input size.

\paragraph{Exponential moving average.}
An exponential moving average (EMA) of the weights can be used for
validation and test instead: after each optimizer step, the EMA is
updated with the decay: $\min\left(0.999, (1+n)/(10+n)\right)$, where
$n$ is the number of previous updates, so that the initial weights do
not enter the average.
The EMA weights give smoother validation curves, which makes the
training easier to monitor, and can give better results.
On FLAIR-HUB, we train \FlowModelName{} with an EMA of decay 0.999
(\cref{tab:moss_training_config}), select the checkpoint on the validation
score of the EMA weights, and report the results of the EMA weights.
Without EMA, the weights of the same checkpoint reach 43.7 instead of
45.9 mIoU and a higher Chamfer distance (6.8 instead of 6.2), with a
similar P-KID (0.5).
However, the gains were not as high on the other datasets: on
GeoSR-Bench-TS, EMA changes the F1 of \FlowModelName{} by $-1.2$ to
$+0.6$ points and increases its P-KID. We therefore report the results
without EMA on the other datasets.

\paragraph{Sampling.}
Corrector sampling~\citep{gat2024discrete} uses the schedule
$\gamma(\kappa(1-\kappa))^{1/4}$.
Its 16 steps on PASTIS-1m and 10 steps on FLAIR-HUB require 46 and 38
network evaluations, against one per step for Euler sampling.

\begin{table}[t]
  \centering
  \caption{\textbf{Training and sampling configuration of \ModelName{} and
      \FlowModelName{}.}}
  \label{tab:moss_training_config}
  \begingroup
\footnotesize
\setlength{\tabcolsep}{3pt}
\newcommand{\allds}[1]{\multicolumn{3}{c}{#1}}
\begin{tabular*}{\linewidth}{@{\extracolsep{\fill}}lccc@{}}
  \toprule
  & \shortstack{\textbf{GeoSR-}\\\textbf{Bench-TS}} & \textbf{PASTIS-1m} & \textbf{FLAIR-HUB} \\
  \midrule
  Optimizer & \allds{Muon~\citep{jordan2024muon}, LR $10^{-3}$, momentum 0.95, WD 0} \\
  LR schedule & \allds{Linear warmup, ReduceLROnPlateau} \\
  Frames & \allds{Train: $T$ random, val.: $T$ even, test: all} \\
  Loss & \allds{BCE (binary) / CE (multi-class)} \\
  \midrule
  Training frames $T$ & 16 & 16 & 32 \\
  Batch size (Lite / Flow) & 16 / 12 & 16 & 512 \\
  Input size (px) & 51--60 & 128 & 10 \\
  U-TAE levels (m) & 5, 10, 20 & 5, 10, 20, 40 & 5, 10 \\
  Enc.\ / dec.\ width & 128 / 128 & 64 / 32 & 128 / 128 \\
  Conv.\ block repetitions & 2 & 2 ($\operatorname{Conv}_2$: 1) & 2 \\
  \midrule
  \multicolumn{4}{@{}l}{\textit{\FlowModelName{}}} \\
  Network & \allds{U-Net, width 16, 4 levels} \\
  Kappa scheduler & \allds{$\kappa(t)=t^2$} \\
  Sampler & Euler & Corrector & Corrector \\
  Sampling steps & 3 & 16 & 10 \\
  Corrector strength & -- & 10 & 10 \\
  EMA decay & -- & -- & 0.999 \\
  \bottomrule
\end{tabular*}
\endgroup

\end{table}

\subsection{Baselines}
\label{sec:supp:baselines}
THREASURE-Net~\citep{kalinicheva2026threasurenet} and
SERA-H~\citep{boudras2025serah} were designed for super-resolved canopy
height mapping.
We adapt them into strong baselines for super-resolved semantic
segmentation as described in \cref{sec:baselines}, and detail their
modifications and training configurations below
(\cref{tab:baselines_config}).

\begin{table}[t]
  \centering
  \caption{\textbf{Baseline hyperparameters on GeoSR-Bench-TS.}
    Batch sizes are effective batch sizes.}
  \label{tab:baselines_config}
  \footnotesize
  \begin{tabularx}{\linewidth}{l*{3}{>{\centering\arraybackslash}X}}
    \toprule
    & \multicolumn{2}{c}{\textbf{THREASURE-Net}} & \textbf{SERA-H} \\
    \cmidrule(lr){2-3}\cmidrule(lr){4-4}
    & USBuildings\newline Road Detection
    & Vermont LC\newline ChesapeakeRSC
    & all datasets\newline $\times2$ / $\times4$ / $\times8$ \\
    \midrule
    \textbf{LR}           & $10^{-4}$ & $10^{-3}$ & $10^{-4}$ \\
    \textbf{Batch size}   & 8         & 4         & 8 / 2 / 1 \\
    \textbf{Grad.\ clip.} & --        & 1.0       & --        \\
    \bottomrule
  \end{tabularx}
\end{table}

\paragraph{Shared configuration.}
We train both baselines with Adam, without weight decay, warmup, or
temporal dropout, and with a ReduceLROnPlateau schedule, as in the original implementations.
\paragraph{THREASURE-Net.}
We replace the target-date query of the temporal attention with a
learnable query.
The original model also takes the satellite acquisition angles as
additional input channels, which are not available in our datasets; we
therefore only feed it the Sentinel-2 bands.

\paragraph{SERA-H.}
We train and evaluate SERA-H using all observations of each time series.
In preliminary experiments, training its EDSR super-resolution
module~\citep{lim2017enhanced} from scratch outperformed initialization
from pretrained weights, as used in the original paper.
We therefore train EDSR from scratch.

\subsection{Metrics}
\label{sec:supp:metrics}
We provide additional implementation details for KID and
Boundary Chamfer-L1.

\paragraph{KID.}
We compute KID using \texttt{torchmetrics}~1.9, with the
2,048-dimensional Inception-v3 features of the original FID
implementation~\citep{heusel2017gans} and the cubic polynomial
kernel of~\citet{binkowski2018demystifying}.
By default, \texttt{torchmetrics} averages MMD estimates over 100
random subsets of 1,000 samples, but the GeoSR-Bench-TS and PASTIS-1m
test sets have fewer than 1,000 samples.
We therefore compute KID once over the full test sets.
Ground-truth void regions are rendered in white in both predictions
and reference maps.

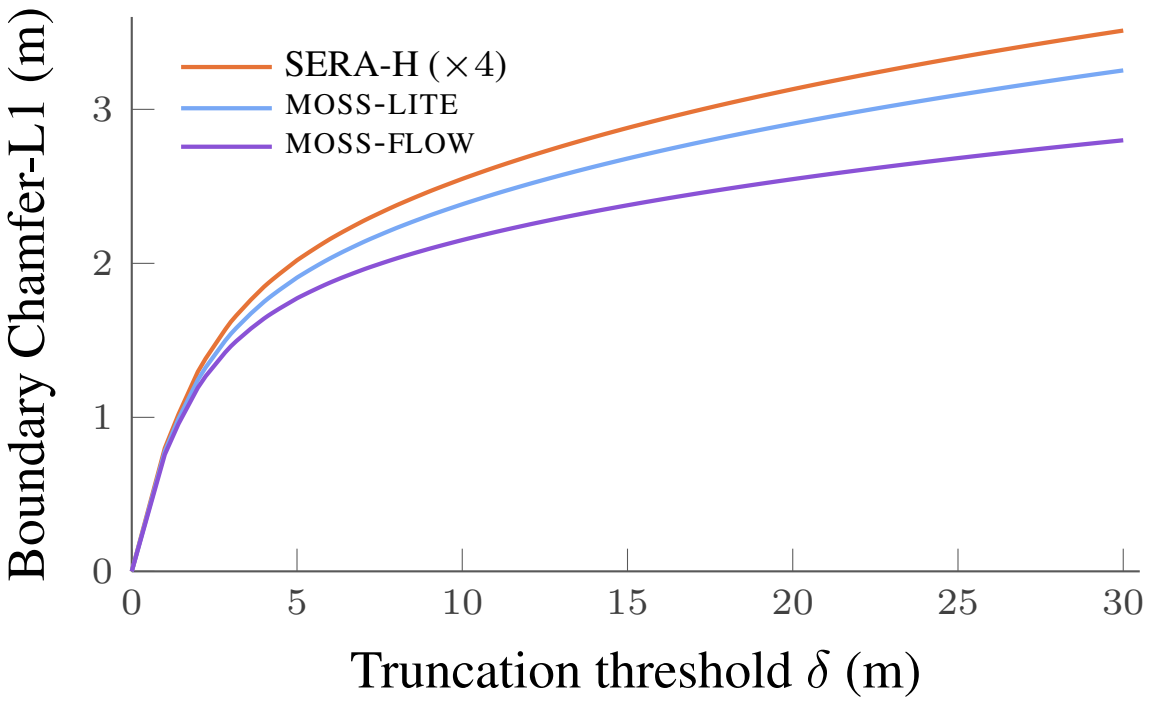
\begin{figure}[t]
  \centering
  \definecolor{chamlite}{HTML}{78A8F5}
\definecolor{chamflow}{RGB}{138,82,214}
\definecolor{chamsera}{RGB}{230,115,55}
\definecolor{chamref}{RGB}{140,140,140}
\begin{tikzpicture}
  \begin{axis}[
    scale only axis,
    width=0.80\linewidth, height=0.44\linewidth,
    xmin=0, xmax=30.5,
    ymin=0, ymax=3.6,
    xtick={0,5,...,30},
    ytick={0,1,2,3},
    axis x line*=bottom,
    axis y line*=left,
    x axis line style={black!65},
    y axis line style={black!65},
    tick style={black!65},
    tick label style={font=\scriptsize, text=black!75},
    label style={font=\small, text=black!80},
    xlabel={Truncation threshold $\delta$ (m)},
    ylabel={Boundary Chamfer-L1 (m)},
    xlabel near ticks,
    ylabel near ticks,
    legend style={at={(0.03,0.98)}, anchor=north west, draw=none, fill=none,
      font=\scriptsize, row sep=-2pt},
    legend cell align=left,
    clip=false,
  ]
    \addplot[chamsera, thick] table[x=threshold, y=sera] {figures/chamfer_curve.dat};
    \addlegendentry{SERA-H ($\times4$)}
    \addplot[chamlite, thick] table[x=threshold, y=lite] {figures/chamfer_curve.dat};
    \addlegendentry{\ModelName{}}
    \addplot[chamflow, thick] table[x=threshold, y=flow] {figures/chamfer_curve.dat};
    \addlegendentry{\FlowModelName{}}
  \end{axis}
\end{tikzpicture}%
  \caption{\textbf{Boundary Chamfer-L1 as a function of the truncation
    threshold on ChesapeakeRSC.}
    \FlowModelName{}: one sample.}
  \label{fig:chamfer_curve}
\end{figure}

\paragraph{Boundary Chamfer-L1.}
We measure geometric fidelity using the Boundary Chamfer-L1 distance
between predicted and ground-truth boundaries, averaged over test images.
We define boundary pixels as those whose label differs from their
top or left neighbor. This convention yields one-pixel-wide boundaries,
avoiding the double counting that would result from considering all
four neighbors.
The choice of the boundary neighbors convention changes the Boundary Chamfer-L1 by less than 0.01 m, below the 0.1 m precision we report.
We compute Euclidean distances on the target grid, convert them to meters,
and truncate them at $\delta=20\,\mathrm{m}$: the width of 2 Sentinel-2 pixels.
This limits the influence of missing or spurious boundaries, which
would otherwise dominate the metric and obscure differences in
boundary localization accuracy.
\Cref{fig:chamfer_curve} shows that the choice of truncation threshold
$\delta$ does not affect the model ranking on ChesapeakeRSC.
To avoid counting boundaries between labeled and void (no-label) regions,
we exclude boundary pixels within a two-pixel dilation of the
ground-truth void mask from both boundary sets.
A boundary set may be empty, for example on a USBuildings tile
containing no buildings. If only one set is empty, we assign the maximum distance $\delta$ to all pixels of the tile. If both sets are empty, we exclude the tile from evaluation.

\section{Datasets}
\label{sec:supp:datasets}

We complement \cref{sec:exp:data} with details on the construction of
GeoSR-Bench-TS and PASTIS-1m, and on the input and classes of FLAIR-HUB.
The class color palettes used throughout the paper are shown in
\cref{fig:colormaps}.

\begin{figure*}[t]
  \centering
  \newcommand{\cmapentry}[2]{%
  \definecolor{tempcolor}{HTML}{#1}%
  \tikz \fill[fill=tempcolor, scale=0.3, draw=black] (0, 0) rectangle (1.2, 1.2);
  & \small{#2}}
\begin{tabular}{c}
  \toprule
  \begin{tabular}{@{}*{2}{>{\centering\arraybackslash}p{\dimexpr0.5\linewidth-2\tabcolsep\relax}}@{}}
    \textbf{\small USBuildings} & \textbf{\small Road Detection}
    \\\midrule
    \begin{tabular}{@{}rlrl@{}}
      \cmapentry{000000}{background} & \cmapentry{FFFFFF}{building}
    \end{tabular}
    &
    \begin{tabular}{@{}rlrl@{}}
      \cmapentry{000000}{background} & \cmapentry{FFFFFF}{road}
    \end{tabular}
  \end{tabular}
  \\
  \toprule
  \textbf{\small Vermont LC}
  \\\midrule
  \begin{tabular}{@{}rlrlrlrlrl@{}}
    \cmapentry{000000}{background} &
    \cmapentry{228B22}{tree canopy} &
    \cmapentry{9ACD32}{grass/shrub} &
    \cmapentry{D2B48C}{bare soil} &
    \cmapentry{1F78B4}{water}
    \\
    \cmapentry{E31A1C}{buildings} &
    \cmapentry{6B6B6B}{roads} &
    \cmapentry{B15928}{other paved} &
    \cmapentry{FF7F00}{railroads}
  \end{tabular}
  \\
  \toprule
  \textbf{\small ChesapeakeRSC}
  \\\midrule
  \begin{tabular}{@{}rlrlrl@{}}
    \cmapentry{1F78B4}{water} &
    \cmapentry{33A6B8}{emergent wetlands} &
    \cmapentry{006D2C}{tree canopy}
    \\
    \cmapentry{66A61E}{scrub/shrub} &
    \cmapentry{B2DF8A}{low vegetation} &
    \cmapentry{D9B382}{barren}
    \\
    \cmapentry{E31A1C}{impervious structures} &
    \cmapentry{969696}{other impervious} &
    \cmapentry{4D4D4D}{impervious roads}
    \\
    \cmapentry{7B3294}{tree canopy over structures} &
    \cmapentry{C2A5CF}{tree canopy over other impervious} &
    \cmapentry{FB6A4A}{tree canopy over impervious roads}
  \end{tabular}
  \\
  \toprule
  \textbf{\small PASTIS-1m}
  \\\midrule
  \begin{tabular}{@{}rlrlrlrlrl@{}}
    \cmapentry{000000}{background} &
    \cmapentry{AEC7E8}{meadow} &
    \cmapentry{FF7F0E}{soft winter wheat} &
    \cmapentry{FFBB78}{corn} &
    \cmapentry{2CA02C}{winter barley}
    \\
    \cmapentry{98DF8A}{winter rapeseed} &
    \cmapentry{D62728}{spring barley} &
    \cmapentry{FF9896}{sunflower} &
    \cmapentry{9467BD}{grapevine} &
    \cmapentry{C5B0D5}{beet}
    \\
    \cmapentry{8C564B}{winter triticale} &
    \cmapentry{C49C94}{winter durum wheat} &
    \cmapentry{E377C2}{fruits, vegetables, flowers} &
    \cmapentry{F7B6D2}{potatoes} &
    \cmapentry{7F7F7F}{leguminous fodder}
    \\
    \cmapentry{C7C7C7}{soybeans} &
    \cmapentry{BCBD22}{orchard} &
    \cmapentry{DBDB8D}{mixed cereal} &
    \cmapentry{17BECF}{sorghum} &
    \cmapentry{FFFFFF}{void}
  \end{tabular}
  \\
  \toprule
  \textbf{\small FLAIR-HUB (land cover)}
  \\\midrule
  \begin{tabular}{@{}rlrlrlrlrl@{}}
    \cmapentry{DB0E9A}{building} &
    \cmapentry{9999FF}{greenhouse} &
    \cmapentry{3DE6EB}{swimming pool} &
    \cmapentry{F80C00}{impervious surface} &
    \cmapentry{938E7B}{pervious surface}
    \\
    \cmapentry{A97101}{bare soil} &
    \cmapentry{1553AE}{water} &
    \cmapentry{FFFFFF}{snow} &
    \cmapentry{55FF00}{herbaceous vegetation} &
    \cmapentry{FFF30D}{agricultural land}
    \\
    \cmapentry{E4DF7C}{plowed land} &
    \cmapentry{660082}{vineyard} &
    \cmapentry{46E483}{deciduous} &
    \cmapentry{194A26}{coniferous} &
    \cmapentry{F3A60D}{brushwood}
  \end{tabular}
  \\
  \bottomrule
\end{tabular}

  \caption{\textbf{Colormaps.} Class colors used for the label maps of
    each dataset.}
  \label{fig:colormaps}
\end{figure*}

\subsection{GeoSR-Bench-TS}
\label{sec:supp:geosrbench}
\paragraph{Original benchmark.}
GeoSR-Bench~\citep{li2026geosrbench} evaluates super-resolved semantic
segmentation from a single low-resolution image.
It consists of five MODIS-to-Landsat-8 and five Sentinel-2-to-NAIP datasets,
and evaluates two-stage pipelines: (i) super-resolution of the
low-resolution image, followed by (ii) dense prediction on the
super-resolved image.
We build on the four segmentation datasets of the Sentinel-2 to NAIP part. It pairs a single Sentinel-2
observation with the corresponding NAIP image (0.6\,m) and a high-resolution label map.
Each dataset is a 2,000-sample subset of an existing land-cover dataset:
\begin{compactitem}
  \item \textbf{USBuildings}: binary building segmentation, with
    labels rasterized from Microsoft's US Building
    Footprints~\citep{microsoft_usbuildings}, building polygons
    extracted automatically from aerial imagery.
    Inputs are $60\times60$ pixels at 10\,m, and labels are
    $1{,}000\times1{,}000$ pixels at 0.6\,m.
  \item \textbf{Road Detection}: binary road segmentation, with labels
    derived from Microsoft's Road Detections~\citep{microsoft_usroads},
    a road network extracted automatically from aerial imagery.
    Inputs are $60\times60$ pixels at 10\,m, and labels are
    $1{,}000\times1{,}000$ pixels at 0.6\,m.
  \item \textbf{Vermont LC}: land-cover segmentation with 8 classes
    (tree canopy, grass/shrub, bare soil, water, buildings, roads,
    other paved surfaces, railroads), plus a background class where the
    NAIP image is missing, from the 2022 high-resolution land-cover map
    of Vermont~\citep{uvmsal2024vermontlc}.
    Inputs are $60\times60$ pixels at 10\,m, and labels are
    $1{,}200\times1{,}200$ pixels at 0.5\,m.
  \item \textbf{ChesapeakeRSC}: land-cover segmentation with 12
    classes in the Chesapeake Bay
    watershed~\citep{robinson2024seeingroadstreesbenchmark}.
    The benchmark separates roads, structures, and other impervious
    surfaces from the same surfaces under tree canopy, which must be
    inferred from their spatial context.
    Inputs are $51\times51$ pixels at 10.04\,m, and labels are
    $512\times512$ pixels at 1\,m.
\end{compactitem}

\paragraph{Temporal extension.}
GeoSR-Bench-TS turns GeoSR-Bench from a single-frame benchmark into a
multi-frame one.
This extension enables a fair comparison between two-stage
super-resolution + segmentation baselines and end-to-end
super-resolved segmentation from time series.
We keep the label map and the data split of every sample, and replace
the original cloud-free Sentinel-2 image with a Sentinel-2 L2A time
series.

\paragraph{Collection.}
For each original Sentinel-2 observation, we collect Sentinel-2 L2A
acquisitions within a 360-day window centered on its acquisition date,
keeping at most 40 observations per sample.
We keep the 10 bands B02, B03, B04, B05, B06, B07, B08, B8A, B11, and B12.
We discard scenes with a scene-level cloud cover above 40\% and
observations located on the edge of a swath.
When the same acquisition is available under several processing
baselines, we keep the most recent one.
Processing baseline 04.00 introduced a radiometric offset in L2A
products in 2022.
To make them consistent with earlier products, we subtract 1,000 from
the digital numbers of acquisitions processed with baseline 04.00 or
later, and clamp the result at 0.
As the acquisition dates of USBuildings are not available, we collect
observations over the whole year 2018, the release year of the dataset.

\paragraph{Evaluation on ChesapeakeRSC.}
In the original implementation, the F1 score ignores the background
class (0) of ChesapeakeRSC, but the models can still predict it.
Both the background and class 13 (Aberdeen Proving Ground) are absent
from the 2,000-sample subset.
We remove both classes, so that all models predict only the 12 classes
present in the dataset, the same 12 classes that the original F1 score
averages.
For the GeoSR-Bench single-date baselines, we report the results of the
original paper.

\subsection{PASTIS-1m}
\label{sec:supp:pastis}
\paragraph{PASTIS dataset.}
We keep the original input of PASTIS.
Each sample has 38--61 Sentinel-2 acquisitions over French agricultural parcels between September 2018 and
November 2019 (same 10 bands as GeoSR-Bench-TS).
Inputs are $128\times128$ pixels at 10\,m, and labels are
$1{,}280\times1{,}280$ pixels at 1\,m.\looseness=-1

\paragraph{Parcel geometries.}
PASTIS derives its semantic labels from the 2019 edition of the
\textit{Registre Parcellaire Graphique} (RPG), but only distributes
them rasterized at 10\,m.
For each sample, we query the parcel polygons of the RPG 2019 that
intersect the sample footprint through the RPG endpoint of the IGN
API Carto~\citep{ign2026apicarto}.

\paragraph{Alignment to the 10\,m grid.}
Sentinel-2 tiles are axis-aligned in their native UTM zone, whereas the
footprints of PASTIS are given in Lambert-93 (EPSG:2154).
We reproject the footprint and the parcels of each sample to the UTM
zone of its Sentinel-2 tile, and clip the parcels to the footprint.
We then rasterize them on the 1\,m label grid that spans the
footprint, i.e., the grid of the 10\,m time series upsampled by a
factor of 10.
Each pixel is exactly 1\,m wide, and each 10\,m pixel corresponds to
a block of $10\times10$ label pixels.
We merge the parcels of the same class before rasterization, and
label every pixel that a parcel touches.

\paragraph{Missing sample.}
We could not retrieve the parcels of one training sample (ID~20296,
fold~3) because of an error of the RPG API; this sample has no 1\,m
label map, and we exclude it.
As this sample belongs to a training fold, the validation and test
folds are identical to those of PASTIS.

\subsection{FLAIR-HUB}
\label{sec:supp:flairhub}
FLAIR-HUB~\citep{garioud2026flairhub} is a unified, large-scale, multi-sensor land-cover dataset. Spanning over 2,500\,km$^2$ of diverse French regions, it features 63 billion hand-annotated pixels across 19 land-cover and 23 crop type classes.

\paragraph{Input time series.}
FLAIR-HUB provides data from multiple sensors, but we use only its
Sentinel-2 time series (same bands as GeoSR-Bench-TS).
Each sample has 20--146 observations within one calendar year, the
year of the aerial acquisition.
We use all observations, without cloud filtering and without the cloud
masks of FLAIR-HUB.
Inputs are $10\times10$ pixels at 10.24\,m, and labels are
$512\times512$ pixels at 0.2\,m.

\paragraph{Labels.}
We evaluate on the land-cover labels.
Following the FLAIR-HUB protocol, we
exclude classes 15--18 (clear cut, ligneous, mixed, and undefined) from training and evaluation.

}{
  \onecolumn

}
\end{document}